\pdfoutput=1

\documentclass[10pt,twocolumn,letterpaper]{article}

\usepackage[pagenumbers]{cvpr} %

\usepackage{pgfplots}
\pgfplotsset{compat=1.18}
\usepgfplotslibrary{groupplots}
\usetikzlibrary{calc,arrows.meta}
\pgfplotsset{
  app axis/.style={scale only axis,axis line style={cMuted,line width=.5pt},
    tick style={cMuted,line width=.5pt},tick align=outside,tick pos=left,
    ymajorgrids,grid style={cGrid!75,line width=.35pt},
    ticklabel style={font=\footnotesize,text=cInk},
    xlabel style={font=\footnotesize,text=cInk},ylabel style={font=\footnotesize,text=cInk},
    title style={font=\footnotesize\bfseries,text=cInk,anchor=west,at={(0,1.04)}},
    legend style={draw=none,fill=none,font=\footnotesize,cells={anchor=west},column sep=8pt},clip=false},
  app points/.style={only marks,forget plot,mark size=2pt,line width=.6pt},
  app curve/.style={forget plot,mark size=2pt,line width=.9pt},
  app errors/.style={forget plot,draw=none,mark=none,error bars/.cd,
    y dir=both,y explicit,error bar style={line width=.6pt},
    error mark options={mark size=2pt,line width=.6pt}},
}
\newcommand{\AppPoints}[2]{\addplot[app points,#2] table[x=x,y=y]{fig/data/#1.dat};}
\newcommand{\AppCurve}[2]{\addplot[app curve,#2] table[x=x,y=y]{fig/data/#1.dat};}
\newcommand{\AppErrors}[2]{\addplot[#2,app errors] table[x=x,y=y,y error plus=plus,y error minus=minus]{fig/data/#1.dat};}

\usepackage{pifont}
\definecolor{tumDarkBlue}{HTML}{005293}     %
\definecolor{tumBlue}{HTML}{3070B3}         %
\definecolor{tumOrange}{HTML}{E37222}       %
\definecolor{tumBlueBright}{HTML}{8F81EA}   %
\definecolor{tumPink}{HTML}{B55CA5}         %
\definecolor{tumGreenDark}{HTML}{7D922A}    %
\definecolor{tumRedDark}{HTML}{D95117}      %
\definecolor{tumGrey1}{HTML}{20252A}
\definecolor{tumGrey3}{HTML}{475058}
\definecolor{tumGrey4}{HTML}{6A757E}
\definecolor{tumGrey7}{HTML}{DDE2E6}
\definecolor{tumGrey8}{HTML}{EBECEF}
\colorlet{cTok}{tumDarkBlue}        %
\colorlet{cTxt}{tumOrange}          %
\colorlet{cImg}{tumBlueBright}      %
\colorlet{cRef}{tumGrey4}           %
\colorlet{cInk}{tumGrey1}
\colorlet{cMuted}{tumGrey3}
\colorlet{cGrid}{tumGrey7}
\colorlet{cPanel}{tumGrey8!55!white} %
\colorlet{cOk}{tumGreenDark}        %
\colorlet{cBad}{tumRedDark}         %
\colorlet{cCell}{tumPink}           %
\definecolor{vir0}{HTML}{440154}
\definecolor{vir1}{HTML}{482878}
\definecolor{vir2}{HTML}{3E4989}
\definecolor{vir3}{HTML}{31688E}
\definecolor{vir4}{HTML}{26828E}
\definecolor{vir5}{HTML}{1F9E89}
\definecolor{vir6}{HTML}{35B779}
\definecolor{vir7}{HTML}{6DCD59}
\definecolor{vir8}{HTML}{B4DE2C}
\definecolor{vir9}{HTML}{FDE725}

\usepackage[T1]{fontenc}
\usepackage{amsfonts}
\usepackage{multirow}
\usepackage{array}
\usepackage{booktabs}
\usepackage{colortbl}
\usepackage[above,below]{placeins}
\definecolor{TableNeutral}{HTML}{DAD7CB}
\colorlet{SectionGray}{TableNeutral!35}
\newcommand{\nonfiguretabstyle}{%
  \footnotesize\renewcommand{\arraystretch}{1.10}\setlength{\tabcolsep}{5pt}%
  \setlength{\aboverulesep}{0pt}\setlength{\belowrulesep}{0pt}%
  \setlength{\cmidrulesep}{0pt}\setlength{\extrarowheight}{1pt}%
}
\newcommand{\nonfigureheader}{\rowcolor{SectionGray}}
\usepackage{xcolor}
\usepackage{url}
\newcommand{\NA}{\textnormal{n/a}}
\newcommand{\READtitle}{%
  \tikz[baseline=(read.base)]{%
    \node[inner xsep=.14em,inner ysep=.06em,outer sep=0pt,text=tumDarkBlue] (read) {READ};
    \draw[tumDarkBlue!70,line width=.6pt,line cap=rect]
      (read.north west) -- ++(.17em,0) (read.north west) -- ++(0,-.17em)
      (read.north east) -- ++(-.17em,0) (read.north east) -- ++(0,-.17em)
      (read.south west) -- ++(.17em,0) (read.south west) -- ++(0,.17em)
      (read.south east) -- ++(-.17em,0) (read.south east) -- ++(0,.17em);
  }%
}

\usepackage{comment} 
\newcommand{\cell}[1]{\texttt{#1}}

\newcommand{\DetTok}{Detections as tokens\xspace}

\newcommand{\DetTokA}{Detections as aligned tokens\xspace}

\newcommand{\DetTxt}{Detections as text\xspace}

\newcommand{\MapTok}{Map as tokens\xspace}

\newcommand{\MapImg}{Map as image\xspace}

\newcommand{\MapGrid}{Map as grid text\xspace}

\newcommand{\protocolname}{READ}                   %
\newcommand{\benchname}{Unboxed}                   %

\definecolor{cvprblue}{rgb}{0.21,0.49,0.74}
\usepackage[pagebackref,breaklinks,colorlinks,allcolors=cvprblue]{hyperref}
\hypersetup{hypertexnames=false}

\def\confName{CVPR}
\def\confYear{2027}

\title{Used Is Not \texorpdfstring{\READtitle}{READ}:\\Testing LiDAR and Radar Grounding in Driving VLMs}
\author{Finn Rasmus Sch\"afer\\
Professorship of Autonomous Vehicle Systems\\
TU Munich\\
{\tt\small finn.schaefer@tum.de}
\and
Kaan Becker\\
Professorship of Autonomous Vehicle Systems\\
TU Munich\\
\and
Yuan Gao\\
Professorship of Autonomous Vehicle Systems\\
TU Munich\\
\and
Dingrui Wang\\
Professorship of Autonomous Vehicle Systems\\
TU Munich\\
\and
Mattia Piccinini\\
Professorship of Autonomous Vehicle Systems\\
TU Munich\\
\and
Stephan G\"unnemann\\
Data Analytics and Machine Learning Group\\
TU Munich\\
\and
Sebastian Schmidt\\
Data Analytics and Machine Learning Group\\
TU Munich\\
\and
Johannes Betz\\
Professorship of Autonomous Vehicle Systems\\
TU Munich\\
}
\begin{document}
\twocolumn[{%
\renewcommand\twocolumn[1][]{#1}%
\maketitle
\vspace{-1.6em}
\begin{center}
\input{fig/tikz/fig_teaser}
\vspace{-0.5cm}
\captionof{figure}{\textbf{Used is not READ.}
\textbf{(a)}~A LiDAR-visible blocker outside the supplied boxes.
\textbf{(b)}~\protocolname: Replace, Erase, Anchor, Degrade.
\textbf{(c)}~Upper: five 2B map interfaces under dark/blurred cameras and the map-probe reference.
Lower: 8B joint versus LiDAR-only distance and radar-only motion, with 95\% intervals.
Both studies: nuScenes-val, three seeds.}
\label{fig:overview}
\end{center}
\vspace{1em}
}]

\begin{abstract}
When poor lighting or blur hides camera detail, LiDAR and radar can still give driving vision-language models (VLMs) distance and motion measurements.
Their benefit depends on how accurately the model reports them, but altering or removing an input shows only that it is \emph{used}, not that it is \emph{read}.
We ask whether VLMs report these measurements accurately and how representation, training, and degraded or missing inputs affect their reporting.
We introduce \textbf{READ} (\textcolor{cTok}{\textbf{R}}eplace, \textcolor{cTok}{\textbf{E}}rase, \textcolor{cTok}{\textbf{A}}nchor, \textcolor{cTok}{\textbf{D}}egrade), which replaces, removes, and degrades inputs and compares answers with rule-based and trained reference readers given the same evidence.
\textbf{\protocolname} evaluates task accuracy, measurement reporting, sensor dependence, and robustness together, exposing failures that accuracy alone can miss.
We also introduce \textbf{\benchname}, a benchmark asking whether LiDAR-observed road regions contain obstacles missing from the supplied detections.
We give a VLM the same top-down grid of laser-beam returns as learned vectors, an image, or text.
Its answers use this grid but only partly read it.
Under simulated camera darkening and blur, a grid-as-text model reaches 69.1\% balanced accuracy, 14.1 points above a baseline without the grid but below a reference reader given the queried region (94.0\%).
Replacing the grid with another scene's lowers its accuracy by 17.2 points, yet answers follow the replacement at a balanced rate of only 63\%.
Reconstruction training can lower the accuracy of learned vectors.
Fogging cameras and LiDAR lowers grid-text accuracy to 51.7\% and degrades even the reference readers.
For learned vectors, removing cameras costs more than replacing them, overstating dependence on camera content.
Learned object vectors report motion direction more reliably than velocity, while a larger VLM given the target object reports distance and motion.
\end{abstract}
\section{Introduction}
\label{sec:intro}
\emph{Is the path 15--25 meters ahead free?}
A vision-language model (VLM) may receive camera images and object detections to answer this question.
An obstacle can occupy the queried region without appearing in those detections. Further modalities can provide more information.  
In \cref{fig:overview}a, LiDAR records laser-beam returns from such an obstacle, providing evidence that the supplied object list misses.

LiDAR and radar can supplement camera images with measurements of geometry and motion.
These measurements are particularly relevant when poor lighting, blur, or adverse weather obscures camera evidence~\cite{bijelic2020fog}.
Sensor noise and adverse weather can also degrade these measurements~\cite{hahner2021fog}.
The benefit of additional sensor inputs, therefore, depends on both the evidence that remains available and on how accurately the model reports it.

Existing interfaces present sensor measurements to VLMs as learned vectors~\cite{yang2023lidarllm} or textual perception outputs~\cite{lubberstedt2025v3lma,mao2024agentdriver}.
Prior work measures \emph{input influence}~\cite{frank2021crossmodal,parcalabescu2023mmshap}, while DriveBench evaluates corrupted and absent camera inputs~\cite{xie2025drivebench} and Radar4D-VLM tests radar dependence~\cite{han2026radar4dvlm}.
These checks show that an input is \emph{used}, but not that it is \emph{read}: a model can respond to changed measurements while still reporting an inaccurate value.
Removing an input also changes the input, so any subsequent loss cannot be attributed solely to the removed content.
Under degraded sensing, comparisons with reference readers are needed to check whether failures occur without a language interface.

\textbf{Separating used from read.}
To assess whether answers accurately reflect the supplied evidence, we introduce \protocolname, an evaluation protocol combining \textbf{R}eplace, \textbf{E}rase, \textbf{A}nchor, and \textbf{D}egrade (\cref{fig:overview}b).
We assess \emph{input changes}, \emph{answer accuracy} and \emph{predictions} from rules or trained models given specified evidence, which serve as \emph{reference readers}.
Simulated fog extends this evaluation to conditions in which adverse weather also alters LiDAR measurements.

\textbf{Occupancy beyond supplied detections.}
To apply this protocol to the opening question (``\emph{Is the path 15--25 meters ahead free?}'') across scenes, we introduce \textbf{\benchname}, a benchmark for occupancy beyond supplied detections.
It contrasts regions containing obstacles that are absent from the supplied detections with regions observed to be free, keeping regions with insufficient observations separate.
For such obstacles, the boxes alone answer correctly in only 3\% of cases, versus 97\% for a simple rule on raw LiDAR (\cref{tab:answerability}).
We summarize the laser-beam returns in a top-down grid, the \emph{LiDAR map}, and supply the same cell values as learned vectors, an image, or grid text.
This shared input lets us compare how the interfaces report the same evidence.

\textbf{Used, but only partly read.}
Applying \protocolname\ shows that sensitivity to an input overstates how accurately it is reported.
Under simulated camera darkening and blur, replacing the LiDAR map with another scene's map lowers grid-text accuracy by 17.2 points, yet the answers follow the replacement map at a balanced rate of only 63\%.
For vectors trained without reconstruction, removing the cameras costs more than replacing their content, so a removal loss cannot be assigned to camera content alone.
Grid text has higher mean accuracy (69.1\%) than vectors first trained to reconstruct the grid (58.9\%), both below a trained reference model given the queried region (94.0\%), and skipping reconstruction yields a mean accuracy similar to text.
Simulated fog also lowers reference-reader accuracy, so this failure is not specific to the language interface.
Beyond binary occupancy, learned object vectors can correctly report motion direction while misreporting the velocity magnitude.
In a separate study with the target already chosen, a larger VLM trained on LiDAR and radar measurements for that object reports both distance and motion, with motion accuracy below radar alone.

\noindent Our contributions are:
\begin{itemize}
\item \textbf{An evaluation protocol with explicit interpretations.} \protocolname\ specifies what input changes and reference comparisons establish about sensor influence, reporting accuracy and robustness (\cref{sec:measure}).
\item \textbf{Occupancy questions beyond supplied detections.} \benchname\ tests LiDAR evidence missing from supplied detections and requires observations for regions to count as free (\cref{sec:freespace}).
\item \textbf{Sensitivity without accurate reporting.} Sensitivity to an input overstates how accurately it is reported, and removal overstates dependence on its content. Reconstruction training can lower the accuracy of learned vectors, while a larger model with the target supplied reports both distance and motion (\cref{sec:map,sec:experiments}).
\end{itemize}

\section{Related Work}
\label{sec:related}
\textbf{Sensor representations and numerical reporting.}
LiDAR-LLM~\citep{yang2023lidarllm} aligns point features with language. Driving interfaces also supply features of top-down maps or detected objects~\citep{winter2025bevdriver,wei2026lvldrive,wang2025omnidrive,bai2024atlas,duan2024prompting}.
Textual perception outputs~\citep{lubberstedt2025v3lma,mao2024agentdriver,hwang2024emma} and rendered depth images~\citep{han2026d3vl,kirchner2025depthvision} provide other paths to the answering model.
LLMTime~\citep{gruver2023llmtime} serializes numbers as digits, while xVal~\citep{golkar2024xval} embeds numerical values continuously.
MMDrive~\citep{mmdrive2025} fuses LiDAR, occupancy, and text representations with weights conditioned on the question.
In contrast, we supply the same grid values as learned vectors, text, and images, holding the measurements fixed across formats.

\textbf{Input influence and accurate reporting.}
\citet{frank2021crossmodal} use input ablations to measure cross-modal influence. MM-SHAP~\citep{parcalabescu2023mmshap} measures modality contributions independently of task accuracy.
GeoSR~\citep{zhang2026geosr} finds limited benefits from adding image-derived geometry through naive fusion and improves its use through masking and gated fusion.
Radar4D-VLM~\citep{han2026radar4dvlm} tests radar dependence through zeroing, shuffling within scenes, and temporal controls.
VIGIL~\citep{xiao2026vigil} masks attention from text to visual tokens during post-training and compares this intervention with black, blurred, and shuffled images.
DriveBench~\citep{xie2025drivebench} evaluates corrupted and absent images. LiDAR-Hallu~\citep{yang2026lidarhallu} pairs identical prompts with scenes requiring opposite answers, continuing earlier controlled VQA tests~\citep{goyal2017vqav2,johnson2017clevr}.

\citet{fu2025hidden} compare VLM answers with information recovered from representations, while \citet{tong2024eyes} study encoder failures.
\citet{hamilton2026weather} find that linear probes and caption metrics rank radar representations differently.
\protocolname\ brings input interventions and reference comparisons together to distinguish sensitivity, accurate reporting, and performance when inputs are missing, with reference conditions and valid substitution targets stated explicitly.

\textbf{Occupancy questions and available evidence.}
NuScenes-QA~\citep{qian2024nuscenesqa} and DriveLM~\citep{sima2024drivelm} use scene graphs, and B4DL~\citep{choi2025b4dl} evaluates spatio-temporal LiDAR question answering.
SpatialLiDAR-LM~\citep{park2026spatiallidar} derives coordinates from retrieved local geometry, and its benchmark also includes maneuver-feasibility questions.
Occupancy supplies scene representations or training supervision in driving models~\citep{wei2024occllama,liu2025occvla,azevedo2027bevforcing}.
Questions defined over annotated objects cannot assess occupancy caused by obstacles outside that object set.
\benchname\ addresses this gap by selecting occupied regions outside both annotated and supplied detection boxes, using LiDAR segmentation from Panoptic nuScenes~\citep{fong2022panoptic} to construct the targets.
Free regions require supporting ray observations, so insufficiently observed regions cannot be counted as free.

\section{Evaluating Sensor Grounding}
\label{sec:setup}\label{sec:questions}

To evaluate sensor grounding, we investigate whether a driving VLM accurately reports what its sensor inputs measure.
Task accuracy alone does not answer this: a model can be correct from cameras or priors, and its answers can change with a sensor input without reporting it correctly.
We therefore introduce three parts: a protocol that separates these cases, questions that the sensor can answer but the supplied detections cannot, and interfaces that present the same measurements in different forms.
We apply \protocolname\ (\cref{sec:measure}) to \emph{road occupancy} (\cref{sec:freespace}) and to \emph{object distance and radial velocity} (\cref{sec:object_questions}).
Unlike driving question answering over annotated objects, these answers require either evidence absent from the supplied detections or metric values, and each can be checked against the supplied measurements.
We run two studies.
In the \emph{scene study}, the VLM receives six camera views, supplied detections, and a LiDAR map of the scene.
In the \emph{supplied-object study}, it receives only the LiDAR or radar measurements of one target object, or both.

\begin{figure*}[t]
\centering
\input{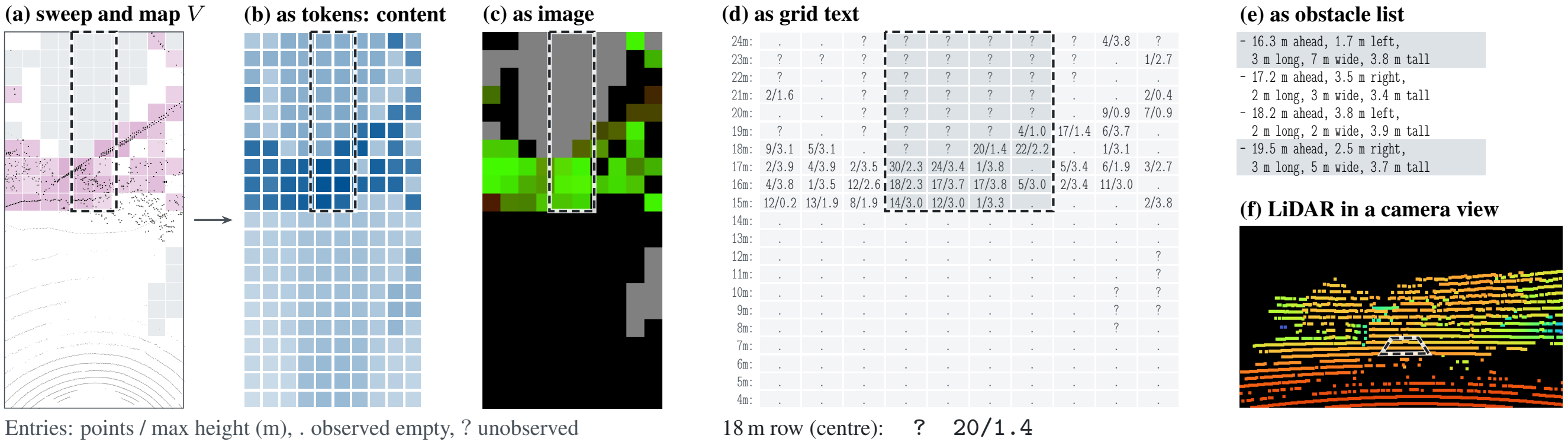}
\vskip -0.3 cm
\caption{\textbf{The running example in each sensor format.}
(a) Sweep and map, (b) aligned-token PCA, (c) image, (d) grid text, (e) obstacle list, (f) LiDAR in a camera view.
Dashed outlines mark the region or overlapping cells. Grid symbols: \cref{app:inputs}.}
\label{fig:forms}
\end{figure*}

\textbf{Definitions and Representations.}
The model receives a \emph{question prompt} and sensor inputs, its \emph{supplied evidence}, and generates its answer in text.
The \emph{LiDAR map} summarizes raw laser-beam returns in a top-down grid of return counts, heights, and observation status, with 210 one-meter cells (\cref{fig:forms}a).

\par

\phantomsection\label{sec:map}\label{sec:raster}
\textbf{The same map in different forms.}
We supply the same cell values in three forms.
\emph{Learned tokens} embed each cell as an input vector, visualized in \cref{fig:forms}b.
The \emph{image} encodes the cell values as colored squares (\cref{fig:forms}c).
\emph{Grid text} prints them with coordinates and a legend (\cref{fig:forms}d).
Tokens and image each supply 210 input tokens.

\phantomsection\label{sec:alignment}
Learned tokens come in two variants.
\emph{Aligned tokens} first receive \emph{reconstruction training}: before task training, they learn to reproduce the grid text through the frozen VLM, following common practice for connecting new inputs to a language model~\cite{liu2023llava}.
\emph{Unaligned tokens} skip this stage and learn through task adaptation alone.
Comparing the two tests whether learning to reproduce the sensor input improves later reporting.

The \emph{detection obstacle list} (\cref{fig:forms}e) additionally groups connected cells outside detection boxes and prints their positions and extents, dropping observation status.
Its comparison therefore includes preprocessing.
\emph{Projected raw LiDAR in camera views} (\cref{fig:forms}f) is a separate interface with different source information.

\textbf{Object representations.}
In the scene study, detections are supplied as learned tokens that encode point features and detection attributes, or as text records that print measured object fields (\cref{app:detector_encoding}).
Aligned detection tokens receive preliminary training to reproduce the textual object fields.
In the supplied-object study, a projector converts the object's sensor features into four learned input embeddings (\cref{app:supplied_encoding}).

\subsection{READ Interventions and Scoring}
\label{sec:properties}\label{sec:measure}

A sensor-grounding claim needs more than task accuracy.
\protocolname\ therefore asks four separate questions of the same model: whether its answers respond to different sensor content, how it behaves when an input is missing, whether the measurements support correct answers that the VLM misses, and how accuracy changes as input quality deteriorates.
\Cref{tab:read} summarizes the four components, which are evaluated separately.

\begin{table}[!htbp]
\centering
\caption{\textbf{READ comparisons and the questions they address.}}
\vspace{-0.2cm}
\label{tab:read}
\nonfiguretabstyle
\setlength{\tabcolsep}{4.1pt}
\begin{tabular}{>{\raggedright\arraybackslash}p{.18\linewidth}>{\raggedright\arraybackslash}p{.34\linewidth}>{\raggedright\arraybackslash}p{.38\linewidth}}
\toprule
\nonfigureheader
\textbf{Component} & \textbf{Comparison} & \textbf{Question addressed}\\
\midrule
Replace & Substitute the specified input with evidence from another scene & \emph{Do answers respond to different sensor content?}\\
Erase & Remove, mask, or zero the specified input & \emph{How does the model behave when that input is missing or suppressed?}\\
Anchor & Compare VLM accuracy with specified reference readers & \emph{Can the measurements support correct answers that the VLM misses?}\\
Degrade & Corrupt the specified input at a stated severity & \emph{How does accuracy change as input quality deteriorates?}\\
\bottomrule
\end{tabular}
\end{table}\par

Replacement keeps the input present and retains other inputs unless stated otherwise.
Removal can also change the input sequence, so comparison with replacement helps distinguish these effects from responses to changed scene content.
We apply camera darkening, blur, and simulated fog while keeping task targets fixed.
References receiving degraded measurements check whether corruption also makes the task harder without a language interface.

\textbf{Reference readers.}
We specify each reader's inputs, training, and any region or object supplied directly, since these conditions can simplify the task.
The \emph{map rule} marks a region occupied if any overlapping cell has at least three obstacle-height returns.
The list rule checks printed obstacle extents in the list (\cref{fig:forms}e) and supplied boxes.
The \emph{map probe} is a logistic regression classifier fitted on training scenes.
The probe receives the queried region directly, whereas the VLM must locate it in the full map.

\textbf{Predictions and task accuracy.}
For item $i$, $x_i=(q_i,e_i)$ contains the question prompt $q_i$ and supplied evidence $e_i$.
We compare the requested decision or value $\hat y_i$ extracted from the generated answer with its target $y_i$.
Extraction rules are given in \cref{app:study_protocol}.

For occupancy (\cref{sec:freespace}), task accuracy $A$ is \emph{balanced accuracy}, the mean accuracy on occupied and free questions.
Supplied-object motion direction uses the same averaging over approaching, near-zero, and receding classes.
Identifiers and categories must match exactly, while distance and radial velocity must be within 2\,m and 1\,m/s.

\textbf{Paired input changes.}
We pair each original prediction with the prediction after an input intervention.
For condition $k$, the changed input is $x_i^{(k)}=(q_i,e_i^{(k)})$, with evidence $e_i^{(k)}$ and prediction $\hat y_i^{(k)}$.
For $N$ paired predictions, the \emph{answer-change rate} is
\begin{equation}
C_k=\frac{1}{N}\sum_{i=1}^{N}\mathbf{1}[\hat y_i^{(k)}\neq\hat y_i].
\label{eq:answer_change}
\end{equation}
Accuracy loss is the accuracy on original inputs minus the accuracy after the intervention, using the original targets in both conditions.
Positive values indicate lower accuracy.
Some wrong answers can become correct while some correct answers become wrong.
Overall accuracy changes little when these gains and losses balance (\cref{sec:exp_map_cameras}).

\textbf{Probe-normalized accuracy.}
We subtract the 50\% constant-answer baseline from VLM and map-probe accuracy on the same questions, then divide the VLM's gain by the probe's gain.
With accuracies $a$ and $p$, \emph{probe-normalized accuracy} is $(a-0.5)/(p-0.5)$.
Zero matches the baseline, and 100\% matches the probe.

\begingroup
\clubpenalty=10000
\widowpenalty=10000
\textbf{Following replacement measurements.}
A changed answer need not follow the replacement measurements.
Retained inputs can conflict with the replacement evidence.

For \emph{occupancy reporting}, we keep scene A's question and replace its map with scene B's.
Scene B is the \emph{donor}.
We apply the map rule to A's queried region in B's map.
When the rule answer differs from A's original task target, we record VLM agreement with that answer.
We compute agreement separately for occupied and free rule answers, then average the two rates equally.

For \emph{numerical reporting} with the target object supplied, a prediction follows the replacement if it is strictly closer to the replacement value than to the original value.
If the original velocity is 14\,m/s and the replacement is 6\,m/s, an 8\,m/s prediction follows the replacement.
It still misses the replacement by 2\,m/s, outside the 1\,m/s tolerance.
\par
\endgroup

\subsection{\benchname: Occupancy Beyond Detections}
\label{sec:interfaces}\label{sec:freespace}
Questions defined over annotated objects cannot assess occupancy caused by obstacles outside that object set.
Such obstacles are exactly where an additional sensor matters: the supplied boxes miss almost all of them, while raw LiDAR returns reveal them (\cref{tab:answerability}).
We therefore introduce \benchname, a benchmark for occupancy beyond supplied detections.

\begin{figure*}[t]
\centering
\input{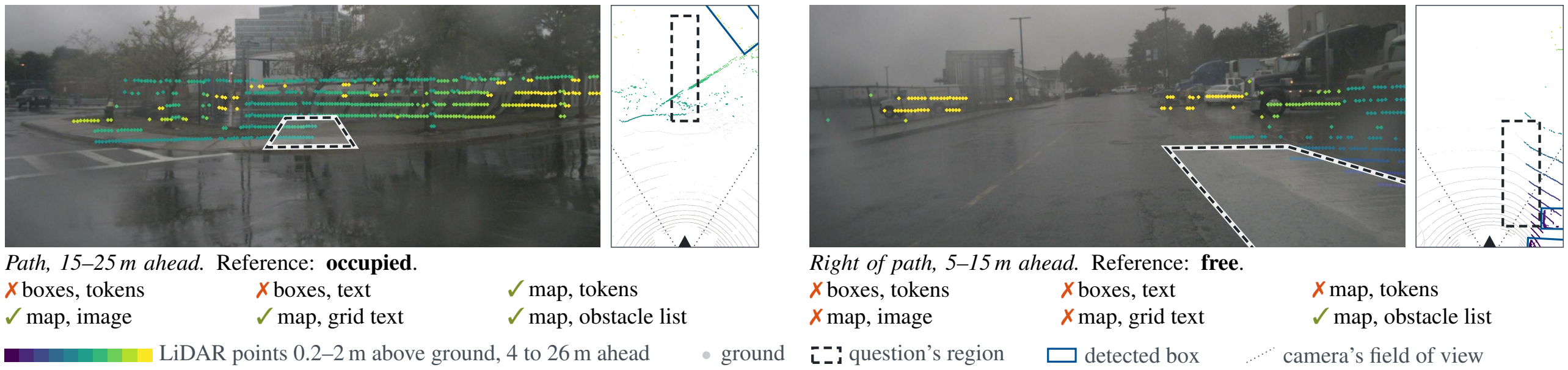}
\vspace{-0.3cm}
\caption{\textbf{\benchname\ examples.}
Each example asks whether the marked region is free: occupied outside supplied boxes (left), observed-free (right).
Camera and bird's-eye views use dashed region outlines and blue detection boxes.
Answers: 2B, development, seed 1, dark/blurred cameras. Map tokens are aligned.}
\label{fig:examples}
\end{figure*}

\textbf{Occupancy questions.}
\benchname\ asks whether a specified road region is free.
Regions lie along the \emph{path}, a 2.5\,m-wide straight corridor aligned with the vehicle's heading.
Each question specifies a segment of the path, or an adjacent region on its left or right, at 5--15 or 15--25\,m ahead.
\Cref{fig:examples} shows the queried regions and their occupancy targets (``Reference'').

\par

\textbf{Occupancy targets.}
We construct targets separately, using LiDAR segmentation to distinguish obstacle returns from ground~\citep{fong2022panoptic}.
A region is \emph{occupied} with at least three obstacle returns 0.2--2.0\,m above local ground.
An \emph{observed-free} region has no such returns and requires LiDAR rays at most 0.5\,m above local ground to cross each cell of a separate observation grid.
Regions with \emph{inconclusive} evidence are excluded.
The segmentation labels are used only for targets and are absent from the model inputs.

\textbf{Answerability and selection.}
We first check which region questions can be answered from the available evidence on a separate question pool (\cref{tab:answerability}).
It includes occupied regions with and without annotation-box overlap.
The box reader checks whether a supplied detection box overlaps the queried region.
The untuned LiDAR reader instead counts obstacle-height returns in that region from the raw sweep.
It detects almost all occupied regions outside annotation boxes, which the box reader misses.

\begin{table}[!htbp]
\centering
\caption{\textbf{Occupancy answerability on a separate question pool} (nuScenes-val).
$n$: questions. Scores: fraction answered correctly in each group.
Prior: most frequent training answer for each region type.
Readers: supplied boxes and LiDAR untuned raw sweep.}
\label{tab:answerability}
\nonfiguretabstyle
\setlength{\tabcolsep}{6.4pt} 
\begin{tabular}{lrrrr}
\toprule
\nonfigureheader
\textbf{Region} & \textbf{$n$} & \textbf{Prior} & \textbf{Boxes} & \textbf{LiDAR}\\
\midrule
Occupied, annotation box & 1,315 & 0.53 & 0.99 & 0.98\\
Occupied, no annotation box & 719 & 0.46 & \textbf{0.03} & \textbf{0.97}\\
Free & 2,034 & 0.49 & 0.98 & 0.65\\
\bottomrule
\end{tabular}
\end{table}\par

\benchname\ therefore compares occupied regions outside both annotated and supplied detection boxes with observed-free regions.
All models in each comparison answer the same retained questions.
The observation test, sampling, and label checks are detailed in \cref{app:question_details}.
\Cref{fig:examples} and Suppl. \cref{fig:app_unboxed_examples} give additional visual examples.

\subsection{Object Distance and Motion}
\label{sec:object_questions}\label{sec:detector_interface}\label{sec:object_interface}
Understanding a driving scene also requires knowing how far away surrounding objects are and how they move.
We therefore test whether answers accurately report object distance and radial velocity.
In the scene study, questions identify an object or ask the model to select one from supplied detections.
The VLM receives camera images and the supplied detections, and reports the requested identifier, category, or numerical attributes.

In the supplied-object study, we supply the target object directly to test numerical reporting without object selection.
Here, the VLM receives the question prompt and the supplied object's LiDAR measurements, radar measurements, or both, without camera images.
These inputs exclude explicit box geometry, detection scores, and point counts.

\section{Results}
\label{sec:experiments}
We ask how accurately the VLM reports occupancy from the shared map and whether its answers follow a replaced map (\cref{sec:exp_map}), how they change when cameras are replaced or removed and when fog degrades the inputs (\cref{sec:exp_map_cameras}), and whether numerical values are reported accurately, with and without object selection (\cref{sec:exp_detector,sec:exp_object}).
\Cref{sec:exp_map,sec:exp_map_cameras} apply all four \protocolname\ components of \cref{tab:read}.

\phantomsection\label{sec:training}
\textbf{Setup.}
We fine-tune Qwen3-VL~\cite{qwen3vl2025} with LoRA~\cite{hu2022lora}, using frozen vision towers and Utonia point features~\cite{utonia2026}: the 2B model in the scene study and the 8B model in the supplied-object study.
All map interfaces receive the same 1,000-update budget and 3 seeds.
\Cref{tab:main} gives the primary occupancy comparison on 2,096 nuScenes-val questions.

Unless stated otherwise, occupancy accuracies use dark/blurred cameras, a condition included in training, to assess reporting with reduced camera detail.
We report 95\% bootstrap intervals over scenes and, where applicable, training seeds (\cref{app:recipes}).
Registered comparisons follow plans fixed before inspecting their outcomes, and additional analyses are marked exploratory.
\subsection{Occupancy from LiDAR}
\label{sec:exp_map}\label{sec:exp_raster}

\begin{figure}[!htbp]
\centering
\begin{tikzpicture}
\begin{groupplot}[group style={group size=2 by 1, horizontal sep=0.28cm, y descriptions at=edge left},
  scale only axis, height=3.7cm, ymin=0.00, ymax=8.75, y dir=reverse,
  axis background/.style={fill=cPanel}, axis line style={draw=none}, tick style={draw=none},
  xmajorgrids, grid style={white, line width=0.8pt},
  ticklabel style={font=\scriptsize, text=cMuted}, title style={font=\scriptsize\bfseries, text=cInk, yshift=-3pt, text height=1.6ex, text depth=0.4ex},
  ytick={1.20,2.20,4.10,5.10,6.10,7.10,8.10},
  yticklabels={{Detections as tokens},{Detections as text},{Map as tokens, aligned},{Map as tokens, unaligned},{Map as image},{Map as grid text},{Map as obstacle list}}, yticklabel style={font=\scriptsize, text=cInk}, clip=false]
\nextgroupplot[width=2.6cm, xmin=0.42, xmax=1.0, xtick={0.5,0.7,0.9}, title={(a) Dark/blurred}]
  \fill[cRef, opacity=0.22] (axis cs:0.849,0.0) rectangle (axis cs:0.94,8.75);
  \fill[cTok!40!cPanel] (axis cs:0.5241,1.01) rectangle (axis cs:0.5782,1.39);
  \fill[cTok, draw=white, line width=0.6pt] (axis cs:0.5495,1.20) circle (2.4pt);
  \fill[cTxt!40!cPanel] (axis cs:0.5957,2.01) rectangle (axis cs:0.6606,2.39);
  \fill[cTxt, draw=white, line width=0.6pt] (axis cs:0.6281,2.20) circle (2.4pt);
  \fill[cTok!40!cPanel] (axis cs:0.5277,3.91) rectangle (axis cs:0.679,4.29);
  \fill[cTok, draw=white, line width=0.6pt] (axis cs:0.5894,4.10) circle (2.4pt);
  \fill[cTok!40!cPanel] (axis cs:0.6416,4.91) rectangle (axis cs:0.729,5.29);
  \fill[cTok, draw=white, line width=0.6pt] (axis cs:0.6882,5.10) circle (2.4pt);
  \fill[cImg!40!cPanel] (axis cs:0.6,5.91) rectangle (axis cs:0.693,6.29);
  \fill[cImg, draw=white, line width=0.6pt] (axis cs:0.6465,6.10) circle (2.4pt);
  \fill[cTxt!40!cPanel] (axis cs:0.6354,6.91) rectangle (axis cs:0.7438,7.29);
  \fill[cTxt, draw=white, line width=0.6pt] (axis cs:0.6907,7.10) circle (2.4pt);
  \fill[cTxt!40!cPanel] (axis cs:0.8279,7.91) rectangle (axis cs:0.8904,8.29);
  \fill[cTxt, draw=white, line width=0.6pt] (axis cs:0.8604,8.10) circle (2.4pt);
  \coordinate (nomapheader) at (axis cs:0.42,0.35);
  \coordinate (mapheader) at (axis cs:0.42,3.25);
\nextgroupplot[width=1.9cm, xmin=0, xmax=48, xtick={0,20,40}, title={(b) Map swap}]
  \node[font=\scriptsize, text=cMuted] at (axis cs:24,1.20) {no map};
  \node[font=\scriptsize, text=cMuted] at (axis cs:24,2.20) {no map};
  \fill[cTok!40!cPanel] (axis cs:0.8999999999999999,3.91) rectangle (axis cs:16.580000000000002,4.29);
  \fill[cTok, draw=white, line width=0.6pt] (axis cs:7.48,4.10) circle (2.4pt);
  \fill[cTok!40!cPanel] (axis cs:11.78,4.91) rectangle (axis cs:21.05,5.29);
  \fill[cTok, draw=white, line width=0.6pt] (axis cs:16.7,5.10) circle (2.4pt);
  \fill[cImg!40!cPanel] (axis cs:4.35,5.91) rectangle (axis cs:15.340000000000002,6.29);
  \fill[cImg, draw=white, line width=0.6pt] (axis cs:9.9,6.10) circle (2.4pt);
  \fill[cTxt!40!cPanel] (axis cs:11.469999999999999,6.91) rectangle (axis cs:22.8,7.29);
  \fill[cTxt, draw=white, line width=0.6pt] (axis cs:17.150000000000002,7.10) circle (2.4pt);
  \fill[cTxt!40!cPanel] (axis cs:28.599999999999998,7.91) rectangle (axis cs:35.63,8.29);
  \fill[cTxt, draw=white, line width=0.6pt] (axis cs:32.21,8.10) circle (2.4pt);
\end{groupplot}
\fill[cGrid!85] ($(group c1r1.west |- nomapheader)+(-3.4,.14)$) rectangle ($(group c2r1.east |- nomapheader)+(0,-.14)$);
\node[anchor=west,font=\scriptsize\bfseries,text=cInk,inner sep=0] at ($(group c1r1.west |- nomapheader)+(-3.28,0)$) {No LiDAR map};
\fill[cGrid!85] ($(group c1r1.west |- mapheader)+(-3.4,.14)$) rectangle ($(group c2r1.east |- mapheader)+(0,-.14)$);
\node[anchor=west,font=\scriptsize\bfseries,text=cInk,inner sep=0] at ($(group c1r1.west |- mapheader)+(-3.28,0)$) {With the LiDAR map};
\node[font=\scriptsize, text=cMuted, anchor=north, align=center] at ($(group c1r1.south)+(0,-0.42)$) {Balanced accuracy\\(chance 0.5)};
\node[font=\scriptsize, text=cMuted, anchor=north, align=center] at ($(group c2r1.south)+(0,-0.42)$) {Accuracy loss\\(points)};
\fill[cRef, opacity=0.22] ($(group c1r1.south west)+(-3.4,-0.52)$) rectangle ++(0.3,-0.18);
\node[anchor=north west, font=\scriptsize, text=cMuted, inner sep=0, align=left] at ($(group c1r1.south west)+(-3.0,-0.50)$) {map rule to probe,\\no language model};
\end{tikzpicture}
\vspace{-0.4cm}
\caption{\textbf{Occupancy accuracy and response to map replacement.}
2B, \benchname, nuScenes-val, 149 scenes, 2,096 questions, dark/blurred cameras.
(a) Balanced accuracy. (b) Loss after replacing the map with another scene's map, in accuracy points.
Dots: three-seed means, bars: 95\% scene-and-seed intervals. Shading: map rule to probe.}
\label{fig:map}
\end{figure}
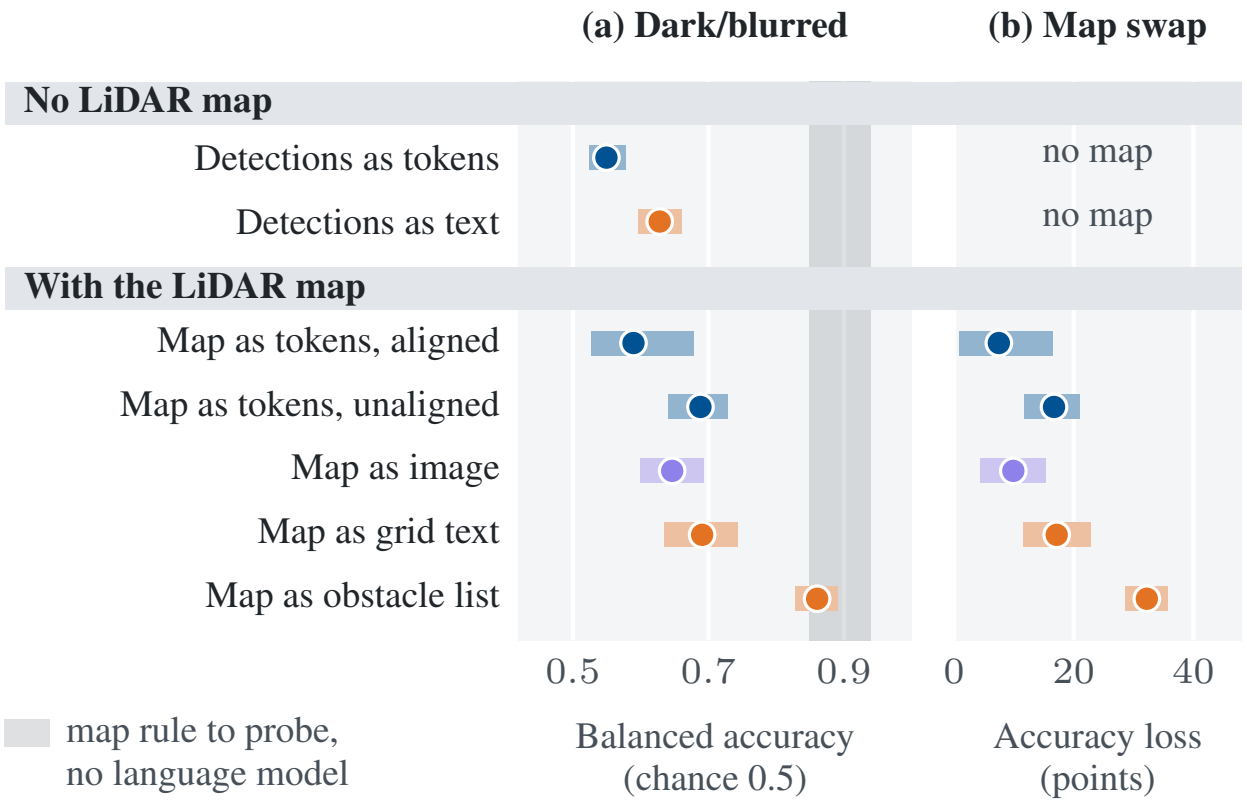

\textbf{The map helps, but reference readers score higher.}
The grid-text model reaches 69.1\%, compared with 55.0\% for the detection-token baseline without a map, a difference of 14.1 [8.1, 20.1] points.
On the same cells, the map rule reaches 84.9\% and the map probe 94.0\% (\cref{fig:map}a).
Both are applied directly to the queried region, so the gap can include failures to find the relevant cells as well as to interpret them.
The gap is already present with clean cameras, and each map form's mean changes by less than three points under the tested darkening and blur.\par

\par

\begin{table*}[t]
\centering
\caption{\textbf{Occupancy accuracy} (2B, nuScenes-val, 149 scenes, 2,096 questions, three-seed means, chance 50\%).
Map-swap loss measures sensitivity and is not ranked (accuracy points, dark/blurred cameras).
Missed box removes overlapping detections from box-covered occupied queries.
Object QA: macro accuracy on development questions about detected objects, clean cameras.}
\vspace{-0.3cm}
\label{tab:main}
\nonfiguretabstyle
\renewcommand{\arraystretch}{0.98}
\setlength{\tabcolsep}{7.6pt} 
\begin{tabular}{ll@{\hspace{6pt}}rrrr@{\hspace{8pt}}rr@{\hspace{8pt}}r}
\toprule
\nonfigureheader
 &  & \multicolumn{4}{c}{\textbf{\benchname\ free space, nuScenes-val}} & \multicolumn{2}{c}{\textbf{\protocolname, dark cameras}} & \textbf{Object QA}\\
\cmidrule(lr){3-6}\cmidrule(lr){7-8}
\nonfigureheader
\textbf{Evidence} & \textbf{Form or reader} & \textbf{Clean} & \textbf{Dark} & \textbf{No cameras} & \textbf{Missed box} & \textbf{\shortstack[r]{Map-swap loss\\(points)}} & \textbf{\shortstack[r]{Probe-normalized\\accuracy (\%)}} & \textbf{Dev., clean}\\
\midrule
\nonfigureheader
\multicolumn{9}{l}{\textbf{\emph{Reference readers: no language model, no cameras}}}\\
Detected boxes & box reader & 49.1 & 49.1 & 49.1 & 49.1 & \NA & $-$2 & 94.8\\
LiDAR map & map rule & 84.9 & 84.9 & 84.9 & 84.8 & \NA & 79 & \NA\\
 & list rule & 84.8 & 84.8 & 84.8 & 84.7 & \NA & 79 & \NA\\
 & map probe & 94.0 & 94.0 & 94.0 & 93.9 & \NA & 100 & \NA\\
\midrule
\nonfigureheader
\multicolumn{9}{l}{\textbf{\emph{Qwen3-VL 2B with six cameras, 1,000 updates}}}\\
Detections & as tokens & 56.7 & 55.0 & 53.8 & 53.3 & \NA & 11 & 84.3\\
 & as aligned tokens & 57.0 & 56.5 & 57.3 & 51.1 & \NA & 15 & 77.1\\
 & as text & 64.7 & 62.8 & 62.2 & 55.8 & \NA & 29 & \textbf{92.9}\\
\addlinespace[2pt]
+ LiDAR map & as aligned tokens & 60.7 & 58.9 & 57.1 & 57.3 & 7.5 & 20 & 84.1\\
 & as unaligned tokens & 70.3 & 68.8 & 60.6 & \underline{66.8} & 16.7 & 43 & 83.9\\
 & as image & 67.3 & 64.7 & 66.3 & 63.0 & 9.9 & 33 & 84.3\\
 & as grid text & \underline{70.9} & \underline{69.1} & \underline{70.6} & 66.6 & 17.2 & \underline{43} & 84.3\\
 & as obstacle list & \textbf{86.2} & \textbf{86.0} & \textbf{85.5} & \textbf{82.8} & 32.2 & \textbf{82} & 84.3\\
\addlinespace[2pt]
+ LiDAR sweep & in camera views & 56.5 & 55.3 & 55.9 & 53.7 & 0.4 & \NA & 84.3\\
\bottomrule
\end{tabular}

\end{table*}\par

\textbf{Answers respond to the map, but only partly follow it.}
Replacing the map lowers every interface's accuracy. \emph{Grid text} loses 17.2 points (\cref{fig:map}b), yet follows the donor-supported answer at a balanced rate of only 63\%.
Original cameras and detections remain and can conflict with the donor map.
\Cref{app:map} gives extended contrasts.

\textbf{Reconstruction training can reduce reporting accuracy.}
In the registered comparison, aligned tokens reach 58.9\%, a difference of $-10.1$ [$-18.8$, $-0.1$] points from grid text (unrounded means).
Skipping reconstruction raises token accuracy to 68.8\%, a gain of 9.9 [0.6, 17.7] points in the exploratory paired comparison.
The same recipe lowers detection-token accuracy on object questions by 7.2 [5.1, 9.4] points.
\emph{Learning to reproduce the sensor input therefore does not ensure better subsequent answers.} The preliminary stage asks for full-grid reconstruction, while occupancy questions ask about a selected region. Both arms inherit pretrained components, so this comparison tests the added stage rather than shared pretraining (\cref{sec:exp_negative}).

\begin{table}[!b]
\vspace{-0.2cm}
\centering
\caption{\textbf{Camera substitution and removal} (nuScenes-val, 149 scenes, three seeds, exploratory).
Loss: clean minus condition in accuracy points, with paired scene-and-seed 95\% intervals.
$C_{\mathrm{replace}}$: answer-change rate (\%) under camera replacement, seeds pooled.
Negative losses are gains.}
\vspace{-0.3cm}
\label{tab:camera_swap}
\nonfiguretabstyle
\setlength{\tabcolsep}{3pt}
\begin{tabular}{lrrr}
\toprule
\nonfigureheader
\textbf{Map form} & \textbf{Swap loss} & \textbf{Removal loss} & \textbf{$C_{\mathrm{replace}}$}\\
\midrule
Aligned tokens & $0.64\,[0.01, 1.32]$ & $3.63\,[1.25, 5.54]$ & 3.21 \\
Unaligned tokens & $0.38\,[-0.47, 1.16]$ & $9.67\,[4.65, 16.28]$ & 4.74 \\
Image & $0.78\,[-0.04, 1.65]$ & $1.04\,[-0.19, 2.21]$ & 5.39 \\
Grid text & $-0.03\,[-0.75, 0.65]$ & $0.31\,[-1.86, 2.36]$ & 3.59 \\
Obstacle list & $-0.19\,[-0.86, 0.36]$ & $0.72\,[-0.26, 1.77]$ & 2.19 \\
\bottomrule
\end{tabular}

\end{table}\par
\begingroup
\clubpenalty=10000
Unaligned tokens have a mean similar to grid text, but their paired interval allows differences of about 5 points in either direction.
An exploratory one-seed control changes the starting checkpoint, bringing the aligned tokens and grid text to 67.4\% and 68.0\%, respectively.
The observed disadvantage thus depends on alignment and the starting checkpoint, so a general token--text ranking is inappropriate.
\par
\endgroup

\begin{figure*}[!t]
\centering
\input{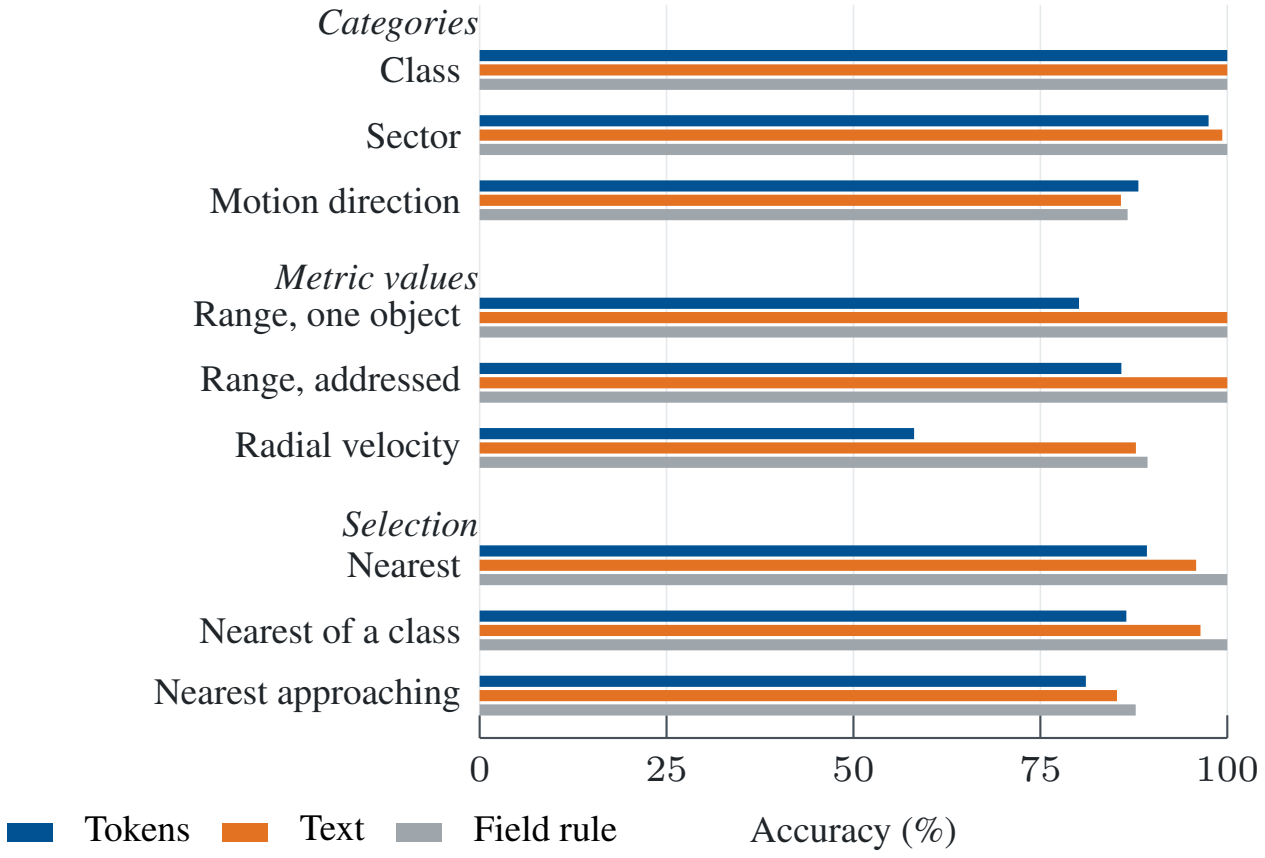}
\vspace{-0.45cm}
\caption{\textbf{Numerical precision from detector tokens and text.}
(a) Radial velocity of the green-boxed car, seed 1. (b) Three-seed mean accuracy by question family.
2B, development, clean cameras, 3,960 questions. Motion rows use 300 radar-supported objects.}
\label{fig:tokens}
\end{figure*}\par

\begin{figure*}[!t]
\centering
\input{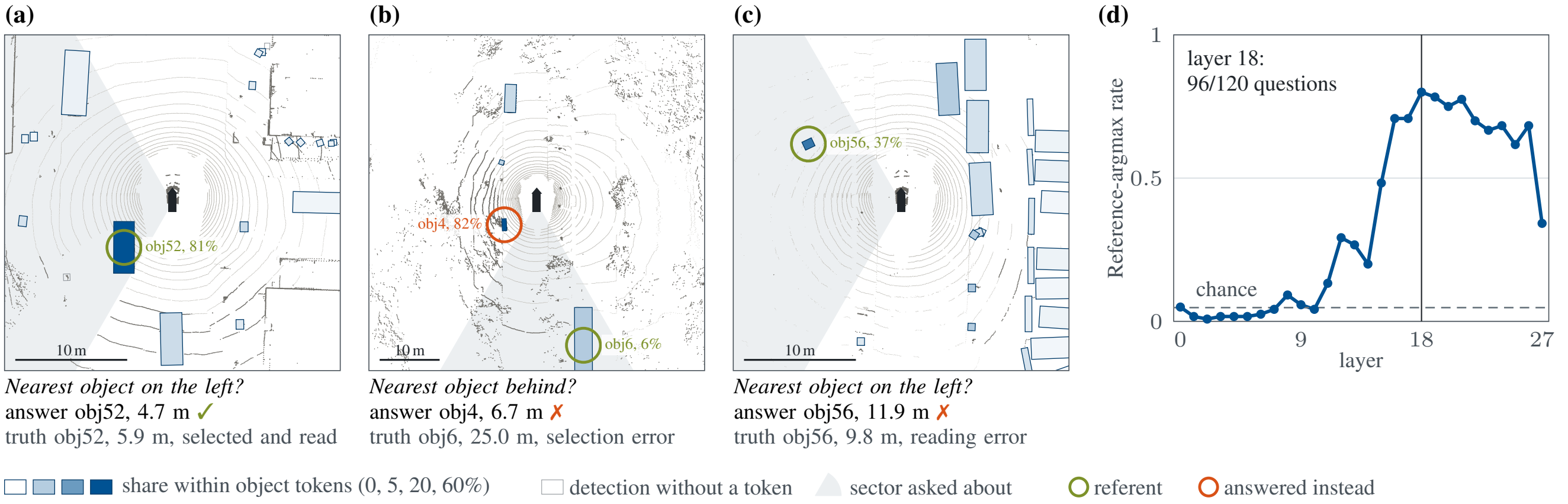}
\vspace{-0.3cm}
\caption{\textbf{Replayed object attention and saved answers.}
(a--c) Replayed layer-18 head means at the last prompt token, normalized over all valid object tokens.
(d) Reference-argmax frequency by layer on 120 development questions.
Views: $\pm$15\,m ($\pm$28\,m in b). LiDAR-only 2B, class-free selection, exploratory.
Extraction and samples: \cref{app:attention_extraction}.}
\label{fig:attention}
\end{figure*}\par

\textbf{Preprocessing simplifies the question.}
The obstacle list reaches 86.0\%, close to the list rule's 84.8\%.
Because the list already groups obstacle cells (\cref{sec:map}), its score reflects the combined preprocessing and presentation pipeline.

In the observed-free case of \cref{fig:examples}, returns about 0.3\,m above estimated ground lead most interfaces to answer occupied.
The grid uses raw returns, whereas the targets use segmentation to distinguish ground from obstacles.

\subsection{Missing and Degraded Inputs}
\label{sec:exp_map_cameras}
\textbf{Camera removal costs more than camera replacement.}
For unaligned tokens, losses relative to clean cameras are 0.38 points for replacement, 1.89 for black frames, and 9.67 for removal on the same questions (\cref{tab:camera_swap}).
Replacement and black frames preserve image slots. \emph{Removal also deletes image tokens and view labels, shifts later inputs, and creates a condition unseen in training}. Its larger loss, therefore, cannot be attributed solely to useful camera content. Same-checkpoint map erasure was not measured.\par
\textbf{Accuracy can hide changed answers.}
For unaligned tokens, camera replacement gives an answer-change rate of 4.74\%, with 2.56\% of answers changing from correct to incorrect and 2.18\% from incorrect to correct, while the mean loss in balanced accuracy is 0.38 [$-0.47$, 1.16] points.
At seed 1, these changes exceed those from replaying unchanged inputs with shuffled batches (\cref{app:mechanism_status}).

\textbf{LiDAR fog also lowers reference accuracy.}
Simulated fog on the cameras alone costs each tested map form less than two points relative to clean cameras.
With the cameras already fogged, adding fog to the sweep before ground re-estimation and map rebuilding reduces grid-text accuracy by 17.9 [13.5, 22.0] points, to 51.7\%.
The map rule falls from 84.9\% to 60.8\%, mostly by calling free regions occupied: its correct-free rate drops from 70.3\% to 24.8\%, while occupied recall remains 96.8\%.
This reference failure qualifies an explanation based solely on the language interface.
Matched probe and list results are in \cref{app:fog}, and natural night and rain scenes are in Suppl. \cref{fig:app_weather}.

\subsection{Numerical Reporting}
\label{sec:exp_detector}
\textbf{Correct motion direction can accompany an inaccurate velocity.} The car in \cref{fig:tokens}a has reference velocity $+14.0$\,m/s. Text reports $+14.0$, while tokens report $+10.2$.
Across three development seeds, tokens and text have similar class, sector, and motion-direction accuracy, but velocity within the fixed 1\,m/s tolerance is 58\% versus 88\% (\cref{fig:tokens}b).
This identifies a numerical reporting failure under the tested interface and training recipe.

\textbf{Correct selection can precede an inaccurate distance.}
On an exploratory LiDAR-only 2B checkpoint, 21 of 87 saved answers naming the correct object miss its range by more than 2\,m (\cref{fig:attention}).
Replayed reference-object attention share associates with correct saved selection ($\rho=0.75$) and smaller range error after correct selection ($\rho=-0.50$).
These 120 questions from 20 development scenes show that attention to the referent can coexist with numerical errors. Intervals and replay limitations are in \cref{app:attention_extraction}.

\subsection{With the Object Supplied}
\label{sec:exp_object}
\begin{table}[t]
\centering
\caption{\textbf{Supplied-object replication} (8B, three-seed means, 100 nuScenes-val scenes).
Distance: 1,895 objects $\geq15$\,m away. Motion: 2,231 radar-supported objects, chance $1/3$.}
\label{tab:object}
\nonfiguretabstyle
\vspace{-0.2cm}
\setlength{\tabcolsep}{7.8pt} 
\begin{tabular}{lrrr}
\toprule
\nonfigureheader
 & \textbf{Far distance} & \multicolumn{2}{c}{\textbf{Radial motion}}\\
\cmidrule(lr){3-4}
\nonfigureheader
\textbf{Object embeddings} & \textbf{$\leq$2\,m} & \textbf{Bal.\,acc.} & \textbf{$\leq$1\,m/s}\\
\midrule
LiDAR only & 0.805 & 0.479 & 0.530\\
Radar only & 0.076 & 0.861 & 0.905\\
LiDAR + radar & 0.809 & 0.836 & 0.866\\
Joint, LiDAR dropout & 0.807 & 0.824 & 0.854\\
\bottomrule
\end{tabular}

\vspace{-0.1cm}
\end{table}\par
\emph{Learned embeddings can preserve both distance and motion when the target object is supplied.}
In \cref{tab:object}, LiDAR alone is stronger for distance and radar alone for motion, while the joint interface reports both: 80.9\% of far distances within 2\,m and 86.6\% of velocities within 1\,m/s.
Distance remains near LiDAR-only, with motion below radar-only.

Seed-1 answers follow donor LiDAR for distance in 99.1\% of cases and donor radar for velocity in 87.2\%.
Replacing either sensor affects reporting of the other quantity.
The cross-effect intervals do not all fit within the registered five-point margin, leaving open whether accuracy for the other quantity is preserved within it.
A one-seed 2B replication also leaves open whether joint motion-direction accuracy stays within five points of radar alone (\cref{app:thesis}).

\textbf{Missing-input behavior can be trained.}
Zeroing LiDAR disrupts velocity reporting even with radar present. Training another joint arm with LiDAR zeroed on 30\% of motion questions raises missing-LiDAR velocity accuracy from 32.9\% to 89.3\%, a gain of 56.4 [49.3, 63.5] points.
The improvement applies to the missing-input pattern used in training. With both sensors present, motion accuracy is lower than the ordinary joint model (\cref{tab:object}).

\begin{figure}[!htbp]
\centering
\begin{tikzpicture}
\begin{axis}[scale only axis, width=4.25cm, height=3.08cm, xmin=0, xmax=100, ymin=0.35, ymax=5.60,
  y dir=reverse, axis line style={draw=none},
  tick style={draw=none}, xtick={0,25,50,75,100},
  xmajorgrids, grid style={cGrid!65}, ticklabel style={font=\scriptsize, text=cMuted},
  xlabel={Complete answers (\%, macro over Q1--Q3)}, xlabel style={font=\scriptsize, text=cMuted},
  ytick={1.00,2.00,3.00,4.00,5.00}, yticklabels={{No radar in selection},{+ median-Doppler rule},{+ learned motion head},{Target supplied (oracle)},{Detector outputs + rules}}, yticklabel style={font=\footnotesize, text=cInk}, clip=false]
  \fill[cRef!55] (axis cs:0,0.71) rectangle (axis cs:57.9,1.29);
  \node[anchor=west, font=\footnotesize, text=cInk, inner sep=2.5pt] at (axis cs:57.9,1.00) {57.9};
  \fill[cRef!55] (axis cs:0,1.71) rectangle (axis cs:62.8,2.29);
  \node[anchor=west, font=\footnotesize, text=cInk, inner sep=2.5pt] at (axis cs:62.8,2.00) {62.8};
  \fill[cTok] (axis cs:0,2.71) rectangle (axis cs:69.2,3.29);
  \node[anchor=west, font=\footnotesize, text=cInk, inner sep=2.5pt] at (axis cs:69.2,3.00) {69.2};
  \fill[cTok!30] (axis cs:0,3.71) rectangle (axis cs:78.7,4.29);
  \node[anchor=west, font=\footnotesize, text=cInk, inner sep=2.5pt] at (axis cs:78.7,4.00) {78.7};
  \fill[cRef!35] (axis cs:0,4.71) rectangle (axis cs:80.0,5.29);
  \node[anchor=west, font=\footnotesize, text=cInk, inner sep=2.5pt] at (axis cs:80.0,5.00) {80.0};
\end{axis}
\end{tikzpicture}
\vskip 0.1 cm
\caption{\textbf{Referent selection and complete-answer accuracy} (8B).
Macro over Q1--Q3, exploratory extension on 150 val scenes, nine phrasings, two seeds. Supplied target is an oracle.}
\label{fig:selection}
\end{figure}
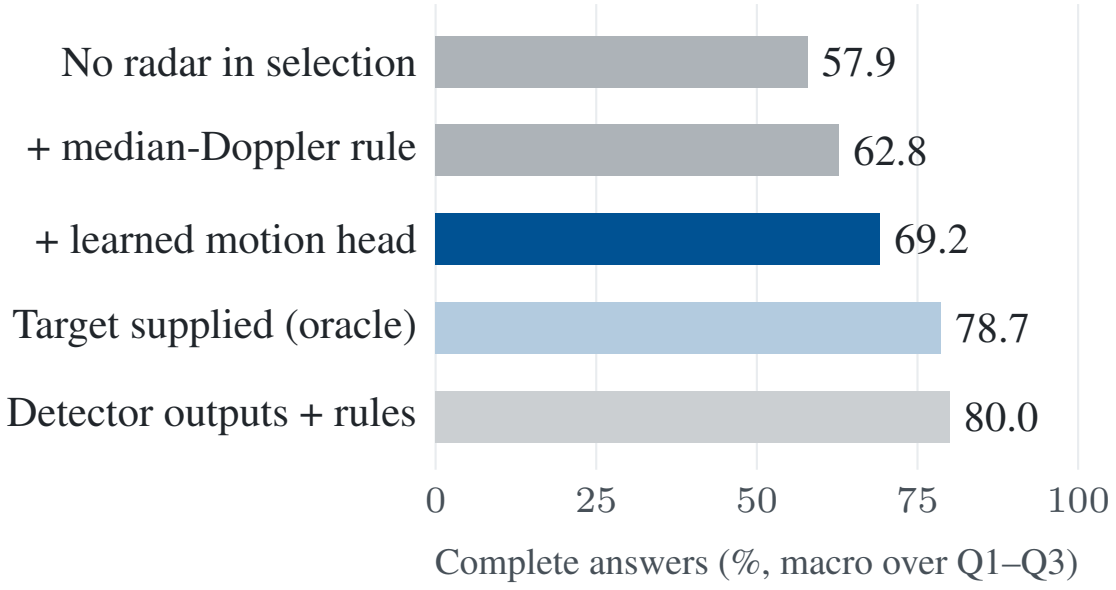

\phantomsection\textbf{Selecting the referent remains a bottleneck.}\label{sec:exp_scene}
The scene-level chain first selects a detection, then reports its distance and velocity through the supplied-object interface.
This exploratory extension reuses previously inspected scenes, including those used to set thresholds.
A complete answer requires the correct object and both values within tolerance. Radar-assisted selection improves complete answers to 69.2\%, below 78.7\% with the target supplied (\cref{fig:selection}).
The detector-plus-rule reference reaches 80.0\%, partly by answering quantities that the chain declines to answer for lack of direct evidence.

\par

\section{Discussion and Conclusion}
\label{sec:discussion}
We introduced \protocolname, which separates sensitivity to sensor inputs from accurate reporting, and \benchname, whose occupancy questions the supplied detections alone cannot answer better than chance.
With \protocolname, grid-text answers changed with a replaced map yet followed it at a balanced rate of only 63\%. Removal overstated dependence on camera content, and reference readers outperformed the VLM on the same map but degraded under fog too.
Our LLaVA-style stage that taught map and detection tokens to reconstruct their inputs lowered their later accuracy by 9.9 and 7.2 points, so reproducing an input does not ensure reporting it.
Detection tokens reported motion direction more reliably than velocity, while a larger model given the target reported distance and motion.

A sensor-grounding claim should therefore show both that answers respond to sensor evidence and that they accurately report the relevant measurements.
Our results concern LiDAR-supported occupancy and the tested models and tasks, not traversability or closed-loop driving.
The 2B and 8B studies differ in model, inputs, training, and referent, leaving the cause of their different outcomes open.
We will release code and trained models (\cref{app:availability}).
\phantomsection\label{sec:release}\label{sec:main_end}

\clearpage
\section*{LLM Usage Statement}
The authors take full responsibility for all submitted content, regardless of any LLM or AI-tool use.
We report the highest level of LLM or AI-tool involvement for each part of the work.
\emph{Generate} (the authors reviewed, edited, or approved tool-generated work, through one-shot or interactive use): writing and editing text (language, restructuring, drafting prose), code and implementation, and data (synthetic data, dataset creation, annotation).
\emph{Assist} (editing or refining author-produced content): figures, diagrams and visual material, and research ideas, hypotheses, claims or conclusions.
The full manuscript, or major parts of it, was given to OpenAI (ChatGPT/GPT), Anthropic (Claude), Google (Gemini) and the Stanford Agentic Paper Reviewer to obtain reviewer-style feedback.

{
    \small
    \bibliographystyle{ieeenat_fullname}
    \bibliography{main}
}

\clearpage
\setcounter{page}{1}
\maketitlesupplementary
\appendix
\crefalias{section}{appendix}
\crefalias{subsection}{appendix}
\crefalias{subsubsection}{appendix}
\setcounter{dbltopnumber}{3}
\makeatletter
\def\FloatBarrier{\par\begingroup\let\@elt\relax
  \edef\@tempa{\@fb@botlist\@deferlist\@dbldeferlist}%
  \ifx\@tempa\@empty\else
    \ifx\@fltovf\relax
      \if@firstcolumn\clearpage\global\@colroom\@colht\global\vsize\@colht
      \else\null\newpage\FloatBarrier\fi
    \else\newpage\let\@fltovf\relax\FloatBarrier\fi
  \fi\endgroup\@fb@topbarrier}
\makeatother
\noindent\textbf{Where to find what.}
The main paper is self-contained, and this supplement is the reference behind it. The table shows where to look. Each row gives one part, its contents, and the section of the paper that it extends.

\begin{center}
\nonfiguretabstyle
\setlength{\tabcolsep}{4pt}
\begin{tabular}{l>{\raggedright\arraybackslash}p{0.655\columnwidth}l}
\toprule
\nonfigureheader
\textbf{App.} & \textbf{Contents} & \textbf{Extends}\\
\midrule
\ref{app:splidsts} & Data splits, detectors, answer parsers, tolerances & Sec.~\ref{sec:measure}, \ref{sec:experiments}\\
\ref{app:unboxed_details} & \benchname\ regions, labels, sampling, examples & Sec.~\ref{sec:freespace}\\
\ref{app:answerability} & Answerability, check of the free labels & Sec.~\ref{sec:freespace}\\
\ref{app:object_questions} & Object questions of the two studies and of the scene-selection extension & Sec.~\ref{sec:object_questions}\\
\addlinespace[3pt]
\ref{app:inputs} & The LiDAR map as tokens, grid text, obstacle list and image, LiDAR in the camera views & Sec.~\ref{sec:setup}\\
\ref{app:detector_encoding} & Detection tokens and text, supplied object & Sec.~\ref{sec:setup}\\
\ref{app:training} & Reconstruction training and task training & Sec.~\ref{sec:setup}, \ref{sec:experiments}\\
\ref{app:uncertainty} & Input changes, donor following, reference readers, bootstrap intervals & Sec.~\ref{sec:measure}, \ref{sec:experiments}\\
\addlinespace[3pt]
\ref{app:map_full} & Occupancy in all conditions on val and development, map replacement & Sec.~\ref{sec:exp_map}\\
\ref{app:start_budget} & Starting checkpoint and training length & Sec.~\ref{sec:exp_map}\\
\ref{sec:exp_negative} & What reconstruction training preserves & Sec.~\ref{sec:exp_map}\\
\ref{app:other_questions} & Missed detections, clearance, regions & Sec.~\ref{sec:exp_map}\\
\addlinespace[3pt]
\ref{app:cameras} & Cameras replaced, blanked or removed, replay of unchanged inputs & Sec.~\ref{sec:exp_map_cameras}\\
\ref{app:fog} & Fog simulation, models and readers under fog & Sec.~\ref{sec:exp_map_cameras}\\
\ref{app:weather} & Night and rain scenes of nuScenes-val & Sec.~\ref{sec:exp_map_cameras}\\
\ref{app:projected} & Projected LiDAR, a VLM without task training & Sec.~\ref{sec:exp_map}\\
\addlinespace[3pt]
\ref{app:tokens_text} & Detection tokens and text per question type & Sec.~\ref{sec:exp_detector}\\
\ref{app:thesis} & Supplied-object study: seeds, 2B repetition, sensor controls & Sec.~\ref{sec:exp_object}\\
\ref{app:scene_selection} & Finding the object before reporting it & Sec.~\ref{sec:exp_object}\\
\ref{app:attention_extraction} & Attention: extraction, samples, limits & Sec.~\ref{sec:exp_detector}\\
\ref{app:boundaries} & Sector boundaries, wrongly named objects & Sec.~\ref{sec:exp_detector}\\
\addlinespace[3pt]
\ref{app:availability} & Code package, plot values, release, compute & Sec.~\ref{sec:discussion}\\
\bottomrule
\end{tabular}
\end{center}

\textbf{Conventions.}
The \emph{scene study} uses Qwen3-VL 2B and the \emph{supplied-object study} uses Qwen3-VL 8B. We name the study, and state the model size only where a result comes from the other model. Accuracies are percentages and differences are percentage points, as in the main text. \Cref{tab:answerability_full,tab:app_object_replication,tab:app_object_cross,tab:app_object_taskb,tab:app_objinputs} extend \cref{tab:answerability,tab:object} and print fractions like them. A value followed by a bracket, such as 8.6 [6.9, 10.4], is an estimate with its 95\% bootstrap interval. The bootstrap resamples whole scenes and, where a result pools training seeds, the seeds as well (\cref{app:uncertainty}). A \emph{registered} comparison follows a plan that was fixed before we inspected its outcome, and every other analysis is \emph{exploratory}.
\section{Tasks, Data and Scoring}
\label{app:validity}\label{app:study_protocol}\label{app:question_details}
\subsection{Data Splits and Evaluation Sets}
\label{app:splidsts}
\textbf{Scenes.}
NuScenes~\cite{caesar2020nuscenes} provides six cameras, a top LiDAR and five radars. We use the first 40 keyframes of each scene. Training uses 630 nuScenes-train scenes, and 70 additional scenes form the development set. Results are reported on nuScenes-val. The occupancy questions use 149 val scenes. The supplied-object study uses 100 val scenes and reserves the remaining 50 for setting thresholds. It also divides the 630 training scenes into 504 for fitting, 42 for checkpoint selection and 84 for an earlier diagnostic (\cref{tab:app_objinputs}). These splits govern our own training and evaluation. We did not verify which scenes the pretrained components saw during their own training.

\textbf{Detections.}
The scene study takes its detections from TransFusion-L~\cite{bai2022transfusion} and keeps those with a score of at least 0.1. The supplied-object study uses CenterPoint~\cite{yin2021centerpoint,openpcdet2020}. We assume that its released weights were fitted on nuScenes-train.

\textbf{Scoring answers.}
The model answers by greedy decoding, and fixed parsers extract the decision or value. For occupancy, the parser (fs\_v1.1) looks for the words \emph{occupied} and \emph{free} and reads a negated word as its opposite, so ``not free'' counts as occupied. If an answer contains neither word or both, a leading ``yes'' counts as free and a leading ``no'' as occupied, because the question is whether the region is free. For clearance, the parser takes the first distance in meters. In the scene study, an answer to an object question must consist of the requested value alone: a number with its unit, one class, sector or motion word, or an object label with a range. An answer that cannot be parsed counts as wrong.

Tolerances are 1\,m for clearance, 2\,m for range and 1\,m/s for velocity. They are fixed choices. Occupancy and three-way motion direction use balanced accuracy, the mean of the per-class accuracies. Class, sector and motion words must match exactly. Evaluation questions use phrasings that were held out of training.
\subsection{\benchname: Regions, Labels and Sampling}
\label{app:unboxed_details}
\textbf{Regions.}
The path is a straight corridor along the vehicle's heading, 2.5\,m wide ($|y|\leq1.25$\,m), from 4 to 25\,m ahead. A question concerns one of six regions: the path, the band to its left or the band to its right, each at 5--15\,m or at 15--25\,m.

\textbf{What counts as occupied.}
An obstacle return is a LiDAR point that belongs to a thing class or to a static segmentation class such as \texttt{manmade}, \texttt{vegetation} or \texttt{other}, and that lies 0.2--2.0\,m above the local ground. This band keeps small deviations in ground height and overhead returns out of the label. Local ground is estimated at the center of every 1\,m slice along the path, as the median height of the ground-labeled returns within $\pm1.5$\,m longitudinally and $\pm6$\,m laterally. An estimate needs three such points. Slices without one are linearly interpolated, with constant extrapolation at the ends, and ground height is zero if no slice has enough points. A region is \emph{occupied} if it holds at least three obstacle returns.

\textbf{What counts as free.}
A region without obstacle returns is not yet free, because the LiDAR may not have seen it. We therefore require evidence that the beams passed through it. The region is divided into 1\,m slices along the path, with two cells across the path and three across each side band, which ends at $|y|=4.75$\,m. A cell is observed if a ray to a farther return crosses the cell's center plane inside the cell, at most 0.5\,m above ground. A region is \emph{free} if it has no obstacle return and every cell is observed. Regions with one or two obstacle returns, or with unobserved cells, are excluded from scoring. We set these thresholds once and did not vary them. The test does not rule out obstacles that are lower than the crossing rays or that lie in the gaps between rays.

\phantomsection\textbf{Which questions enter \benchname.}\label{app:question_selection}
\benchname\ keeps only occupied regions that no box explains: neither an annotation box nor a supplied detection box overlaps the region within the height band. Occupied regions that overlap a box are left out. Each keyframe contributes at most one question, drawn at random with a preference for an occupied region outside boxes. Within each of the six regions we then keep equal numbers of these occupied regions and of observed-free regions, limited by the smaller class. The split into scenes and the removal of keyframes without detections come afterwards, so the final sets are not exactly balanced. All models in a comparison answer the same questions.

\textbf{Question counts.}
The 68 development scenes that contain free-space questions give 1,112 occupancy questions (589 occupied and 523 free), and the 149 val scenes give 2,114 (1,057 occupied and 1,057 free). The prompt cannot express an empty detection list, so we drop the 4 development and 18 val questions whose keyframe has no detection. This leaves the 1,108 and 2,096 questions used throughout. Two broader question sets, on clearance and on the first obstacle, are defined below. The clearance sets contain 382 development and 706 val questions, and the first-obstacle sets 401 and 542. About half of each set has a blocker from a class without annotation boxes, and the other half the remaining cases. Before this sampling, such blockers account for 20\% of val path blockers and 26\% of training path blockers.

Eight development questions from eight scenes, covering all six regions, are shown in \cref{fig:app_unboxed_examples}.

\begin{figure*}[!tp]
\centering
\input{fig/tikz/fig_app_unboxed_examples}
\caption{\textbf{Eight \benchname\ examples.}
Four occupied regions outside supplied boxes (a--d) and four observed-free regions (e--h).
Dashed outlines mark queried regions, blue rectangles mark supplied detections.
Clean camera views are shown for context.
Below each panel: whether six interfaces answered correctly, with detections only (boxes) or with the LiDAR map in the named form (map).
Scene study, development, seed 1, dark/blurred cameras. Map tokens are aligned.}
\label{fig:app_unboxed_examples}
\end{figure*}\par

\textbf{Clearance and first-obstacle questions.}
Two related question sets use the same path. Clearance is the distance to the first cluster of three obstacle returns that fall within 1\,m along the path, and ``at least 25\,m'' is scored as an interval. First-obstacle questions ask what the blocker is: vehicle, pedestrian, barrier, structure, vegetation, other, or nothing. The LiDAR map does not contain these semantic groups, which matters in \cref{app:other_questions}.

\subsection{Answerability, and a Check of the Free Labels}
\label{app:answerability}
Before comparing models, we checked whether the questions can be answered at all, and from which input. Two simple readers without a language model answer a separate pool of questions. The box reader sees only the supplied detection boxes and tests whether one overlaps the queried region. The LiDAR reader sees only the raw sweep and counts obstacle-height returns in the region, with a 5\,m ground window and no tuning. \Cref{tab:answerability} gives the occupancy rows, and \cref{tab:answerability_full} adds clearance and the first obstacle.

The two readers differ exactly where no annotation box covers the obstacle. For occupied regions without box overlap, the box reader is correct in 3\% of cases and the LiDAR reader in 97\%. The box reader fails in the same way on clearance (6\%) and on the first obstacle (0\%) when the blocker has no box. The supplied detections therefore lack evidence that the sweep contains. Two further rows qualify what the sweep gives. The LiDAR reader's clearance scores are 34--49\%, so knowing that a region is occupied is easier than locating the obstacle to within 1\,m. And it is correct on only 65\% of the free regions. It works without segmentation labels, so raised ground inside the height band counts as an obstacle. The pool is separate from the \benchname\ comparison. Its groups are defined by annotation boxes, while \benchname\ also excludes regions that a supplied detection overlaps.

\begin{table}[!htbp]
\centering
\caption{\textbf{What the supplied boxes and the raw sweep can each answer} (nuScenes-val, the separate question pool of \cref{tab:answerability}, fraction answered correctly).
$n$: questions.
Prior: most frequent training answer for each question type.
Boxes: reader that tests overlap with the supplied detection boxes.
LiDAR: untuned raw-sweep reader with a 5\,m ground window.
Box and overlap refer to annotation boxes.
Bold: groups without a box.}
\label{tab:answerability_full}
\nonfiguretabstyle
\setlength{\tabcolsep}{4pt}
\begin{tabular}{llrrrr}
\toprule
\nonfigureheader
\textbf{Question} & \textbf{Group} & \textbf{$n$} & \textbf{Prior} & \textbf{Boxes} & \textbf{LiDAR}\\
\midrule
Clearance & box blocker & 1,325 & 0.04 & 0.98 & 0.43\\
& non-box blocker & 339 & 0.08 & \textbf{0.06} & 0.34\\
& clear to 25\,m & 473 & 1.00 & 0.99 & 0.49\\
Occupancy & occupied, overlap & 1,315 & 0.53 & 0.99 & 0.98\\
& occupied, no overlap & 719 & 0.46 & \textbf{0.03} & \textbf{0.97}\\
& free & 2,034 & 0.49 & 0.98 & 0.65\\
Obstacle & box blocker & 301 & 0.00 & 0.93 & \NA\\
& non-box blocker & 353 & 0.50 & \textbf{0.00} & \NA\\
& nothing & 178 & 0.00 & 0.98 & \NA\\
\bottomrule
\end{tabular}
\end{table}\par

\phantomsection\textbf{Could a free label hide an obstacle?}\label{app:free_audit}
The labels come from the keyframe sweep alone, and a single sweep can miss an obstacle that a neighboring sweep hits. As a separate check, we compensate the five LiDAR sweeps before and after each keyframe into its coordinate frame and count returns 0.2--2\,m above the keyframe ground. Of the 1,052 free val regions, 87 (8.3\%) contain at least three such returns in two of the four nearest sweeps. For occupied regions the share is 98.9\%. In 80 of the 87 cases, the keyframe itself already has returns in that band, labeled as flat classes such as terrain or sidewalk. Under our definition these are raised ground. Seven regions (0.7\%) stay unexplained. They may be missed obstacles, or objects that moved into the region within 250\,ms. An object that none of the audited sweeps hits stays invisible to this check. A free label therefore means that the LiDAR supports ``free''. It makes no statement about physical safety or traversability.
\subsection{Questions About Detected Objects}
\label{app:object_questions}
Object questions concern the distance, class, direction or motion of detected objects. The two studies pose them differently, and an extension combines them.

\textbf{Scene study: seven question types.}
The scene study has seven types of object question and 3,960 development questions in total. \Cref{fig:tokens} calls the types question families. Two types supply a single detection. The other five supply all detections of the keyframe, up to 64 and nearest first, and each detection is preceded by a text label such as \cell{obj7}. The label numbers are shuffled for every keyframe. A label therefore says nothing about distance or order, and a question can only be answered by finding the labeled detection. The seven types are:
\begin{itemize}
\setlength{\itemsep}{1pt}\setlength{\parskip}{0pt}\setlength{\topsep}{2pt}
\item \emph{Read} (600 questions). One detection. The model reports its range, class or sector.
\item \emph{Address} (600). Labeled detections. The model reports the same three attributes of the object with a given label.
\item \emph{Select nearest} (400). Labeled detections. The model reports the label and range of the nearest object in a sector, or \cell{none}.
\item \emph{Select nearest of class} (400). As above, among cars, trucks or pedestrians.
\item \emph{Motion, single} (780). One detection. The model reports its motion direction and its radial velocity.
\item \emph{Motion, addressed} (780). Labeled detections. The model reports the same two for the object with a given label.
\item \emph{Select nearest approaching} (400). Labeled detections. The model reports the label and range of the nearest approaching object in a sector, or \cell{none}.
\end{itemize}
Sectors are front (within 30$^\circ$ of the heading), rear (more than 150$^\circ$ from it), left and right, and selection considers objects within 60\,m. Motion direction is approaching, receding or neither, where neither means a radial ground speed below 0.5\,m/s. Each motion type has 390 objects with two questions each. Its scores use the 300 objects with radar support, and the 90 without are reported separately. A selection answer is correct if the label is right and the range is within 2\,m. Overall accuracy, the Object QA column of \cref{tab:main}, first averages the metrics within a type and then averages the seven types.

\textbf{Supplied-object study: one object, no selection.}
This study removes the selection step. The model receives the measurements of one detection that is matched to an annotation, and no camera images (\cref{app:supplied_encoding}). Distance is the horizontal range from the ego origin to the box center and is evaluated for objects at least 15\,m away. Motion is annotated as the ground velocity projected onto the line of sight. The model reports it as a class (approaching, near-zero or receding) and as a value. Motion requires at least one radar return. On the 100 val scenes, these conditions give 1,895 far objects and 2,231 radar-supported objects.

\textbf{Scene-selection extension: find the object, then report.}
An exploratory extension puts the selection step back in front of the supplied-object interface (\cref{app:scene_selection}). It asks for the nearest object of a class (Q1), the nearest approaching object (Q2), any approaching object beyond 30\,m (Q3), or the nearest object of a class beyond 30\,m (Q4). An answer gives distance and radial velocity, or ``no supported candidate''. An answer is \emph{complete} if it selects the correct object and reports both values within tolerance. Each question is posed in its training phrasing and in eight held-out phrasings.
\section{Interfaces, Training and Reference Readers}
\label{app:recipes}
An \emph{interface} is one way of handing sensor evidence to the VLM. \Cref{fig:design} lists every interface we evaluate. Its rows are the evidence: the LiDAR map and the detections of the scene study, and the single object of the supplied-object study. Its columns are the encoding: learned embeddings, text or image. \Cref{app:inputs} describes the first row and \cref{app:detector_encoding} the other two, under the labels used in the figure. \Cref{app:training} gives the training recipes, and \cref{app:uncertainty} the input changes, reference readers and intervals that all results share.

\begin{figure}[t]
\centering
\begin{tikzpicture}[x=1cm, y=1cm]
\node[anchor=base, inner sep=0, font=\scriptsize\bfseries] at (3.125,0.12) {\tikz\fill[cTok] (0,0) rectangle (0.16,0.16);\ learned embeddings};
\node[anchor=base, inner sep=0, font=\scriptsize\bfseries] at (5.225,0.12) {\tikz\fill[cTxt] (0,0) rectangle (0.16,0.16);\ text};
\node[anchor=base, inner sep=0, font=\scriptsize\bfseries] at (7.200,0.12) {\tikz\fill[cImg] (0,0) rectangle (0.16,0.16);\ image};
\draw[cMuted, line width=0.4pt] (0,0) -- (8.200,0);
\fill[white] (0.020,-0.265) rectangle ++(0.1,-0.1);
\fill[cCell!60] (0.120,-0.265) rectangle ++(0.1,-0.1);
\fill[white] (0.220,-0.265) rectangle ++(0.1,-0.1);
\fill[white] (0.020,-0.365) rectangle ++(0.1,-0.1);
\fill[cCell!60] (0.120,-0.365) rectangle ++(0.1,-0.1);
\fill[cCell!60] (0.220,-0.365) rectangle ++(0.1,-0.1);
\fill[white] (0.020,-0.465) rectangle ++(0.1,-0.1);
\fill[white] (0.120,-0.465) rectangle ++(0.1,-0.1);
\fill[white] (0.220,-0.465) rectangle ++(0.1,-0.1);
\draw[cMuted, line width=0.3pt, step=0.1, shift={(0.020,-0.565)}] (0,0) grid (0.3,0.3);
\node[anchor=west, inner sep=0, font=\scriptsize, align=left] at (0.42,-0.415) {\textbf{LiDAR map}\\\textcolor{cMuted}{scene study}};
\draw[cTok!75, fill=cTok!12, line width=0.4pt, rounded corners=1.5pt] (2.000,-0.080) rectangle ++(2.250,-0.300);
\node[anchor=base, inner sep=0, font=\scriptsize, text=cInk] at (3.125,-0.285) {as aligned tokens};
\draw[cTok!75, fill=cTok!12, line width=0.4pt, rounded corners=1.5pt] (2.000,-0.450) rectangle ++(2.250,-0.300);
\node[anchor=base, inner sep=0, font=\scriptsize, text=cInk] at (3.125,-0.655) {as unaligned tokens};
\draw[cTxt!75, fill=cTxt!12, line width=0.4pt, rounded corners=1.5pt] (4.300,-0.080) rectangle ++(1.850,-0.300);
\node[anchor=base, inner sep=0, font=\scriptsize, text=cInk] at (5.225,-0.285) {as grid text};
\draw[cTxt!75, fill=cTxt!12, line width=0.4pt, rounded corners=1.5pt] (4.300,-0.450) rectangle ++(1.850,-0.300);
\node[anchor=base, inner sep=0, font=\scriptsize, text=cInk] at (5.225,-0.655) {as obstacle list};
\draw[cImg!75, fill=cImg!12, line width=0.4pt, rounded corners=1.5pt] (6.200,-0.080) rectangle ++(2.000,-0.300);
\node[anchor=base, inner sep=0, font=\scriptsize, text=cInk] at (7.200,-0.285) {as image};
\draw[cImg!75, fill=cImg!12, line width=0.4pt, rounded corners=1.5pt] (6.200,-0.450) rectangle ++(2.000,-0.300);
\node[anchor=base, inner sep=0, font=\scriptsize, text=cInk] at (7.200,-0.655) {in camera views};
\draw[cGrid, line width=0.4pt] (0,-0.830) -- (8.200,-0.830);
\draw[cMuted, line width=0.5pt] (0.010,-1.245) rectangle ++(0.2,0.12);
\draw[cMuted, line width=0.5pt] (0.140,-1.365) rectangle ++(0.2,0.12);
\node[anchor=west, inner sep=0, font=\scriptsize, align=left] at (0.42,-1.245) {\textbf{Detections}\\\textcolor{cMuted}{scene study}};
\draw[cTok!75, fill=cTok!12, line width=0.4pt, rounded corners=1.5pt] (2.000,-0.910) rectangle ++(2.250,-0.300);
\node[anchor=base, inner sep=0, font=\scriptsize, text=cInk] at (3.125,-1.115) {as tokens};
\draw[cTok!75, fill=cTok!12, line width=0.4pt, rounded corners=1.5pt] (2.000,-1.280) rectangle ++(2.250,-0.300);
\node[anchor=base, inner sep=0, font=\scriptsize, text=cInk] at (3.125,-1.485) {as aligned tokens};
\draw[cTxt!75, fill=cTxt!12, line width=0.4pt, rounded corners=1.5pt] (4.300,-1.095) rectangle ++(1.850,-0.300);
\node[anchor=base, inner sep=0, font=\scriptsize, text=cInk] at (5.225,-1.300) {as text};
\node[inner sep=0, font=\scriptsize, text=cGrid!60!black] at (7.200,-1.245) {\NA};
\draw[cGrid, line width=0.4pt] (0,-1.660) -- (8.200,-1.660);
\draw[cMuted, line width=0.5pt, rotate around={20:(0.170,-2.445)}] (0.020,-2.525) rectangle ++(0.3,0.16);
\node[anchor=west, inner sep=0, font=\scriptsize, align=left] at (0.42,-2.445) {\textbf{One object}\\\textcolor{cMuted}{supplied-}\\\textcolor{cMuted}{object study}};
\draw[cTok!75, fill=cTok!12, line width=0.4pt, rounded corners=1.5pt] (2.000,-1.740) rectangle ++(2.250,-0.300);
\node[anchor=base, inner sep=0, font=\scriptsize, text=cInk] at (3.125,-1.945) {LiDAR only};
\draw[cTok!75, fill=cTok!12, line width=0.4pt, rounded corners=1.5pt] (2.000,-2.110) rectangle ++(2.250,-0.300);
\node[anchor=base, inner sep=0, font=\scriptsize, text=cInk] at (3.125,-2.315) {radar only};
\draw[cTok!75, fill=cTok!12, line width=0.4pt, rounded corners=1.5pt] (2.000,-2.480) rectangle ++(2.250,-0.300);
\node[anchor=base, inner sep=0, font=\scriptsize, text=cInk] at (3.125,-2.685) {joint};
\draw[cTok!75, fill=cTok!12, line width=0.4pt, rounded corners=1.5pt] (2.000,-2.850) rectangle ++(2.250,-0.300);
\node[anchor=base, inner sep=0, font=\scriptsize, text=cInk] at (3.125,-3.055) {joint, LiDAR dropout};
\node[inner sep=0, font=\scriptsize, text=cGrid!60!black] at (5.225,-2.445) {\NA};
\node[inner sep=0, font=\scriptsize, text=cGrid!60!black] at (7.200,-2.445) {\NA};
\draw[cGrid, line width=0.4pt] (0,-3.230) -- (8.200,-3.230);
\end{tikzpicture}
\caption{\textbf{The evaluated interfaces.}
Rows: the supplied evidence, with its study. Columns: its encoding.
The map forms and the projection into camera views are defined in \cref{app:inputs}, the detection and single-object interfaces in \cref{app:detector_encoding}.}
\label{fig:design}
\end{figure}\par

\subsection{The LiDAR Map and Its Forms}
\label{app:map_encoding}\label{app:inputs}
\textbf{The shared map.}
All map forms start from the same cells. A raster is built from the raw sweep, without segmentation labels. Its 1\,m cells span 0--32\,m ahead and $\pm8$\,m laterally, and store counts in five height bands above estimated ground, maximum height, minimum $z$, low ray crossings, and reflectance. The models receive a 210-cell view of it, 4--25\,m ahead and $\pm5$\,m laterally, which is 21 rows of 10 cells. Each cell of this view stores $n/h$: the number of returns 0.2--2\,m above ground and the maximum height up to 4\,m, rounded to 0.1\,m. An empty cell is \cell{.} if a low ray crossed it and \cell{?} otherwise. The cell boundaries differ from the boundaries of the queried regions, so a model has to work out which cells a question concerns.

\textbf{As aligned or unaligned tokens.}
Each cell becomes one learned token,
\[
a_v\operatorname{LN}\bigl(G_\theta([\log(1+n),h,\text{flags},\psi(x,y)])\bigr),
\]
where $G_\theta$ is a two-layer network, LN is layer normalization, $a_v$ is a learned scale, the three flags mark a cell with returns, an observed empty cell and an unobserved cell, and $\psi$ is a sine--cosine position code. Aligned and unaligned tokens share this form and differ in training (\cref{app:training}). For the token image in \cref{fig:forms}b, we subtract each cell's mean over 601 development keyframes before principal-component analysis.

\textbf{As grid text.}
The same cells are printed. The prompt states the layout: ``LiDAR occupancy ahead in 1\,m cells, rows from 24\,m down to 4\,m ahead, columns from 5\,m left to 5\,m right''. It then gives a legend (``each cell: points 0.2--2\,m above ground / their max height in m; . = seen and empty; ? = not seen'') and 21 rows such as \cell{12m: . . 14/1.8 . ? . . . . .}. The median length is 484 tokens, with 5th--95th percentiles of 335--727. Tokens and image use 210 tokens.

\textbf{As obstacle list.}
The list goes one step beyond printing. Connected cells with at least three returns outside detected boxes are grouped, and each group is printed with its position, extent and height, nearest first. An example line is \cell{- 14.4 m ahead, 1.5 m left, 21 m long, 9 m wide, 4.0 m tall}. An empty list prints \cell{none}. The list does not depend on the question, and its median length is 103 tokens. Two things set it apart from the other forms. Grouping and box filtering are processing that the model no longer has to do, and the list drops the observed or unobserved status of the cells.

\textbf{As image.}
Each cell becomes a $32\times32$ square in a $320\times672$ image, with forward at the top and left on the left. Observed-empty cells are black and unobserved cells are grey. Other cells use the RGB values $(64+\min(n,191),\,27+6(10h-2),\,0)$. The prompt explains that more red indicates more returns, and more green indicates greater height. Qwen3-VL merges $2\times2$ patches of 16 pixels, which yields 210 visual tokens at the native size, one per cell. An encoding check on 590,940 cells from 2,814 development frames finds count saturation in 0.11\% of cells.

\textbf{In camera views.}
The last interface of the first row does not use the shared cells. It projects the raw sweep through the nuScenes devkit transforms into six $512\times288$ camera views~\cite{han2026d3vl}. It uses $5\times5$ splats, a z-buffer, and horizontal-range colors from dark red nearby to blue at 50\,m, with black for no return. Each view provides 144 visual tokens, for a total of 864. Camera interventions leave these LiDAR images unchanged. The interface differs from the map forms in what is observed and in how it is drawn. Its results (\cref{app:projected}) are therefore no comparison of formats on the same content.
\subsection{Detections and the Supplied Object}
\label{app:detector_encoding}
\textbf{Detections as tokens.}
Each detection contributes one token~\cite{huang2024chatscene}, preceded by its shuffled text label. With center $\mathbf p_i$, pooled point features $\mathbf f_i$, metadata $\mathbf e_i$ (score, box size, yaw and class), and frame code $\tau$, the token is
\begin{equation}
\begin{aligned}
\mathbf z_i={}&F_\theta([\operatorname{LN}(\mathbf f_i),\mathbf e_i,\tau])
+a_pP_\theta(\phi(\mathbf p_i))\\
&+a_c\operatorname{LN}(C_\theta\mathbf c_i)
+a_r\operatorname{LN}(R_\theta(\mathbf r_i)).
\end{aligned}
\end{equation}
Here $\phi$ encodes position, range, and bearing, $\mathbf c_i$ is the class one-hot, $\mathbf r_i$ contains eight radar channels that summarize the returns inside the dilated box, and $a_p$, $a_c$ and $a_r$ are learned scales. Class and radar each have their own normalized additive branch. A preliminary control motivated the class branch: with it, balanced class accuracy rose from 25\% to 99\%.

\textbf{Detections as text.}
The text alternative prints the measured fields of each detection, for example:
\begin{quote}\raggedright\footnotesize\texttt{obj11: detected class car, horizontal distance from the ego origin to its box center 9.2 m, box center -7.0 m forward and -6.0 m left, radial ground velocity +0.0 m/s from 1 valid radar returns.}\end{quote}
The record leaves out box size and point features, so the two interfaces differ in the available fields as well as in format. The wording of the record matters. In a check in which the model only had to copy values of a fixed object, explicit field names and signed values raised range accuracy from 45.7\% to 100\% and velocity accuracy from 228 to 266 of 300. All text results use that format. The token interface has no such text beside the label.

\phantomsection\textbf{One object as four embeddings.}\label{app:supplied_encoding}
In the supplied-object study, the model receives a record of one detection and no camera images. The record has a LiDAR part and a radar part. The LiDAR part pools Utonia features inside the detection box after 0.15\,m voxel reduction and adds the predicted class. Distance experiments leave out the explicit box geometry. With it, distance is close to a copy task (\cref{tab:app_objinputs}). The radar part keeps up to 32 returns within the box footprint dilated by 1\,m. Each return contains 18 values that describe relative position, compensated radial velocity, cross-section, and quality. A shared two-layer set network, followed by mean/max pooling and a presence flag, encodes the returns. A projector maps the record to four embeddings of the language model's width, placed after the question. The four interfaces in \cref{fig:design} differ in what the record holds. The LiDAR-only and radar-only models receive the corresponding part, and the joint model both. The fourth, joint with LiDAR dropout, is a joint model trained with the LiDAR part zeroed on 30\% of the motion training questions.
\subsection{Reconstruction Training and Task Training}
\label{app:training}
\textbf{Reconstruction training.}
Aligned tokens receive one extra stage before any task question. This stage, called alignment, trains the sensor encoder $g_\phi$ so that the frozen language model can write out the encoder's input as text. For an input $e$ with the deterministic serialization $s(e)$, it minimizes
\begin{equation}
\min_\phi -\log p_{\mathrm{reader}}\bigl(s(e)\mid g_\phi(e),q\bigr).
\end{equation}
The fixed instruction $q$ tells the model to print the grid, or the measured fields of named objects. The targets come from the input and use no task labels~\cite{liu2023llava}. Aligned map tokens reconstruct the grid text. Aligned detection tokens reconstruct the fields of up to eight objects. Both use 2,000 updates at $2\times10^{-4}$ with cosine decay. Task training then proceeds exactly as for unaligned tokens.

\textbf{Task training in the scene study.}
The scene study adapts Qwen3-VL 2B with rank-16 LoRA, with frozen vision towers and Utonia point features. A prompt includes six cameras, each at most $512\times288$, the sensor blocks, and the question. Training has two steps.

The first step yields the \emph{starting checkpoints}. All interfaces descend from one checkpoint that was trained on object questions, half of them with a degraded input: dark/blurred cameras, point-feature or box dropout, radar removal, or Doppler noise. Two separate continuations of it produce a starting checkpoint with detections as tokens and one with detections as text.

The second step is the same for every interface in \cref{tab:main}: 1,000 updates of eight questions from one fixed stream. Half the stream contains free-space questions, one quarter of those with dark/blurred cameras, and the other half replays object questions. This is the 1,000-update budget of the main paper. \Cref{fig:app_learning} shows accuracy along it, and \cref{app:start_budget} tests the choice of starting checkpoint. LoRA trains at $10^{-5}$, existing sensor modules at $2\times10^{-5}$ and new map branches at $2\times10^{-4}$. Three seeds read the stream in different orders. We fixed the LoRA rate after a run at ten times that rate oscillated.

\textbf{Task training in the supplied-object study.}
The supplied-object study adapts Qwen3-VL 8B. Projectors, radar set encoders, and LoRA train together for up to 12,000 updates on 135,821 questions from the 504 fit scenes. A fixed rule then selects the checkpoint, using 2,164 eligible questions from the 42 checkpoint-selection scenes. It selects step 12,000 in every case but two: 10,500 for the radar-only model at seed 2, and 8,500 for the radar-only model of the 2B replication. We ran three seeds. Seed 1 is the registered run, and \cref{app:thesis} reports it separately from the three-seed means. One further run repeats the recipe with Qwen3-VL 2B: one seed, the same questions and scorer, and that model's own revision and projector width. We refer to it as the 2B replication.
\subsection{Input Changes, Reference Readers, Intervals}
\label{app:uncertainty}
\textbf{Replacing and degrading inputs.}
A replacement exchanges one input for the same input of another keyframe, the \emph{donor}. The main tables call the resulting loss in accuracy the map-swap or swap loss. Map and camera replacements each draw another scene uniformly within the evaluation split, then a keyframe uniformly within that scene. The draw depends only on the seed 20261031 and the question ID, with separate random streams for maps and cameras, so all models see the same donors. Unless stated otherwise, the other inputs remain as they were. The dark/blurred condition multiplies the camera brightness by 0.15 and applies a Gaussian blur with a radius of 12 native pixels before preprocessing. It also occurs during task training, so it is not an unseen condition. Black frames, camera removal and fog are described with their results in \cref{app:mechanism_status}. In the supplied-object study, an intervention replaces or zeroes the named part of the object record. We did not measure erasing the map for a model that was trained with it.

\textbf{Following the donor.}
A changed answer need not agree with the replacement. To measure agreement in the scene study, let $y_i^{\mathrm d}$ be the map rule's answer for question $i$ on the donor map, and $y_i$ the original task target. Only questions on which the two differ can show whether the model follows the donor. For $b\in\mathcal B=\{\mathrm{occupied},\mathrm{free}\}$, $\mathcal E_b$ contains the questions with $y_i^{\mathrm d}=b$ and $y_i^{\mathrm d}\neq y_i$. We report
\begin{equation}
 D=\frac12\sum_{b\in\mathcal B}\frac{1}{|\mathcal E_b|}
 \sum_{i\in\mathcal E_b}\mathbf1[\hat y_i^{(\mathrm{replace})}=y_i^{\mathrm d}],
 \label{eq:donor_following}
\end{equation}
the mean, over the two donor answers, of the share of model answers that equal the donor answer. Both sets must be non-empty, and unparseable answers count as not following. A model that always gives the same answer scores 50\%. For numbers in the supplied-object study, an answer follows the donor if it is closer to the donor value than to the original value. Following and accuracy are separate criteria: an answer can follow the donor and still miss its value by more than the tolerance.

\textbf{Reference readers.}
A reference reader answers a question from the same measurements without a language model. It shows what the measurements support. Occupancy has four. The \emph{box rule} tests whether a supplied detection box overlaps the region. The \emph{map rule} tests whether an overlapping map cell holds at least three obstacle returns. The \emph{list rule} tests overlap with the obstacles of the list and also receives the supplied detection boxes. The \emph{map probe} is a standardized logistic regression on the queried cells. All four are handed the queried region directly, whereas the VLM has to find it from the question. This is one advantage that the readers have. Probe-normalized accuracy (\cref{sec:measure}) normalizes a task score. It is not a fraction of information. For object questions, the \emph{field rule} selects a detection and copies its measured fields, and the \emph{radar rule} uses the median Doppler of the returns associated with the object.

\textbf{Intervals.}
All intervals are 95\% bootstrap intervals, and every bootstrap resamples whole scenes, so the questions of a scene stay together. What else is resampled depends on the result. Three-seed means of a model also resample the training seeds. Results from one seed, and reference readers, which have no seed, resample scenes only. Answer-change rates resample scenes with the answers of all seeds pooled. The three-seed supplied-object results resample scenes, paired across the four models, and then each model's seeds independently, which \cref{tab:app_object_replication} calls hierarchical. Differences are paired: both sides use the same resampled scenes. The scene study uses 10,000 draws and the supplied-object study 5,000. A bracket is therefore neither a range over seeds nor a standard deviation.

\textbf{Registered and exploratory.}
The registered map comparison is aligned tokens minus grid text on val under dark/blurred cameras, with an equivalence margin of $\pm3$ points. The decision rules of the supplied-object study were also fixed before we inspected their outcomes (\cref{app:thesis}). The image comparisons and all additional controls are exploratory. Each result below names its evaluation set and says whether we had inspected it before.
\FloatBarrier
\section{Occupancy Results and Training Controls}
\label{app:map}
\Cref{sec:exp_map} reports three things about occupancy. The LiDAR map helps, but the reference readers score higher. Answers respond to a replaced map, but only partly follow it. And reconstruction training lowered accuracy. This appendix gives the full conditions behind the first two findings (\cref{app:map_full}) and tests whether the difference between tokens and text depends on the starting checkpoint or the training length (\cref{app:start_budget}). It then examines what reconstruction training does preserve (\cref{sec:exp_negative}), and reports the missed-detection condition, the clearance and first-obstacle questions and the differences between regions (\cref{app:other_questions}).
\subsection{Accuracy and Map Replacement}
\label{app:map_full}
\begin{figure*}[t]
\centering
\begin{tikzpicture}
\begin{groupplot}[group style={group size=5 by 1, horizontal sep=0.28cm, y descriptions at=edge left},
  scale only axis, height=3.7cm, ymin=0.00, ymax=8.75, y dir=reverse,
  axis background/.style={fill=cPanel}, axis line style={draw=none}, tick style={draw=none},
  xmajorgrids, grid style={white, line width=0.8pt},
  ticklabel style={font=\scriptsize, text=cMuted}, title style={font=\scriptsize\bfseries, text=cInk, yshift=-3pt, text height=1.6ex, text depth=0.4ex},
  ytick={1.20,2.20,4.10,5.10,6.10,7.10,8.10},
  yticklabels={{Detections as tokens},{Detections as text},{Map as tokens, aligned},{Map as tokens, unaligned},{Map as image},{Map as grid text},{Map as obstacle list}}, yticklabel style={font=\scriptsize, text=cInk}, clip=false]
\nextgroupplot[width=2.6cm, xmin=0.42, xmax=1.0, xtick={0.5,0.7,0.9}, title={Clean cameras}]
  \fill[cRef, opacity=0.22] (axis cs:0.849,0.0) rectangle (axis cs:0.94,8.75);
  \fill[cTok!40!cPanel] (axis cs:0.5422,1.01) rectangle (axis cs:0.5944,1.39);
  \fill[cTok, draw=white, line width=0.6pt] (axis cs:0.5674,1.20) circle (2.4pt);
  \fill[cTxt!40!cPanel] (axis cs:0.6137,2.01) rectangle (axis cs:0.679,2.39);
  \fill[cTxt, draw=white, line width=0.6pt] (axis cs:0.6468,2.20) circle (2.4pt);
  \fill[cTok!40!cPanel] (axis cs:0.5521,3.91) rectangle (axis cs:0.6857,4.29);
  \fill[cTok, draw=white, line width=0.6pt] (axis cs:0.6069,4.10) circle (2.4pt);
  \fill[cTok!40!cPanel] (axis cs:0.6594,4.91) rectangle (axis cs:0.7409,5.29);
  \fill[cTok, draw=white, line width=0.6pt] (axis cs:0.7029,5.10) circle (2.4pt);
  \fill[cImg!40!cPanel] (axis cs:0.6318,5.91) rectangle (axis cs:0.7117,6.29);
  \fill[cImg, draw=white, line width=0.6pt] (axis cs:0.6732,6.10) circle (2.4pt);
  \fill[cTxt!40!cPanel] (axis cs:0.6604,6.91) rectangle (axis cs:0.7517,7.29);
  \fill[cTxt, draw=white, line width=0.6pt] (axis cs:0.7087,7.10) circle (2.4pt);
  \fill[cTxt!40!cPanel] (axis cs:0.8312,7.91) rectangle (axis cs:0.8917,8.29);
  \fill[cTxt, draw=white, line width=0.6pt] (axis cs:0.8624,8.10) circle (2.4pt);
  \coordinate (nomapheader) at (axis cs:0.42,0.35);
  \coordinate (mapheader) at (axis cs:0.42,3.25);
\nextgroupplot[width=2.6cm, xmin=0.42, xmax=1.0, xtick={0.5,0.7,0.9}, title={Dark, blurred cameras}]
  \fill[cRef, opacity=0.22] (axis cs:0.849,0.0) rectangle (axis cs:0.94,8.75);
  \fill[cTok!40!cPanel] (axis cs:0.5241,1.01) rectangle (axis cs:0.5782,1.39);
  \fill[cTok, draw=white, line width=0.6pt] (axis cs:0.5495,1.20) circle (2.4pt);
  \fill[cTxt!40!cPanel] (axis cs:0.5957,2.01) rectangle (axis cs:0.6606,2.39);
  \fill[cTxt, draw=white, line width=0.6pt] (axis cs:0.6281,2.20) circle (2.4pt);
  \fill[cTok!40!cPanel] (axis cs:0.5277,3.91) rectangle (axis cs:0.679,4.29);
  \fill[cTok, draw=white, line width=0.6pt] (axis cs:0.5894,4.10) circle (2.4pt);
  \fill[cTok!40!cPanel] (axis cs:0.6416,4.91) rectangle (axis cs:0.729,5.29);
  \fill[cTok, draw=white, line width=0.6pt] (axis cs:0.6882,5.10) circle (2.4pt);
  \fill[cImg!40!cPanel] (axis cs:0.6,5.91) rectangle (axis cs:0.693,6.29);
  \fill[cImg, draw=white, line width=0.6pt] (axis cs:0.6465,6.10) circle (2.4pt);
  \fill[cTxt!40!cPanel] (axis cs:0.6354,6.91) rectangle (axis cs:0.7438,7.29);
  \fill[cTxt, draw=white, line width=0.6pt] (axis cs:0.6907,7.10) circle (2.4pt);
  \fill[cTxt!40!cPanel] (axis cs:0.8279,7.91) rectangle (axis cs:0.8904,8.29);
  \fill[cTxt, draw=white, line width=0.6pt] (axis cs:0.8604,8.10) circle (2.4pt);
\nextgroupplot[width=2.6cm, xmin=0.42, xmax=1.0, xtick={0.5,0.7,0.9}, title={Cameras removed}]
  \fill[cRef, opacity=0.22] (axis cs:0.849,0.0) rectangle (axis cs:0.94,8.75);
  \fill[cTok!40!cPanel] (axis cs:0.5171,1.01) rectangle (axis cs:0.5605,1.39);
  \fill[cTok, draw=white, line width=0.6pt] (axis cs:0.5375,1.20) circle (2.4pt);
  \fill[cTxt!40!cPanel] (axis cs:0.5891,2.01) rectangle (axis cs:0.6551,2.39);
  \fill[cTxt, draw=white, line width=0.6pt] (axis cs:0.6217,2.20) circle (2.4pt);
  \fill[cTok!40!cPanel] (axis cs:0.512,3.91) rectangle (axis cs:0.6617,4.29);
  \fill[cTok, draw=white, line width=0.6pt] (axis cs:0.5707,4.10) circle (2.4pt);
  \fill[cTok!40!cPanel] (axis cs:0.5231,4.91) rectangle (axis cs:0.6713,5.29);
  \fill[cTok, draw=white, line width=0.6pt] (axis cs:0.6062,5.10) circle (2.4pt);
  \fill[cImg!40!cPanel] (axis cs:0.6191,5.91) rectangle (axis cs:0.7048,6.29);
  \fill[cImg, draw=white, line width=0.6pt] (axis cs:0.6628,6.10) circle (2.4pt);
  \fill[cTxt!40!cPanel] (axis cs:0.6618,6.91) rectangle (axis cs:0.7453,7.29);
  \fill[cTxt, draw=white, line width=0.6pt] (axis cs:0.7056,7.10) circle (2.4pt);
  \fill[cTxt!40!cPanel] (axis cs:0.8251,7.91) rectangle (axis cs:0.8827,8.29);
  \fill[cTxt, draw=white, line width=0.6pt] (axis cs:0.8552,8.10) circle (2.4pt);
\nextgroupplot[width=2.6cm, xmin=0.42, xmax=1.0, xtick={0.5,0.7,0.9}, title={Detector missed it}]
  \fill[cRef, opacity=0.22] (axis cs:0.848,0.0) rectangle (axis cs:0.939,8.75);
  \fill[cTok!40!cPanel] (axis cs:0.5138,1.01) rectangle (axis cs:0.5517,1.39);
  \fill[cTok, draw=white, line width=0.6pt] (axis cs:0.5328,1.20) circle (2.4pt);
  \fill[cTxt!40!cPanel] (axis cs:0.5219,2.01) rectangle (axis cs:0.5928,2.39);
  \fill[cTxt, draw=white, line width=0.6pt] (axis cs:0.5575,2.20) circle (2.4pt);
  \fill[cTok!40!cPanel] (axis cs:0.5229,3.91) rectangle (axis cs:0.6445,4.29);
  \fill[cTok, draw=white, line width=0.6pt] (axis cs:0.5726,4.10) circle (2.4pt);
  \fill[cTok!40!cPanel] (axis cs:0.6363,4.91) rectangle (axis cs:0.6989,5.29);
  \fill[cTok, draw=white, line width=0.6pt] (axis cs:0.6679,5.10) circle (2.4pt);
  \fill[cImg!40!cPanel] (axis cs:0.6017,5.91) rectangle (axis cs:0.6582,6.29);
  \fill[cImg, draw=white, line width=0.6pt] (axis cs:0.6298,6.10) circle (2.4pt);
  \fill[cTxt!40!cPanel] (axis cs:0.6244,6.91) rectangle (axis cs:0.7076,7.29);
  \fill[cTxt, draw=white, line width=0.6pt] (axis cs:0.6664,7.10) circle (2.4pt);
  \fill[cTxt!40!cPanel] (axis cs:0.8006,7.91) rectangle (axis cs:0.8545,8.29);
  \fill[cTxt, draw=white, line width=0.6pt] (axis cs:0.8283,8.10) circle (2.4pt);
\nextgroupplot[width=1.9cm, xmin=0, xmax=48, xtick={0,20,40}, title={Another scene's map}]
  \node[font=\scriptsize, text=cMuted] at (axis cs:24,1.20) {no map};
  \node[font=\scriptsize, text=cMuted] at (axis cs:24,2.20) {no map};
  \fill[cTok!40!cPanel] (axis cs:0.8999999999999999,3.91) rectangle (axis cs:16.580000000000002,4.29);
  \fill[cTok, draw=white, line width=0.6pt] (axis cs:7.48,4.10) circle (2.4pt);
  \fill[cTok!40!cPanel] (axis cs:11.78,4.91) rectangle (axis cs:21.05,5.29);
  \fill[cTok, draw=white, line width=0.6pt] (axis cs:16.7,5.10) circle (2.4pt);
  \fill[cImg!40!cPanel] (axis cs:4.35,5.91) rectangle (axis cs:15.340000000000002,6.29);
  \fill[cImg, draw=white, line width=0.6pt] (axis cs:9.9,6.10) circle (2.4pt);
  \fill[cTxt!40!cPanel] (axis cs:11.469999999999999,6.91) rectangle (axis cs:22.8,7.29);
  \fill[cTxt, draw=white, line width=0.6pt] (axis cs:17.150000000000002,7.10) circle (2.4pt);
  \fill[cTxt!40!cPanel] (axis cs:28.599999999999998,7.91) rectangle (axis cs:35.63,8.29);
  \fill[cTxt, draw=white, line width=0.6pt] (axis cs:32.21,8.10) circle (2.4pt);
\end{groupplot}
\fill[cGrid!85] ($(group c1r1.west |- nomapheader)+(-3.4,.14)$) rectangle ($(group c5r1.east |- nomapheader)+(0,-.14)$);
\node[anchor=west,font=\scriptsize\bfseries,text=cInk,inner sep=0] at ($(group c1r1.west |- nomapheader)+(-3.28,0)$) {No LiDAR map};
\fill[cGrid!85] ($(group c1r1.west |- mapheader)+(-3.4,.14)$) rectangle ($(group c5r1.east |- mapheader)+(0,-.14)$);
\node[anchor=west,font=\scriptsize\bfseries,text=cInk,inner sep=0] at ($(group c1r1.west |- mapheader)+(-3.28,0)$) {With the LiDAR map};
\node[font=\scriptsize, text=cMuted, anchor=north] at ($(group c1r1.south west)!0.5!(group c4r1.south east)+(0,-0.42)$) {Balanced accuracy (non-box occupied vs.\ free), 0.5 = chance};
\node[font=\scriptsize, text=cMuted, anchor=north] at ($(group c5r1.south)+(0,-0.42)$) {Points lost};
\fill[cRef, opacity=0.22] ($(group c1r1.south west)+(-3.4,-0.55)$) rectangle ++(0.3,-0.18);
\node[anchor=west, font=\scriptsize, text=cMuted, inner sep=0] at ($(group c1r1.south west)+(-3.0,-0.64)$) {map rule to probe, no language model};
\end{tikzpicture}
\caption{\textbf{Occupancy accuracy in four conditions, and the loss under map replacement.}
Scene study, \benchname, nuScenes-val, 149 scenes, 2,096 questions (detector miss: 2,357).
Balanced accuracy as a fraction, as in \cref{fig:map}.
Dots: three-seed means, bars: 95\% intervals over scenes and seeds.
Vertical bands: map rule to probe, which use no language model.
Right: accuracy points lost when another scene's map is supplied, dark/blurred cameras.}
\label{fig:app_map_conditions}
\end{figure*}
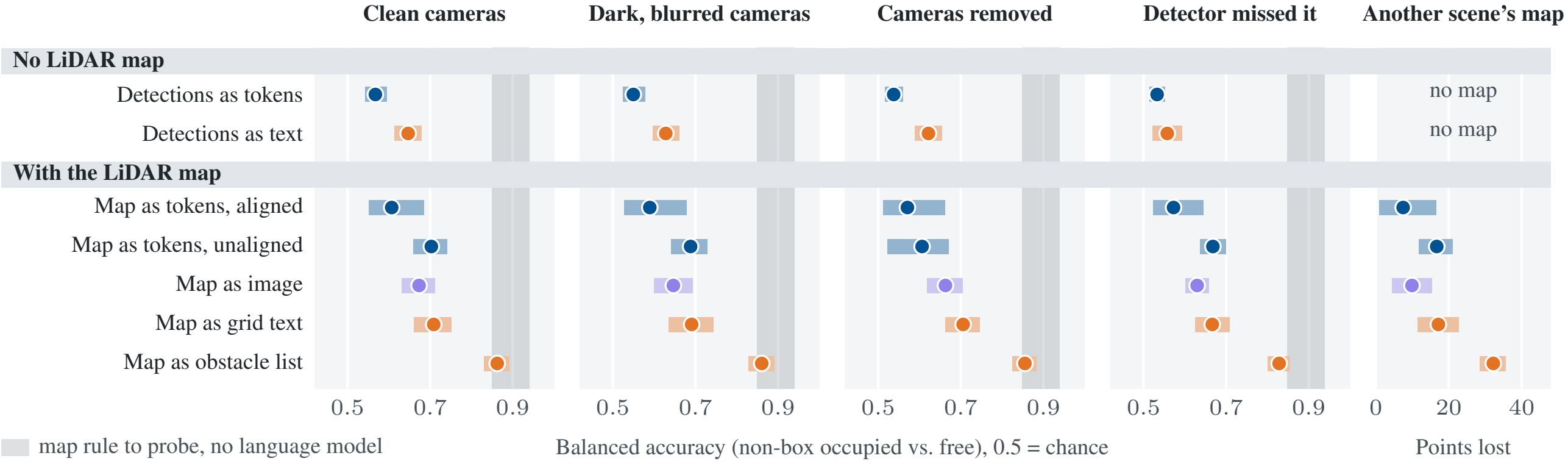

\textbf{All conditions on val.}
The main paper plots the dark/blurred condition only (\cref{fig:map}). \Cref{fig:app_map_conditions} adds clean cameras, removed cameras and the detector-miss condition, with the loss under map replacement on the right. The detector-miss condition removes the detections that overlap an occupied region, as if the detector had missed the obstacle, and balances these questions against the same free regions (2,357 questions). With cameras clean, dark or removed, the obstacle list lies inside the band between the map rule and the map probe (85.5--86.2\%), and the other four map forms lie below it. Under detector miss the list reaches 82.8\%, just below the map rule. The rules and the probe receive no cameras, so their values are the same in the three camera panels.

\par

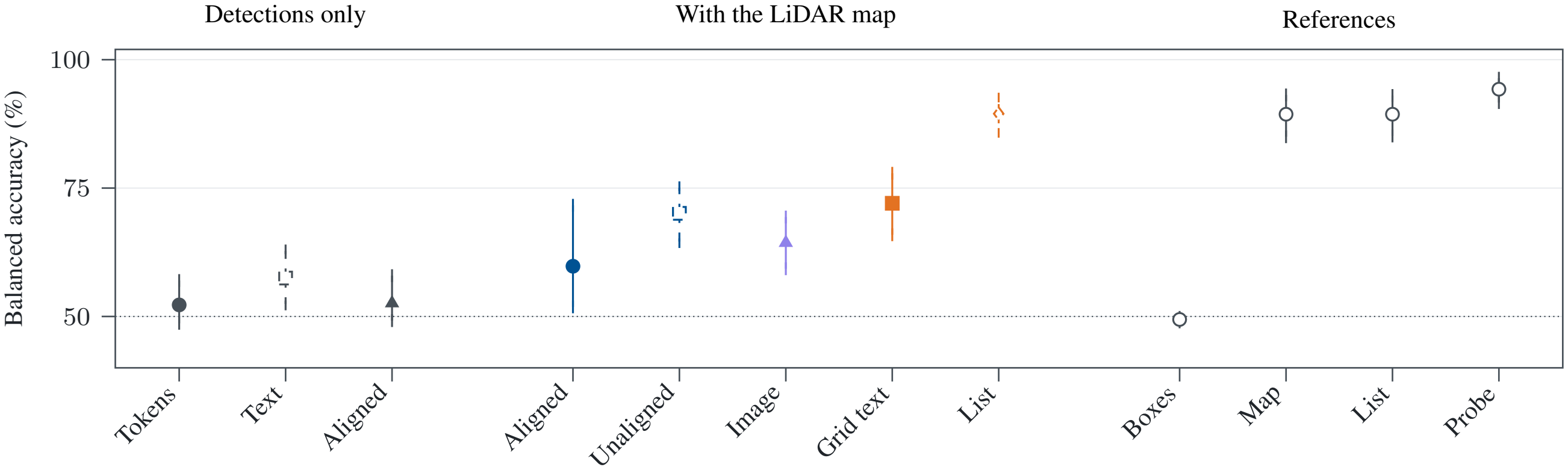
\begin{figure*}[t]
\centering
\begin{tikzpicture}
\begin{groupplot}[app axis,group style={group size=1 by 1},width=15.9cm,height=3.50cm,xmin=-.6,xmax=13,ymin=40,ymax=102,ytick={50,75,100},ylabel={Balanced accuracy (\%)}]
\nextgroupplot[xtick={0,1,2,3.7,4.7,5.7,6.7,7.7,9.4,10.4,11.4,12.4},
xticklabels={Tokens,Text,Aligned,Aligned,Unaligned,Image,Grid text,List,Boxes,Map,List,Probe},xticklabel style={rotate=45,anchor=east}]
\draw[cMuted,densely dotted] (axis cs:-.6,50)--(axis cs:13,50);
\AppErrors{app_development_J}{color=cMuted,mark=*,mark options={fill=cMuted}}
\AppPoints{app_development_J}{color=cMuted,mark=*,mark options={fill=cMuted}}
\AppErrors{app_development_T}{color=cMuted,mark=square*,mark options={fill=white},dashed}
\AppPoints{app_development_T}{color=cMuted,mark=square*,mark options={fill=white},dashed}
\AppErrors{app_development_J_A}{color=cMuted,mark=triangle*,mark options={fill=cMuted}}
\AppPoints{app_development_J_A}{color=cMuted,mark=triangle*,mark options={fill=cMuted}}
\AppErrors{app_development_R}{color=cTok,mark=*,mark options={fill=cTok}}
\AppPoints{app_development_R}{color=cTok,mark=*,mark options={fill=cTok}}
\AppErrors{app_development_R_NA}{color=cTok,mark=square*,mark options={fill=white},dashed}
\AppPoints{app_development_R_NA}{color=cTok,mark=square*,mark options={fill=white},dashed}
\AppErrors{app_development_RI}{color=cImg,mark=triangle*,mark options={fill=cImg}}
\AppPoints{app_development_RI}{color=cImg,mark=triangle*,mark options={fill=cImg}}
\AppErrors{app_development_RG}{color=cTxt,mark=square*,mark options={fill=cTxt}}
\AppPoints{app_development_RG}{color=cTxt,mark=square*,mark options={fill=cTxt}}
\AppErrors{app_development_RL}{color=cTxt,mark=diamond*,mark options={fill=white},dashed}
\AppPoints{app_development_RL}{color=cTxt,mark=diamond*,mark options={fill=white},dashed}
\AppErrors{app_development_BOX}{color=cMuted,mark=*,mark options={fill=white}}
\AppPoints{app_development_BOX}{color=cMuted,mark=*,mark options={fill=white}}
\AppErrors{app_development_MAP}{color=cMuted,mark=*,mark options={fill=white}}
\AppPoints{app_development_MAP}{color=cMuted,mark=*,mark options={fill=white}}
\AppErrors{app_development_LIST}{color=cMuted,mark=*,mark options={fill=white}}
\AppPoints{app_development_LIST}{color=cMuted,mark=*,mark options={fill=white}}
\AppErrors{app_development_PROBE}{color=cMuted,mark=*,mark options={fill=white}}
\AppPoints{app_development_PROBE}{color=cMuted,mark=*,mark options={fill=white}}
\node[font=\footnotesize,anchor=south] at (axis cs:1,104) {Detections only};
\node[font=\footnotesize,anchor=south] at (axis cs:5.7,104) {With the LiDAR map};
\node[font=\footnotesize,anchor=south] at (axis cs:10.9,104) {References};
\end{groupplot}
\end{tikzpicture}
\caption{\textbf{Development occupancy under dark/blurred cameras.} 68 scenes, 1,108 questions. Model markers show three-seed means, open circles the reference readers, and bars 95\% intervals. Model intervals resample scenes and training seeds, reader intervals scenes only. The dotted line marks chance. The map forms rank as on val (\cref{tab:main}).}
\label{fig:app_development}
\end{figure*}

\textbf{Development set.}
On the 1,108 development questions, the set we used while developing the study, the dark/blurred comparison gives the same order of the map forms as on val (\cref{fig:app_development}): obstacle list 89\%, grid text 72\%, unaligned tokens 70\%, image 64\% and aligned tokens 60\%. Detections without a map reach 52--58\%, and the map rule 89\%.

\par

\textbf{Tokens and text on val.}
The registered comparison is aligned tokens minus grid text under dark/blurred cameras. It is $-10.1$ [$-18.8$, $-0.1$] points, and $-10$ [$-17$, $-2$] points with clean cameras. The aligned-token seeds are far apart, which widens the interval: they score 53\%, 55\% and 69\% under dark cameras, compared with 64--73\% for grid text. Without reconstruction training the difference disappears. Grid text minus unaligned tokens is $+0$ [$-5$, $+5$] points, which establishes neither a difference nor equivalence within the $\pm3$-point margin. The image's paired differences to aligned tokens and to grid text are unresolved as well. Against the reference readers, the obstacle list is level with its rule ($+1$ [$-2$, $+5$] points), while grid text stays 16 [11, 21] points below the map rule.

\textbf{Do answers follow a replaced map?}
Replacing the map lowers the accuracy of every form, from 7.5 [0.9, 16.6] points for aligned tokens to 32.2 [28.6, 35.6] for the list (\cref{fig:app_map_conditions}, right). A loss shows that the answers depend on the map. It does not show that they report the new map. For that we use the balanced donor-following rate $D$ of \cref{eq:donor_following}. It is 66\% for the list, 63\% for grid text, 59\% for unaligned tokens, 55\% for aligned tokens, and 53\% [50, 55] for the image. The forms that lose most under replacement also follow the donor most, and none follows it closely. One reason lies in the test itself: the original cameras and detections remain, so following the donor can conflict with the evidence that is retained. Complete paired development differences are in the code package.

\textbf{Following is asymmetric.}
The two terms of \cref{eq:donor_following} differ mainly when the replacement removes an obstacle. Take grid text. With its own map, it answers occupied on 93.8\% of the occupied questions whose map-rule answer is occupied, and free on 57.3\% of the free questions whose map-rule answer is free. A replacement map that adds an obstacle is followed nearly as often as the first rate (91.1\%). A replacement map that removes the obstacle is followed in 34.7\% of cases, well below the second (1,039 eligible questions per seed, three seeds). The shortfall remains when the donor region is observed and empty (41.0\% against 62.9\%). It appears in each seed and for every map form, where obstacle-free replacements are followed 13 to 37 points less often than the form answers free with its own map (exploratory). When a replacement removes an obstacle, the retained cameras and detections still come from the scene that contains it. This analysis cannot separate their contribution from a prior of the model.

\begin{figure}[t]
\centering
\input{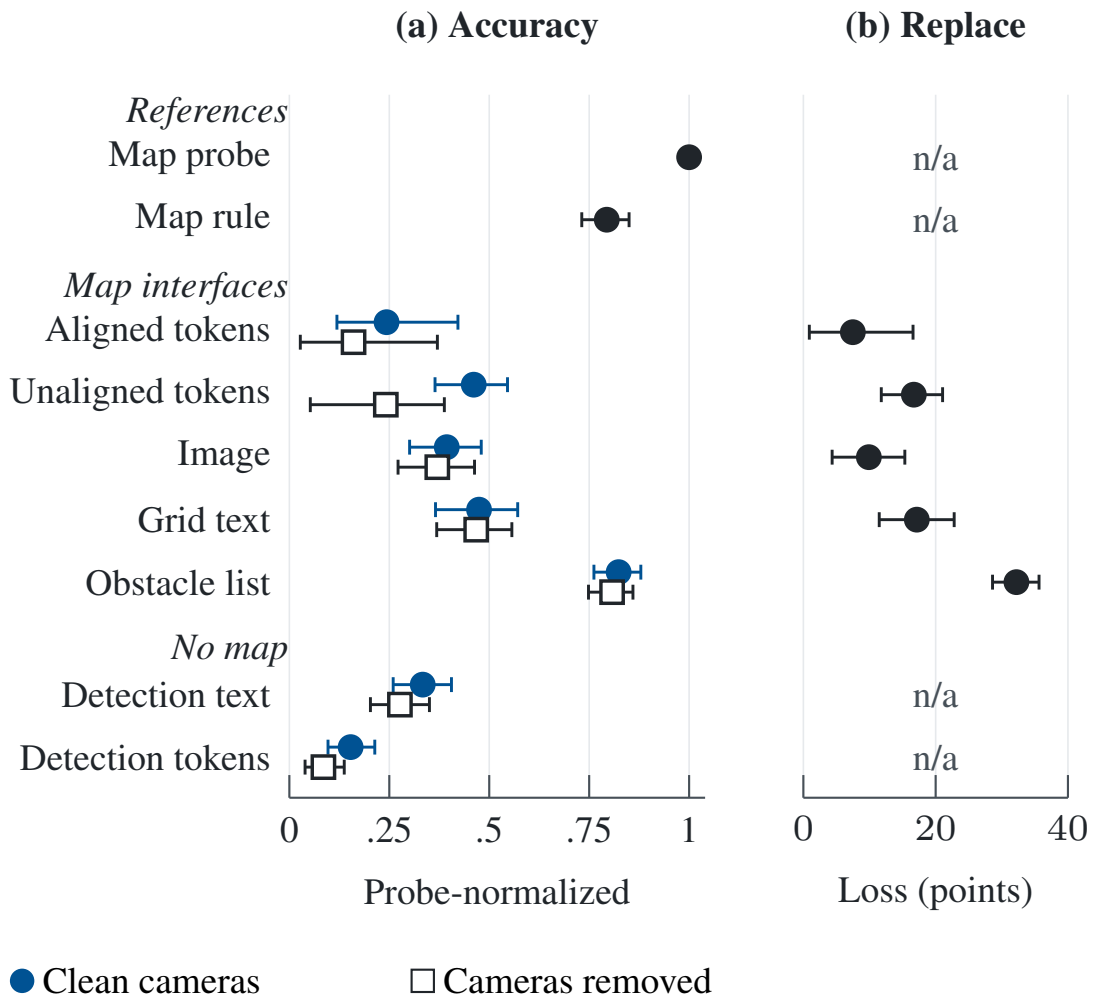}
\caption{\textbf{Reading the map and depending on it.}
(a) Probe-normalized accuracy (0: chance, 1: map probe) with clean cameras (filled) or cameras removed (open).
(b) Loss under map replacement, dark/blurred cameras.
Scene study, nuScenes-val, three seeds. Bars: 95\% intervals.}
\label{fig:ladder}
\end{figure}

\textbf{Depending on the map and reading it.}
\Cref{fig:ladder} keeps apart two measures that a single score would mix: how well a form reports occupancy relative to the map probe (a), and how much its answers depend on the map (b). Dependence is the weaker requirement. Grid text and unaligned tokens lose about 17 points under replacement, yet reach less than half of the probe's margin over chance (43\% probe-normalized accuracy under dark cameras, \cref{tab:main}).

\par

\subsection{Starting Checkpoint and Training Length}
\label{app:start_budget}
In the registered result, aligned tokens are about ten points below grid text. Two training choices could produce such a difference without saying anything general about tokens and text: the checkpoint a run starts from, and the point at which the fixed budget stops it. We checked both. Both checks are exploratory.

\textbf{Starting checkpoint.}
The map runs of \cref{tab:main} start from the checkpoint with detections as tokens. \Cref{tab:app_text_parent} repeats aligned tokens and grid text from the checkpoint with detections as text, on the same cells, questions and 1,000-update stream, with one seed. Both token rows receive the same 2,000-update reconstruction recipe, fitted separately for their starting checkpoint. From the text checkpoint, aligned tokens reach 67.4\% under dark cameras and grid text 68.0\%. From the token checkpoint the corresponding values are 54.8\% and 64.5\%. Changing the starting checkpoint thus closes most of the difference in this control, and it raises the replacement loss of aligned tokens from 3.6 to 13.9 points, the level of grid text. With one seed, the paired interval of the remaining difference crosses zero and also the $-3$-point equivalence boundary. The control shows that the starting checkpoint matters. It is no evidence that the two forms are equivalent.

\begin{table*}[t]
\centering
\caption{\textbf{Aligned tokens and grid text from two starting checkpoints} (scene study, nuScenes-val, 2,096 questions, one seed, exploratory). Starting checkpoint: trained with detections as tokens or as text. Token rows are reconstruction-aligned. Map cells and training stream are fixed. Clean, Dark, Removed: balanced accuracy in percent under that camera condition. Replacement losses are points with paired scene-bootstrap 95\% intervals.}
\label{tab:app_text_parent}
\nonfiguretabstyle
\begin{tabular}{llrrrr}
\toprule
\nonfigureheader
\textbf{Starting checkpoint} & \textbf{Map form} & \textbf{Clean} & \textbf{Dark} & \textbf{Removed} & \textbf{Map-replacement loss}\\
\midrule
Detector tokens & Aligned tokens & 56.2 & 54.8 & 51.2 & $3.57\, [2.08, 5.07]$\\
Detector tokens & Grid text & 68.1 & 64.5 & 69.8 & $13.01\, [9.47, 16.46]$\\
Detector text & Aligned tokens & 67.4 & 67.4 & 64.8 & $13.94\, [9.71, 17.91]$\\
Detector text & Grid text & 70.6 & 68.0 & 71.0 & $14.72\, [9.92, 19.13]$\\
\bottomrule
\end{tabular}

\end{table*}\par

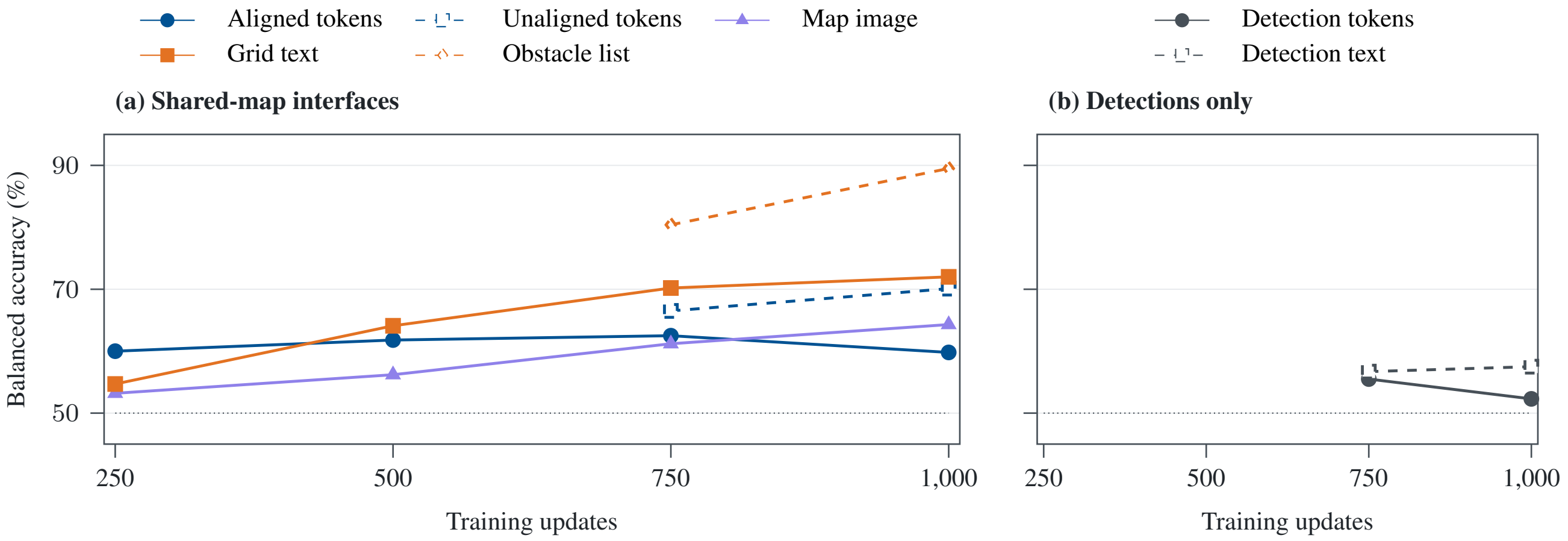
\begin{figure*}[t]
\centering
\begin{tikzpicture}
\begin{groupplot}[app axis,group style={group size=2 by 1,horizontal sep=.85cm,y descriptions at=edge left},height=3.40cm,ymin=45,ymax=95,ytick={50,70,90},xmin=240,xmax=1010,xtick={250,500,750,1000},xticklabels={250,500,750,{1,000}},xlabel={Training updates}]
\nextgroupplot[width=9.4cm,title={(a) Shared-map interfaces},ylabel={Balanced accuracy (\%)},legend to name=appLearningMaps,legend columns=3]
\AppCurve{app_learning_R}{color=cTok,mark=*,mark options={fill=cTok}}
\AppCurve{app_learning_R_NA}{color=cTok,mark=square*,mark options={fill=white},dashed}
\AppCurve{app_learning_RI}{color=cImg,mark=triangle*,mark options={fill=cImg}}
\AppCurve{app_learning_RG}{color=cTxt,mark=square*,mark options={fill=cTxt}}
\AppCurve{app_learning_RL}{color=cTxt,mark=diamond*,mark options={fill=white},dashed}
\addlegendimage{color=cTok,mark=*,mark options={fill=cTok}}
\addlegendentry{Aligned tokens}
\addlegendimage{color=cTok,mark=square*,mark options={fill=white},dashed}
\addlegendentry{Unaligned tokens}
\addlegendimage{color=cImg,mark=triangle*,mark options={fill=cImg}}
\addlegendentry{Map image}
\addlegendimage{color=cTxt,mark=square*,mark options={fill=cTxt}}
\addlegendentry{Grid text}
\addlegendimage{color=cTxt,mark=diamond*,mark options={fill=white},dashed}
\addlegendentry{Obstacle list}
\draw[cMuted,densely dotted] (axis cs:250,50)--(axis cs:1000,50);
\nextgroupplot[width=5.5cm,title={(b) Detections only},legend to name=appLearningDetections,legend columns=1]
\AppCurve{app_learning_J}{color=cMuted,mark=*,mark options={fill=cMuted}}
\AppCurve{app_learning_T}{color=cMuted,mark=square*,mark options={fill=white},dashed}
\addlegendimage{color=cMuted,mark=*,mark options={fill=cMuted}}
\addlegendentry{Detection tokens}
\addlegendimage{color=cMuted,mark=square*,mark options={fill=white},dashed}
\addlegendentry{Detection text}
\draw[cMuted,densely dotted] (axis cs:250,50)--(axis cs:1000,50);
\end{groupplot}
\node[anchor=south,inner sep=0] at ([yshift=.60cm]group c1r1.north) {\pgfplotslegendfromname{appLearningMaps}};
\node[anchor=south,inner sep=0] at ([yshift=.60cm]group c2r1.north) {\pgfplotslegendfromname{appLearningDetections}};
\end{tikzpicture}
\caption{\textbf{Occupancy during task training.} Development, dark/blurred cameras, three-seed means. Markers show the saved checkpoints, with straight lines between observations. Dashed horizontal lines mark chance. Grid text and image still rise at update 1,000, and aligned tokens peak at 750. For unaligned tokens, the obstacle list and the two detection interfaces, only updates 750 and 1,000 were saved.}
\label{fig:app_learning}
\end{figure*}

\textbf{Training length.}
Development accuracy at the saved checkpoints shows that the budget does not stop the forms at comparable points (\cref{fig:app_learning}). Grid text and the image still rise at update 1,000, while aligned tokens peak at update 750. At update 1,000 the three development seeds score 68\%, 76\% and 72\% for grid text, 65\%, 66\% and 62\% for the image, and 54\%, 73\% and 52\% for aligned tokens. The fixed budget therefore compares the recipes at 1,000 updates. Where each form would end after longer training is open, and we did not train beyond 1,000 updates.

\par

\subsection{What Reconstruction Training Preserves}
\label{sec:exp_negative}
Reconstruction training lowers later accuracy (\cref{sec:exp_map}). An obvious explanation would be that the stage failed and the aligned tokens lost the map. Three checks say otherwise. The map is in the tokens, the frozen model can read most of it back, and the same holds for detections.

\phantomsection\textbf{Is the map still in the tokens?}\label{app:tokens}
It is, for a linear readout. Across 601 development keyframes (126,210 cells), a ridge readout fitted on 80\% of the scenes and tested on the other 20\% recovers the cell symbols with an accuracy of 100\%, the log counts with $R^2=0.9995$ and the height with $R^2=0.999$. Most of a token is position: the per-cell mean holds 96--97\% of the aligned-token variance. After removing this positional mean, the readout still gives 100\%, 0.91 and 0.97, with similar results under a frame split. \Cref{fig:forms}b shows this remaining content, whose first principal component follows the occupied cells with $r=0.92$. The tokens do not resemble words, however. Their norms are about 50, compared with 1.5 for word embeddings, and the cosine to the nearest word is about 0.09. A linear readout shows that the content is present. It is no test of what the language model generates from it.

\textbf{Can the frozen model read the map back?}
Mostly. After reconstruction training and before task training, we let the model reconstruct grids greedily, without cameras, with a 900-token limit. The sample has 16 development frames, one per scene, disjoint from training. \Cref{tab:reconstruction_regions} scores the output at four levels. Cell strings are reproduced exactly for 86.8--90.1\% of the 3,360 cells, but the numerical values of the 488 cells with obstacle returns for only 13.7--32.2\%, and no whole grid is exact. Agreement on the parsed numbers equals agreement on the strings, so formatting does not explain the discrepancies. What survives is the part that the occupancy question needs. The test for at least three returns agrees with the original for 98.0--99.8\% of the cells, with a recall of 83.6--98.9\%.

To see what this means for a question, we apply the map rule to all six regions of each frame, using the original overlap masks and a threshold of 3. A readable count of three or more establishes occupancy even if the height is incomplete. Otherwise, a free answer requires every overlapping count to be readable, with no imputation. All three runs from the token starting checkpoint preserve 96 of 96 original-map answers. The run from the text starting checkpoint preserves 95 of 96 and changes one occupied answer to free. Only seven of these frame and region pairs carry a label in \benchname, four occupied and three free, and every run matches those seven. The check is small and concerns the model before task training. We did not relate it to the errors of the final models.

\begin{table*}[t]
\centering
\caption{\textbf{What the frozen model writes back after reconstruction training, before task training.}
Sixteen development frames, 3,360 cells, one row per run. Cell strings: cells reproduced exactly. Return-cell values: exact values on the 488 cells with returns. $n\geq3$: recall and agreement of the test for at least three returns. Region agreement: regions on which the map rule gives the same answer as on the original grid. Percentages except region agreement. No grid is exact.}
\label{tab:reconstruction_regions}
\nonfiguretabstyle
\begin{tabular}{llrrrrr}
\toprule
\nonfigureheader
\textbf{Starting checkpoint} & \textbf{Seed} & \textbf{Cell strings} & \textbf{Return-cell values} & \textbf{$n\geq3$ recall} & \textbf{$n\geq3$ agreement} & \textbf{Region agreement}\\
\midrule
Detector tokens & 1 & 90.1 & 32.2 & 98.9 & 99.8 & 96/96\\
Detector tokens & 2 & 89.2 & 27.5 & 96.4 & 99.5 & 96/96\\
Detector tokens & 3 & 86.8 & 13.7 & 83.6 & 98.0 & 96/96\\
Detector text & 1 & 88.5 & 21.9 & 97.8 & 99.7 & 95/96\\
\bottomrule
\end{tabular}

\end{table*}\par

\textbf{Reconstruction works, and reporting still drops.}
The same holds for detections. Reconstruction training recovers the class of named objects with an accuracy of 99\%, the range within 2\,m in 89--92\% of cases and the velocity within 1\,m/s in 68--74\%. Yet after task training, aligned detection tokens lose 7.2 [5.1, 9.4] points on the object questions relative to unaligned tokens across three seeds. Aligned map tokens similarly lose 9.9 [0.6, 17.7] val occupancy points under dark cameras. Under this recipe, learning to reproduce the input and reporting from it diverge. We did not test other reconstruction recipes.
\subsection{Missed Detections, Clearance and Regions}
\label{app:other_questions}
\textbf{When the detector misses the obstacle.}
The map should matter most where the detections fail. In the detector-miss condition on val, the list and grid text are 30 [27, 33] and 13 [9, 18] points above detection tokens. For aligned tokens the gain is unresolved.

\textbf{Clearance and the first obstacle.}
Occupancy asks whether something is there. The clearance questions ask how far away it is, to within 1\,m, and on these every form is weak: no entry of \cref{tab:app_clear} exceeds 24\%. The question is hard for a reference as well. A probe on the raster reaches 35\% for blockers without an annotation box and 53\% for blockers with one. The models do use the map for clearance. Replacing it lowers clearance accuracy on blockers without a box by 11 [3, 20] points for the list and 8 [2, 15] for grid text. For the first-obstacle questions the map can help less, because it does not contain the obstacle's semantic group. On blockers without a box, always answering ``structure'' scores 65\%, and the models score 37--60\%. We therefore report those results only descriptively.

\begin{table*}[t]
\centering
\caption{\textbf{Clearance: answers within 1\,m of the reference} (\%, development, dark/blurred cameras). Rows: the first blocker has no annotation box (non-box), has one (box), or the path is clear to 25\,m (open). Columns: detections without a map, and the five map forms.}
\label{tab:app_clear}
\nonfiguretabstyle
\begin{tabular}{lrrrrrrrr}
\toprule
\nonfigureheader
& \multicolumn{3}{c}{\textbf{No map: detections as}} & \multicolumn{5}{c}{\textbf{Map as}}\\
\cmidrule(lr){2-4}\cmidrule(lr){5-9}
\nonfigureheader
\textbf{Group} & \textbf{tokens} & \textbf{text} & \textbf{aligned tok.} & \textbf{aligned tok.} & \textbf{unaligned tok.} & \textbf{image} & \textbf{grid text} & \textbf{list}\\
\midrule
non-box & 13 & 16 & 14 & 19 & 16 & 13 & 20 & 22\\
box & 10 & 9 & 10 & 21 & 17 & 11 & 16 & 21\\
open & 1 & 5 & 1 & 1 & 14 & 13 & 24 & 7\\
\bottomrule
\end{tabular}
\end{table*}\par

\begin{figure*}[t]
\centering
\begin{tikzpicture}
\begin{groupplot}[app axis,group style={group size=2 by 1,horizontal sep=.75cm,y descriptions at=edge left},width=7.40cm,height=3.45cm,ymin=45,ymax=100,ytick={50,75,100}]
\nextgroupplot[title={(a) Distance band},ylabel={Balanced accuracy (\%)},xmin=-.12,xmax=1.12,xtick={0,1},xticklabels={{\shortstack{5--15 m\\($n=746$)}},{\shortstack{15--25 m\\($n=362$)}}},legend to name=appRegions,legend columns=3]
\AppCurve{app_regions_range_R}{color=cTok,mark=*,mark options={fill=cTok}}
\AppCurve{app_regions_range_R_NA}{color=cTok,mark=square*,mark options={fill=white},dashed}
\AppCurve{app_regions_range_RI}{color=cImg,mark=triangle*,mark options={fill=cImg}}
\AppCurve{app_regions_range_RG}{color=cTxt,mark=square*,mark options={fill=cTxt}}
\AppCurve{app_regions_range_RL}{color=cTxt,mark=diamond*,mark options={fill=white},dashed}
\addlegendimage{color=cTok,mark=*,mark options={fill=cTok}}
\addlegendentry{Aligned tokens}
\addlegendimage{color=cTok,mark=square*,mark options={fill=white},dashed}
\addlegendentry{Unaligned tokens}
\addlegendimage{color=cImg,mark=triangle*,mark options={fill=cImg}}
\addlegendentry{Map image}
\addlegendimage{color=cTxt,mark=square*,mark options={fill=cTxt}}
\addlegendentry{Grid text}
\addlegendimage{color=cTxt,mark=diamond*,mark options={fill=white},dashed}
\addlegendentry{Obstacle list}
\draw[cMuted,densely dotted] (axis cs:-.12,50)--(axis cs:1.12,50);
\nextgroupplot[title={(b) Road region},xmin=-.12,xmax=2.12,xtick={0,1,2},xticklabels={{\shortstack{Left\\($n=465$)}},{\shortstack{Path\\($n=217$)}},{\shortstack{Right\\($n=426$)}}}]
\AppCurve{app_regions_region_R}{color=cTok,mark=*,mark options={fill=cTok}}
\AppCurve{app_regions_region_R_NA}{color=cTok,mark=square*,mark options={fill=white},dashed}
\AppCurve{app_regions_region_RI}{color=cImg,mark=triangle*,mark options={fill=cImg}}
\AppCurve{app_regions_region_RG}{color=cTxt,mark=square*,mark options={fill=cTxt}}
\AppCurve{app_regions_region_RL}{color=cTxt,mark=diamond*,mark options={fill=white},dashed}
\draw[cMuted,densely dotted] (axis cs:-.12,50)--(axis cs:2.12,50);
\end{groupplot}
\coordinate (appLegendAnchor) at ($(group c1r1.north)!0.5!(group c2r1.north)$);
\node[anchor=south,inner sep=0] at ([yshift=.65cm]appLegendAnchor) {\pgfplotslegendfromname{appRegions}};
\end{tikzpicture}
\caption{\textbf{Occupancy by distance band and by side.} Five map forms, development, dark/blurred cameras, descriptive means without intervals. The two panels regroup the same 1,108 questions, with sample counts below the axes. Grid text falls from left to right, and the obstacle list does not.}
\label{fig:app_regions}
\end{figure*}
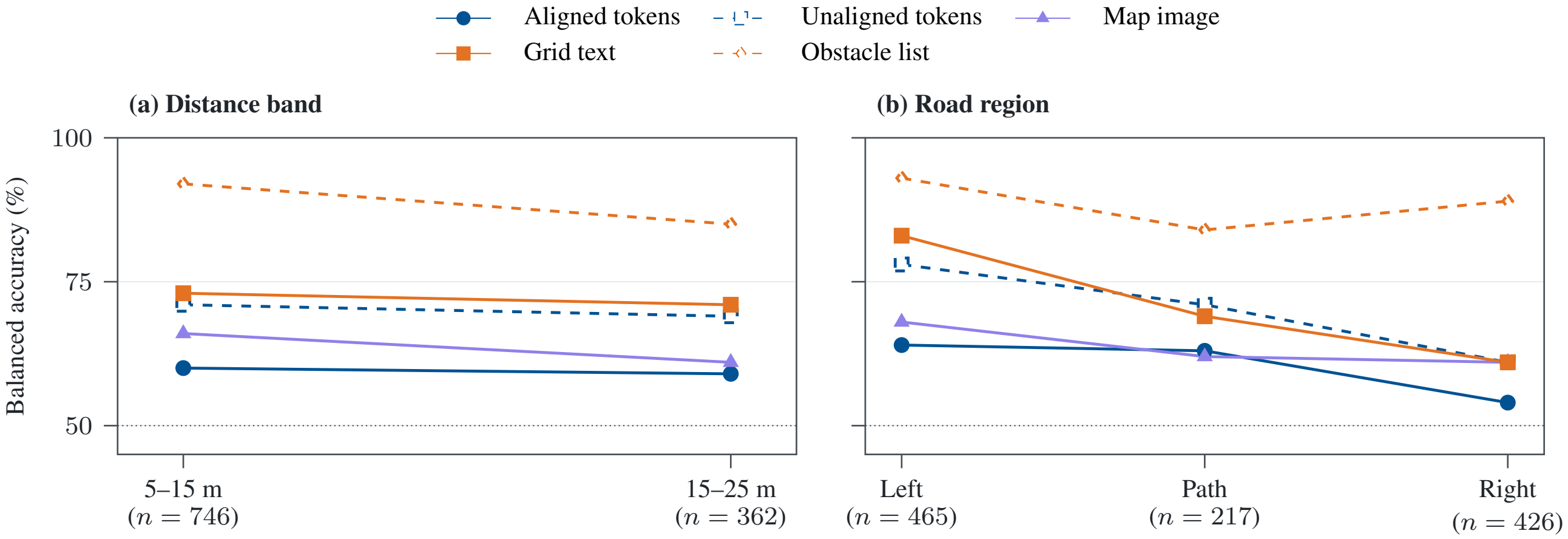

\textbf{Differences between regions.}
\Cref{fig:app_regions} regroups the 1,108 development questions once by distance and once by side (exploratory, without intervals). Between the two distance bands, accuracy differs by 1 to 7 points. The side matters more. Grid text scores 83\% on the left and 61\% on the right, where curbs, walls, and vegetation dominate. The list reaches 89--93\% on both sides. Part of the left-side score does not need the map: detection text without a map already reaches 64\% there. The effect of removing cameras also depends on the region. With cameras removed, learned map tokens lose 45--67\% of their above-chance accuracy on the left and in the path. Relative to grid text, the additional removal loss of aligned tokens is 8.3 [3.6, 14.4] points on the left, 9.0 [2.1, 15.8] in the path and 0.2 [$-5.4$, 5.1] on the right. We did not isolate the cause of these differences.

\par

\section{Changed, Missing and Degraded Inputs}
\label{app:mechanism_status}\label{app:completed}
Removing an input changes two things at once: its content is gone, and the prompt takes a form that the model never saw in training. The interventions behind \cref{sec:exp_map_cameras} are built to keep these apart. \Cref{app:cameras} compares four camera interventions and measures how many answers change when nothing changes. \Cref{app:fog,app:weather} degrade the inputs instead of removing them, first with simulated fog on cameras and LiDAR and then with the naturally dark and rainy scenes of nuScenes-val. \Cref{app:projected} adds two interfaces that the main paper mentions only briefly: LiDAR projected into the camera views, and a released VLM without task training.
\subsection{Replacing, Blanking and Removing Cameras}
\label{app:cameras}
Four camera interventions separate what the images show from the fact that they are present. Replacement supplies the six images of another keyframe. It changes the scene content and preserves the six image slots. Black frames remove the content and still preserve image sizes, visual token counts, and multimodal position IDs. Removal deletes the images. This changes the input sequence and introduces a missing-camera pattern that is not present in task training. Dark/blurred images, in contrast, occur during training. Checks ensure that the map and sensor tensors remain fixed in all four.

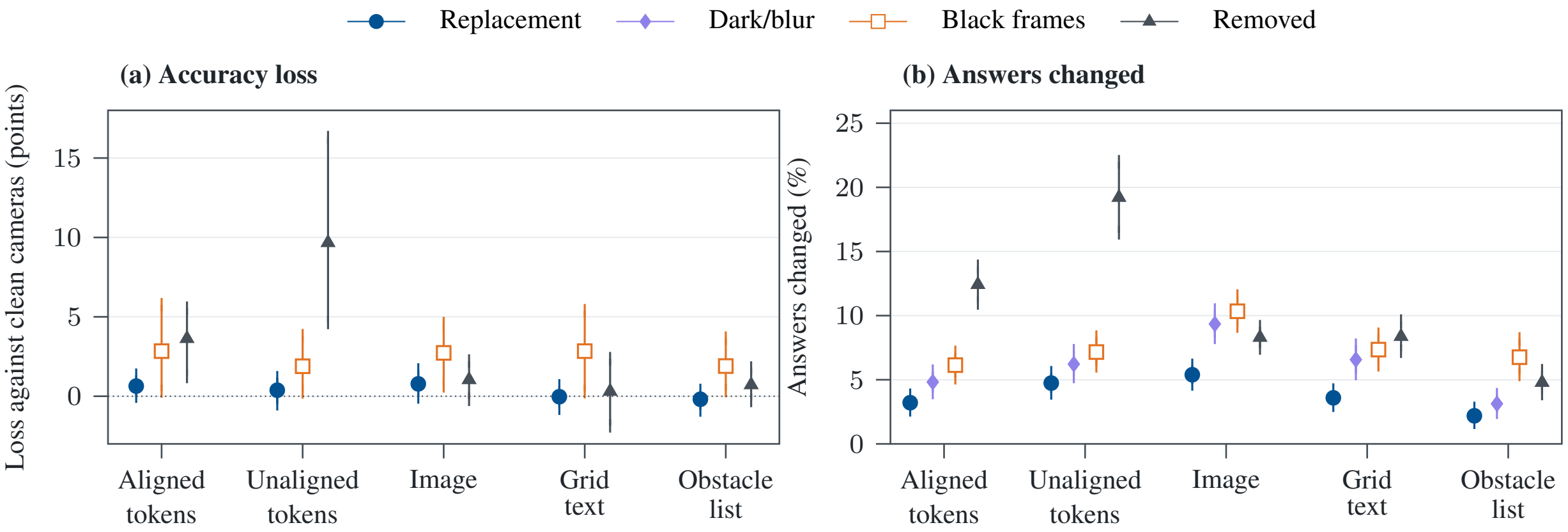
\begin{figure*}[t]
\centering
\begin{tikzpicture}
\begin{groupplot}[app axis,group style={group size=2 by 1,horizontal sep=1.15cm},width=6.95cm,height=3.45cm,xmin=-.38,xmax=4.38,xtick={0,1,2,3,4},xticklabels={{\shortstack{Aligned\\tokens}},{\shortstack{Unaligned\\tokens}},{Image},{\shortstack{Grid\\text}},{\shortstack{Obstacle\\list}}}]
\nextgroupplot[title={(a) Accuracy loss},ylabel={Loss against clean cameras (points)},ymin=-3,ymax=18,ytick={0,5,10,15},legend to name=appCameraControls,legend columns=4]
\AppErrors{app_camera_controls_loss_swap}{color=cTok,mark=*,mark options={fill=cTok}}
\AppPoints{app_camera_controls_loss_swap}{color=cTok,mark=*,mark options={fill=cTok}}
\AppErrors{app_camera_controls_loss_black}{color=cTxt,mark=square*,mark options={fill=white}}
\AppPoints{app_camera_controls_loss_black}{color=cTxt,mark=square*,mark options={fill=white}}
\AppErrors{app_camera_controls_loss_removed}{color=cMuted,mark=triangle*,mark options={fill=cMuted}}
\AppPoints{app_camera_controls_loss_removed}{color=cMuted,mark=triangle*,mark options={fill=cMuted}}
\addlegendimage{color=cTok,mark=*,mark options={fill=cTok}}
\addlegendentry{Replacement}
\addlegendimage{color=cImg,mark=diamond*,mark options={fill=cImg}}
\addlegendentry{Dark/blur}
\addlegendimage{color=cTxt,mark=square*,mark options={fill=white}}
\addlegendentry{Black frames}
\addlegendimage{color=cMuted,mark=triangle*,mark options={fill=cMuted}}
\addlegendentry{Removed}
\draw[cMuted,densely dotted] (axis cs:-.38,0)--(axis cs:4.38,0);
\nextgroupplot[title={(b) Answers changed},ylabel={Answers changed (\%)},ymin=0,ymax=26,ytick={0,5,10,15,20,25}]
\AppErrors{app_camera_controls_change_swap}{color=cTok,mark=*,mark options={fill=cTok}}
\AppPoints{app_camera_controls_change_swap}{color=cTok,mark=*,mark options={fill=cTok}}
\AppErrors{app_camera_controls_change_dark}{color=cImg,mark=diamond*,mark options={fill=cImg}}
\AppPoints{app_camera_controls_change_dark}{color=cImg,mark=diamond*,mark options={fill=cImg}}
\AppErrors{app_camera_controls_change_black}{color=cTxt,mark=square*,mark options={fill=white}}
\AppPoints{app_camera_controls_change_black}{color=cTxt,mark=square*,mark options={fill=white}}
\AppErrors{app_camera_controls_change_removed}{color=cMuted,mark=triangle*,mark options={fill=cMuted}}
\AppPoints{app_camera_controls_change_removed}{color=cMuted,mark=triangle*,mark options={fill=cMuted}}
\end{groupplot}
\coordinate (appLegendAnchor) at ($(group c1r1.north)!0.5!(group c2r1.north)$);
\node[anchor=south,inner sep=0] at ([yshift=.65cm]appLegendAnchor) {\pgfplotslegendfromname{appCameraControls}};
\end{tikzpicture}
\caption{\textbf{Camera interventions for the five map forms.} nuScenes-val, 149 scenes, three seeds, exploratory. (a) Accuracy loss relative to clean cameras, with 95\% intervals across scenes and seeds. (b) Share of changed answers, with scene intervals and seeds pooled. Removal costs unaligned tokens 9.7 points, and every other loss is below four points. Each intervention changes between 2\% and 19\% of the answers.}
\label{fig:app_camera_controls}
\end{figure*}

For the five map forms, \cref{fig:app_camera_controls} shows the loss against clean cameras and the share of changed answers, on 2,096 questions from 149 scenes and three seeds. Replacement costs every form less than one point, and black frames 1.89--2.84 points. Removal stands out for one form: unaligned tokens lose 9.67 points, and no other loss exceeds four points. The interventions ran in batches of four, while the original evaluation defaults to 16. Batch arrangement can therefore contribute to the differences, which the replay with unchanged inputs below quantifies. Question IDs, scenes, regions, targets, and conditions are matched before rescoring with fs\_v1.1.

\par

\textbf{Small accuracy changes can hide changed answers.}
Replacement barely moves accuracy, but it changes answers in both directions. For grid text, 1.78\% of answers change from correct to incorrect and 1.81\% from incorrect to correct. Its answer-change rate is 3.59\%, while the mean loss in balanced accuracy is $-0.03$ [$-0.75$, 0.65] points. Aligned-token replacement loses 0.64 [0.01, 1.32] points, with 1.92\% right-to-wrong and 1.29\% wrong-to-right changes. Unaligned tokens show corresponding rates of 2.56\% and 2.18\%. Replacement changes fewer answers than dark/blur for all five forms.

The loss need not equal the difference between the two transition percentages, for two reasons. The percentages use all paired questions as the denominator, pooling three seeds over 2,096 questions, without weighting. The loss is computed from balanced accuracy, which weights the occupied and free classes equally.

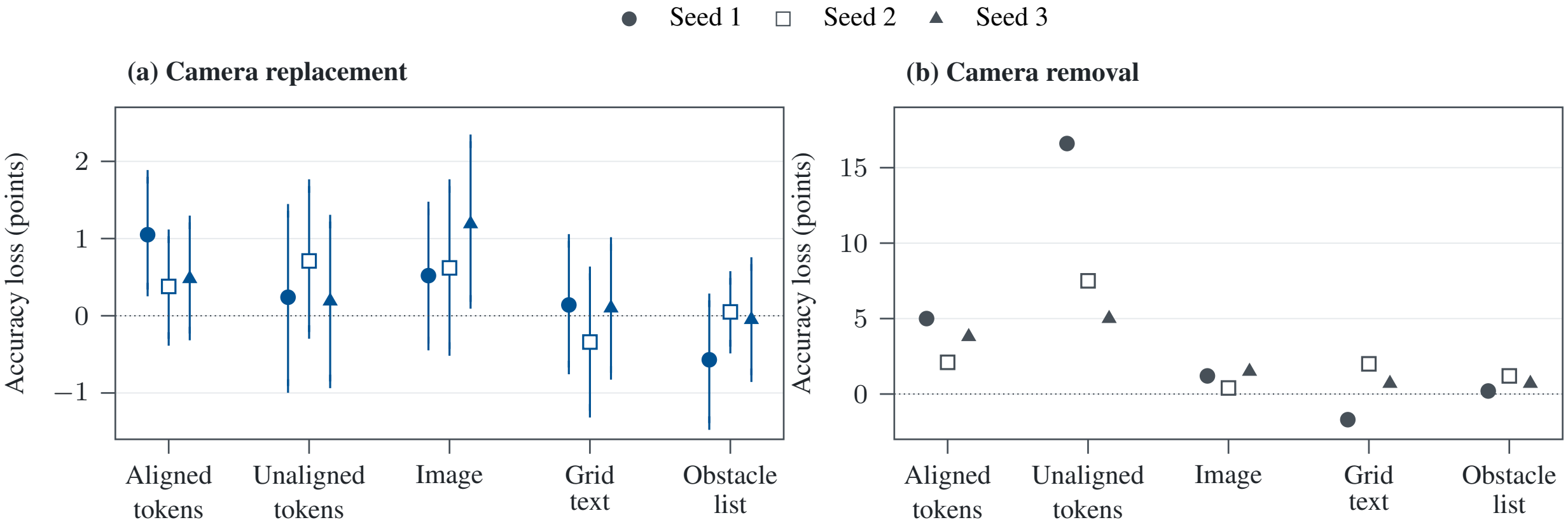
\begin{figure*}[t]
\centering
\begin{tikzpicture}
\begin{groupplot}[app axis,group style={group size=2 by 1,horizontal sep=1.15cm},width=6.95cm,height=3.45cm,xmin=-.38,xmax=4.38,ylabel={Accuracy loss (points)},xtick={0,1,2,3,4},xticklabels={{\shortstack{Aligned\\tokens}},{\shortstack{Unaligned\\tokens}},{Image},{\shortstack{Grid\\text}},{\shortstack{Obstacle\\list}}}]
\nextgroupplot[title={(a) Camera replacement},ymin=-1.6,ymax=2.7,ytick={-1,0,1,2},legend to name=appCameraSeeds,legend columns=3]
\AppErrors{app_camera_seeds_swap_1}{color=cTok,mark=*,mark options={fill=cTok}}
\AppPoints{app_camera_seeds_swap_1}{color=cTok,mark=*,mark options={fill=cTok}}
\AppErrors{app_camera_seeds_swap_2}{color=cTok,mark=square*,mark options={fill=white}}
\AppPoints{app_camera_seeds_swap_2}{color=cTok,mark=square*,mark options={fill=white}}
\AppErrors{app_camera_seeds_swap_3}{color=cTok,mark=triangle*,mark options={fill=cTok}}
\AppPoints{app_camera_seeds_swap_3}{color=cTok,mark=triangle*,mark options={fill=cTok}}
\addlegendimage{only marks,color=cMuted,mark=*,mark options={fill=cMuted}}
\addlegendentry{Seed 1}
\addlegendimage{only marks,color=cMuted,mark=square*,mark options={fill=white}}
\addlegendentry{Seed 2}
\addlegendimage{only marks,color=cMuted,mark=triangle*,mark options={fill=cMuted}}
\addlegendentry{Seed 3}
\draw[cMuted,densely dotted] (axis cs:-.38,0)--(axis cs:4.38,0);
\nextgroupplot[title={(b) Camera removal},ymin=-3,ymax=19,ytick={0,5,10,15}]
\AppPoints{app_camera_seeds_remove_1}{color=cMuted,mark=*,mark options={fill=cMuted}}
\AppPoints{app_camera_seeds_remove_2}{color=cMuted,mark=square*,mark options={fill=white}}
\AppPoints{app_camera_seeds_remove_3}{color=cMuted,mark=triangle*,mark options={fill=cMuted}}
\draw[cMuted,densely dotted] (axis cs:-.38,0)--(axis cs:4.38,0);
\end{groupplot}
\coordinate (appLegendAnchor) at ($(group c1r1.north)!0.5!(group c2r1.north)$);
\node[anchor=south,inner sep=0] at ([yshift=.65cm]appLegendAnchor) {\pgfplotslegendfromname{appCameraSeeds}};
\end{tikzpicture}
\caption{\textbf{Camera replacement and removal by seed.} Five map forms, 2,096 val questions, exploratory. Circle, open square, and triangle denote seeds 1, 2, and 3. (a) Replacement, with paired scene-bootstrap 95\% intervals. (b) Removal, as point estimates without intervals. Replacement stays within about one point for every seed. Removal costs the unaligned-token seeds 5 to 17 points.}
\label{fig:app_camera_seeds}
\end{figure*}

\textbf{What removal does to the answers.}
All three unaligned-token seeds lose accuracy when the cameras are removed (\cref{fig:app_camera_seeds}): 16.6, 7.5 and 5.0 points, with scene intervals [12.2, 20.4], [5.4, 9.5] and [3.1, 6.8]. The corresponding losses from replacement are much smaller. The answers show what happens. Unaligned seed 1 shifts from 73\% to 98\% occupied answers after removal, so removal pushes the model toward a single answer. The same statistic explains why aligned tokens seem to withstand removal. Aligned seed 1 already answers occupied on 93\% of the clean questions, rising to 99\% without cameras. On a balanced question set, a model with 93\% occupied answers cannot score much above 57\%. It has little accuracy left to lose, so its small removal loss is a floor and no sign of robustness.

\par

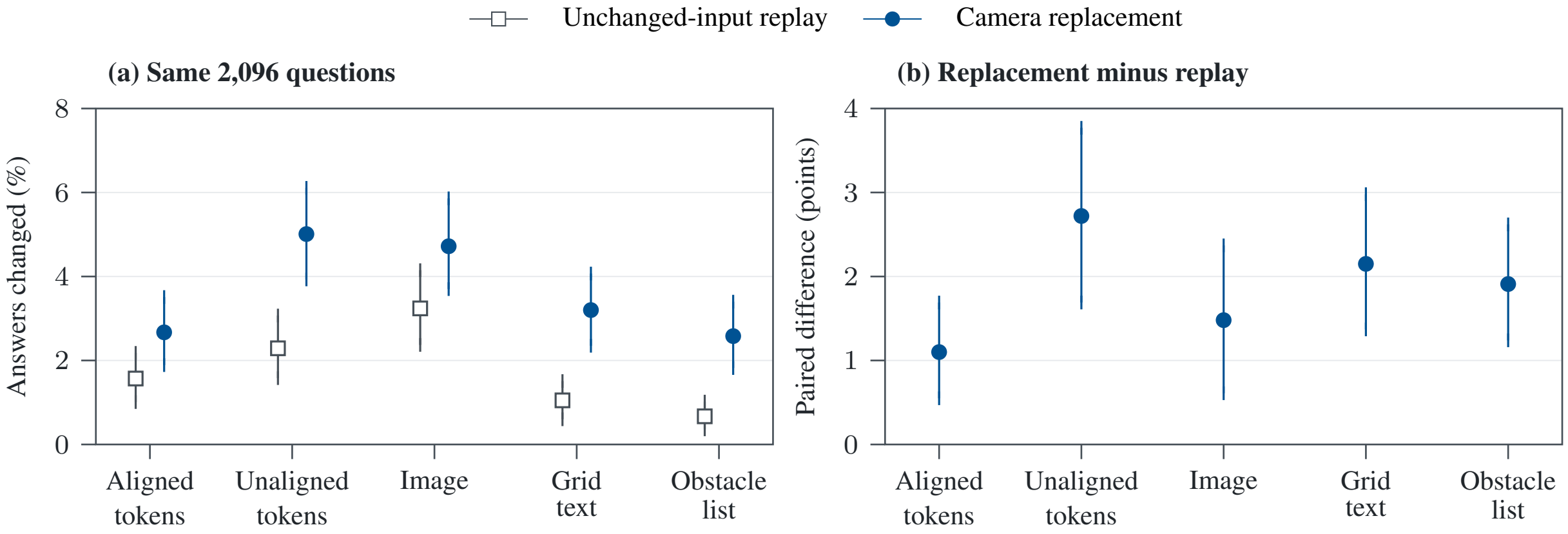
\begin{figure*}[t]
\centering
\begin{tikzpicture}
\begin{groupplot}[app axis,group style={group size=2 by 1,horizontal sep=1.15cm},width=6.95cm,height=3.45cm,xmin=-.38,xmax=4.38,xtick={0,1,2,3,4},xticklabels={{\shortstack{Aligned\\tokens}},{\shortstack{Unaligned\\tokens}},{Image},{\shortstack{Grid\\text}},{\shortstack{Obstacle\\list}}}]
\nextgroupplot[title={(a) Same 2,096 questions},ylabel={Answers changed (\%)},ymin=0,ymax=8,ytick={0,2,4,6,8},legend to name=appRepeatability,legend columns=2]
\AppErrors{app_repeatability_replay}{color=cMuted,mark=square*,mark options={fill=white}}
\AppPoints{app_repeatability_replay}{color=cMuted,mark=square*,mark options={fill=white}}
\AppErrors{app_repeatability_swap}{color=cTok,mark=*,mark options={fill=cTok}}
\AppPoints{app_repeatability_swap}{color=cTok,mark=*,mark options={fill=cTok}}
\addlegendimage{color=cMuted,mark=square*,mark options={fill=white}}
\addlegendentry{Unchanged-input replay}
\addlegendimage{color=cTok,mark=*,mark options={fill=cTok}}
\addlegendentry{Camera replacement}
\nextgroupplot[title={(b) Replacement minus replay},ylabel={Paired difference (points)},ymin=0,ymax=4,ytick={0,1,2,3,4}]
\AppErrors{app_repeatability_excess}{color=cTok,mark=*,mark options={fill=cTok}}
\AppPoints{app_repeatability_excess}{color=cTok,mark=*,mark options={fill=cTok}}
\end{groupplot}
\coordinate (appLegendAnchor) at ($(group c1r1.north)!0.5!(group c2r1.north)$);
\node[anchor=south,inner sep=0] at ([yshift=.65cm]appLegendAnchor) {\pgfplotslegendfromname{appRepeatability}};
\end{tikzpicture}
\caption{\textbf{Answer changes under camera replacement and with unchanged inputs.} Scene study, seed 1, exploratory, 2,096 questions and 95\% scene-bootstrap intervals. (a) Share of changed answers when the unchanged inputs are replayed in shuffled batches, and under camera replacement. (b) Their paired difference, which is above zero for every form.}
\label{fig:app_repeatability}
\end{figure*}

\textbf{Do answers change when nothing changes?}
Batched generation is not perfectly repeatable in our setup: with unchanged inputs, some answers change when the batch order changes. The 2--5\% of answers that change under camera replacement therefore need a baseline. For seed 1 we replayed all 2,096 questions with unchanged inputs and shuffled batches (exploratory). Between 0.67\% and 3.24\% of the answers change, depending on the map form (\cref{fig:app_repeatability}a). Replacement exceeds this floor for every form, with paired intervals above zero (\cref{fig:app_repeatability}b). A second replay, with a batch size of 1 on the first 300 eligible questions, is in the code package. The floors hold for the tested checkpoints and batch sizes.

\par

\subsection{Simulated Fog on Cameras and LiDAR}
\label{app:fog}
Dark and blurred images degrade only the cameras. Fog is the one degradation that we also apply to the LiDAR, so it shows what happens when the map itself is built from a degraded sweep.

\textbf{Simulation.}
Camera fog follows the Koschmieder model with extinction $\alpha=0.06$, airlight 0.85, and depth interpolated from clean LiDAR. LiDAR fog corrupts the source sweep at the same extinction, which corresponds to a meteorological optical range of about 50\,m, and the map is then rebuilt from the corrupted sweep. We compare three conditions: clean inputs, camera fog with the clean map, and camera fog with cells or lists rebuilt from the fogged sweep. All three retain clean detections, their features and radar, and use unchanged task labels.

\begin{figure*}[t]
\centering
\begin{tikzpicture}
\begin{groupplot}[app axis,group style={group size=2 by 1,horizontal sep=1.35cm},height=3.45cm]
\nextgroupplot[width=8.9cm,title={(a) Input condition},ylabel={Balanced accuracy (\%)},ymin=45,ymax=95,ytick={50,70,90},xmin=-.12,xmax=2.12,xtick={0,1,2},xticklabels={Clean,Camera fog,{\shortstack{Camera fog +\\LiDAR fog}}},legend to name=appFogModels,legend columns=4]
\AppErrors{app_fog_models_R}{color=cTok,mark=*,mark options={fill=cTok}}
\AppCurve{app_fog_models_R}{color=cTok,mark=*,mark options={fill=cTok}}
\AppErrors{app_fog_models_RI}{color=cImg,mark=triangle*,mark options={fill=cImg}}
\AppCurve{app_fog_models_RI}{color=cImg,mark=triangle*,mark options={fill=cImg}}
\AppErrors{app_fog_models_RG}{color=cTxt,mark=square*,mark options={fill=cTxt}}
\AppCurve{app_fog_models_RG}{color=cTxt,mark=square*,mark options={fill=cTxt}}
\AppErrors{app_fog_models_RL}{color=cTxt,mark=diamond*,mark options={fill=white},dashed}
\AppCurve{app_fog_models_RL}{color=cTxt,mark=diamond*,mark options={fill=white},dashed}
\addlegendimage{color=cTok,mark=*,mark options={fill=cTok}}
\addlegendentry{Aligned tokens}
\addlegendimage{color=cImg,mark=triangle*,mark options={fill=cImg}}
\addlegendentry{Map image}
\addlegendimage{color=cTxt,mark=square*,mark options={fill=cTxt}}
\addlegendentry{Grid text}
\addlegendimage{color=cTxt,mark=diamond*,mark options={fill=white},dashed}
\addlegendentry{Obstacle list}
\draw[cMuted,densely dotted] (axis cs:-.12,50)--(axis cs:2.12,50);
\nextgroupplot[width=4.8cm,title={(b) Adding LiDAR fog},ylabel={Additional loss (points)},ymin=0,ymax=40,ytick={0,10,20,30,40},xmin=-.5,xmax=3.5,xtick={0,1,2,3},xticklabels={{\shortstack{Aligned\\tokens}},{\shortstack{Map\\image}},{\shortstack{Grid\\text}},{\shortstack{Obstacle\\list}}}]
\AppErrors{app_fog_models_loss_R}{color=cTok,mark=*,mark options={fill=cTok}}
\AppPoints{app_fog_models_loss_R}{color=cTok,mark=*,mark options={fill=cTok}}
\AppErrors{app_fog_models_loss_RI}{color=cImg,mark=triangle*,mark options={fill=cImg}}
\AppPoints{app_fog_models_loss_RI}{color=cImg,mark=triangle*,mark options={fill=cImg}}
\AppErrors{app_fog_models_loss_RG}{color=cTxt,mark=square*,mark options={fill=cTxt}}
\AppPoints{app_fog_models_loss_RG}{color=cTxt,mark=square*,mark options={fill=cTxt}}
\AppErrors{app_fog_models_loss_RL}{color=cTxt,mark=diamond*,mark options={fill=white},dashed}
\AppPoints{app_fog_models_loss_RL}{color=cTxt,mark=diamond*,mark options={fill=white},dashed}
\end{groupplot}
\coordinate (appLegendAnchor) at ($(group c1r1.north)!0.5!(group c2r1.north)$);
\node[anchor=south,inner sep=0] at ([yshift=.65cm]appLegendAnchor) {\pgfplotslegendfromname{appFogModels}};
\end{tikzpicture}
\caption{\textbf{Occupancy when cameras, or cameras and LiDAR, are fogged.} Camera fog alone changes little. With LiDAR fog, all four map forms fall to 50--56\%. (a) Accuracy under each input condition. (b) Paired additional loss from adding LiDAR fog to camera fog. Scene study, three seeds, 2,096 questions, 149 scenes. Bars show 95\% scene-and-seed intervals. Detections and radar remain unchanged.}
\label{fig:app_fog_models}
\end{figure*}
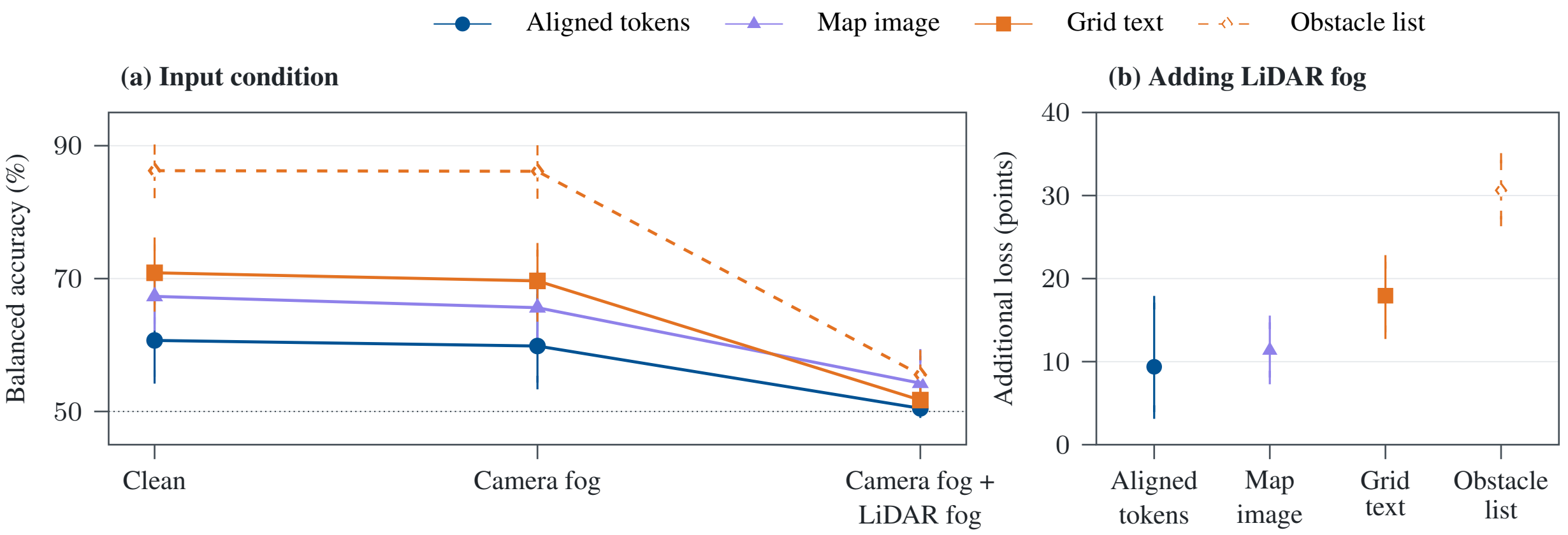

\textbf{Models.}
Camera fog alone costs each of the four tested map forms less than two points (\cref{fig:app_fog_models}a). Fogging the LiDAR sweep as well brings all four to 50--56\%, close to chance, whatever their clean accuracy. The form that started highest therefore loses most. On paired questions, the additional loss from LiDAR fog is 30.6 [27.1, 34.3] points for the obstacle list, against 9.4 [3.9, 17.1] for aligned tokens (\cref{fig:app_fog_models}b). We did not test unaligned map tokens or aligned detection tokens under fog. Camera-fog results for the detection-only interfaces are in the code package.

\par

\textbf{Is the loss in the model or in the map?}
When accuracy falls under LiDAR fog, the VLM may be misreading the map, or the map built from the fogged sweep may already be wrong. The reference readers separate the two, because they contain no language model. We give them the same fogged inputs. The map rule reads the cells rebuilt from the fogged sweep, and the list rule reads the rebuilt list together with the unchanged detection boxes. For the probe, we reconstruct the standardized logistic probe fitted to 9,310 clean training questions, with scenes disjoint from the val set. Its clean predictions reproduce every archived answer on the 2,096 questions, as do the clean map and list rules. The same probe then reads the fogged cells without being fitted on fog or on val targets.

\begin{figure*}[t]
\centering
\begin{tikzpicture}
\begin{groupplot}[app axis,group style={group size=3 by 1,horizontal sep=.60cm,y descriptions at=edge left},width=4.85cm,height=3.30cm,xmin=-.5,xmax=2.5,ymin=0,ymax=103,ytick={0,25,50,75,100},xtick={0,1,2},xticklabels={{\shortstack{Map\\rule}},{\shortstack{List +\\boxes}},Probe}]
\nextgroupplot[title={(a) Balanced accuracy},ylabel={Percent},legend to name=appFogReferences,legend columns=2]
\AppErrors{app_fog_references_accuracy_clean}{color=cTok,mark=*,mark options={fill=cTok}}
\AppPoints{app_fog_references_accuracy_clean}{color=cTok,mark=*,mark options={fill=cTok}}
\AppErrors{app_fog_references_accuracy_fog}{color=cTxt,mark=square*,mark options={fill=white}}
\AppPoints{app_fog_references_accuracy_fog}{color=cTxt,mark=square*,mark options={fill=white}}
\addlegendimage{color=cTok,mark=*,mark options={fill=cTok}}
\addlegendentry{Clean}
\addlegendimage{color=cTxt,mark=square*,mark options={fill=white}}
\addlegendentry{Camera + LiDAR fog}
\nextgroupplot[title={(b) Occupied correct}]
\AppErrors{app_fog_references_occupied_clean}{color=cTok,mark=*,mark options={fill=cTok}}
\AppPoints{app_fog_references_occupied_clean}{color=cTok,mark=*,mark options={fill=cTok}}
\AppErrors{app_fog_references_occupied_fog}{color=cTxt,mark=square*,mark options={fill=white}}
\AppPoints{app_fog_references_occupied_fog}{color=cTxt,mark=square*,mark options={fill=white}}
\nextgroupplot[title={(c) Free correct}]
\AppErrors{app_fog_references_free_clean}{color=cTok,mark=*,mark options={fill=cTok}}
\AppPoints{app_fog_references_free_clean}{color=cTok,mark=*,mark options={fill=cTok}}
\AppErrors{app_fog_references_free_fog}{color=cTxt,mark=square*,mark options={fill=white}}
\AppPoints{app_fog_references_free_fog}{color=cTxt,mark=square*,mark options={fill=white}}
\end{groupplot}
\coordinate (appLegendAnchor) at (group c2r1.north);
\node[anchor=south,inner sep=0] at ([yshift=.65cm]appLegendAnchor) {\pgfplotslegendfromname{appFogReferences}};
\end{tikzpicture}
\caption{\textbf{Reference readers on clean and fog-derived inputs.} Under fog, all three readers still find occupied regions (b) but call most free regions occupied (c). Same 2,096 questions and targets, 149 scenes. Dots and bars show accuracy and 95\% scene-bootstrap intervals. The occupied and free groups contain 1,044 and 1,052 questions. The probe is fitted on clean training scenes.}
\label{fig:app_fog_references}
\end{figure*}
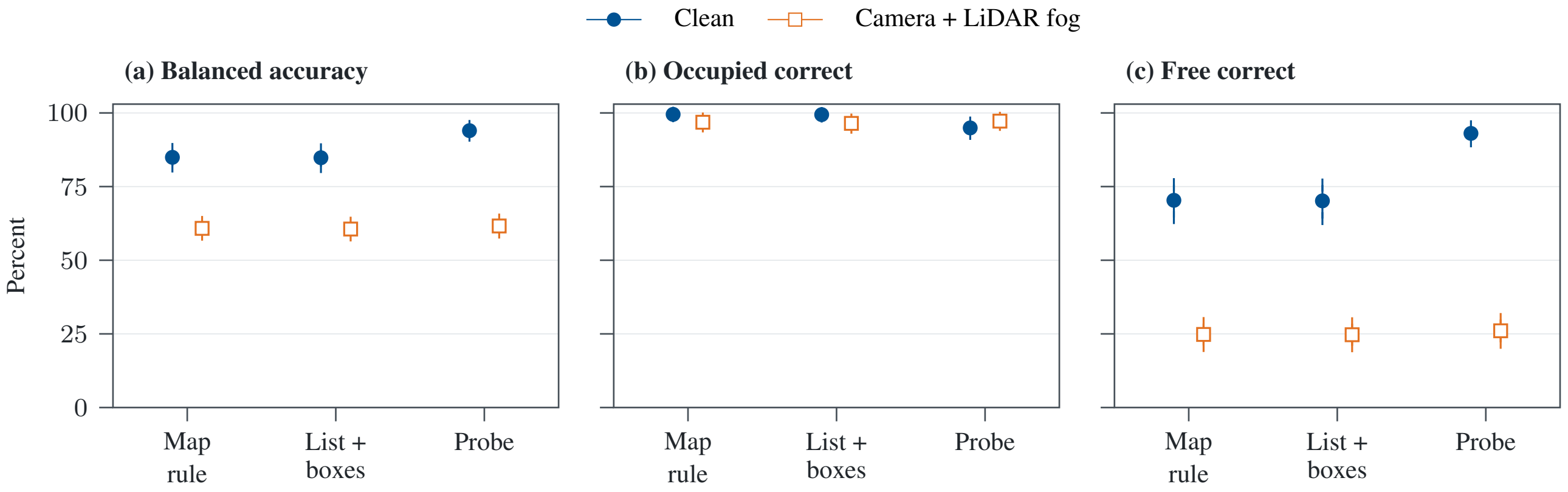\par

The readers fall as well (\cref{fig:app_fog_references}): the map rule from 84.9\% to 60.8\%, the list rule from 84.8\% to 60.6\% and the probe from 94.0\% to 61.6\%. The loss is one-sided. All three readers increasingly call labeled-free regions occupied. Their occupied recall remains 96.5--97.2\%, while their free-region specificity falls to 24.7--26.1\%. For the map rule, free specificity drops from 70.34\% to 24.81\% and occupied recall from 99.52\% to 96.84\%. The probe starts from 93.06\% free specificity, so the rule's errors on clean free regions do not explain the pattern.

A loss of this size is therefore present in the map before any model reads it. The cause lies in how the map is built. The map rule labels a region occupied if any overlapping cell has at least three obstacle-height returns. Fog alters the returns, and the ground is re-estimated from the fogged sweep before the grid is rebuilt. Both steps can change which returns enter that height band. We measured the resulting false-occupied pattern and did not separate the two contributions.

Two limits apply. The readers were built and fitted for clean sweeps, so their loss shows that this map construction breaks down in fog. A reader designed for fogged sweeps might still recover the answer, and we did not test one. The readers' loss also cannot be subtracted from a model's loss to obtain a share that the language model causes. The two losses are not additive.
\subsection{Natural Night and Rain}
\label{app:weather}
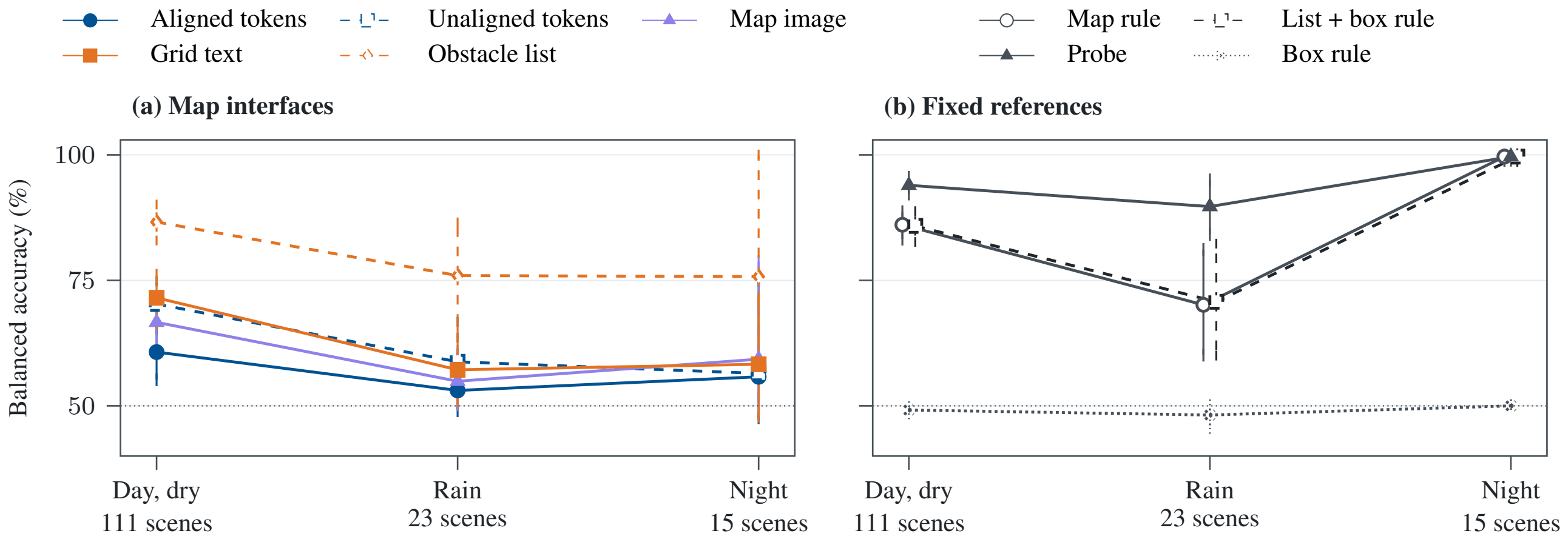
\begin{figure*}[t]
\centering
\begin{tikzpicture}
\begin{groupplot}[app axis,group style={group size=2 by 1,horizontal sep=.85cm,y descriptions at=edge left},width=7.35cm,height=3.45cm,ymin=40,ymax=103,ytick={50,75,100},xmin=-.12,xmax=2.12,xtick={0,1,2},xticklabels={{\shortstack{Day, dry\\111 scenes}},{\shortstack{Rain\\23 scenes}},{\shortstack{Night\\15 scenes}}}]
\nextgroupplot[title={(a) Map interfaces},legend to name=appWeatherMaps,legend columns=3,ylabel={Balanced accuracy (\%)}]
\AppErrors{app_weather_R}{color=cTok,mark=*,mark options={fill=cTok}}
\AppCurve{app_weather_R}{color=cTok,mark=*,mark options={fill=cTok}}
\AppErrors{app_weather_R_NA}{color=cTok,mark=square*,mark options={fill=white},dashed}
\AppCurve{app_weather_R_NA}{color=cTok,mark=square*,mark options={fill=white},dashed}
\AppErrors{app_weather_RI}{color=cImg,mark=triangle*,mark options={fill=cImg}}
\AppCurve{app_weather_RI}{color=cImg,mark=triangle*,mark options={fill=cImg}}
\AppErrors{app_weather_RG}{color=cTxt,mark=square*,mark options={fill=cTxt}}
\AppCurve{app_weather_RG}{color=cTxt,mark=square*,mark options={fill=cTxt}}
\AppErrors{app_weather_RL}{color=cTxt,mark=diamond*,mark options={fill=white},dashed}
\AppCurve{app_weather_RL}{color=cTxt,mark=diamond*,mark options={fill=white},dashed}
\addlegendimage{color=cTok,mark=*,mark options={fill=cTok}}
\addlegendentry{Aligned tokens}
\addlegendimage{color=cTok,mark=square*,mark options={fill=white},dashed}
\addlegendentry{Unaligned tokens}
\addlegendimage{color=cImg,mark=triangle*,mark options={fill=cImg}}
\addlegendentry{Map image}
\addlegendimage{color=cTxt,mark=square*,mark options={fill=cTxt}}
\addlegendentry{Grid text}
\addlegendimage{color=cTxt,mark=diamond*,mark options={fill=white},dashed}
\addlegendentry{Obstacle list}
\draw[cMuted,densely dotted] (axis cs:-.12,50)--(axis cs:2.12,50);
\nextgroupplot[title={(b) Fixed references},legend to name=appWeatherReferences,legend columns=2]
\AppErrors{app_weather_MAP}{color=cMuted,mark=*,mark options={fill=white},xshift=-2pt}
\AppCurve{app_weather_MAP}{color=cMuted,mark=*,mark options={fill=white},xshift=-2pt}
\AppErrors{app_weather_LIST}{color=cInk,mark=square*,mark options={fill=white},dashed,xshift=2pt}
\AppCurve{app_weather_LIST}{color=cInk,mark=square*,mark options={fill=white},dashed,xshift=2pt}
\AppErrors{app_weather_PROBE}{color=cMuted,mark=triangle*,mark options={fill=cMuted}}
\AppCurve{app_weather_PROBE}{color=cMuted,mark=triangle*,mark options={fill=cMuted}}
\AppErrors{app_weather_BOX}{color=cMuted,mark=x,densely dotted}
\AppCurve{app_weather_BOX}{color=cMuted,mark=x,densely dotted}
\addlegendimage{color=cMuted,mark=*,mark options={fill=white}}
\addlegendentry{Map rule}
\addlegendimage{color=cInk,mark=square*,mark options={fill=white},dashed}
\addlegendentry{List + box rule}
\addlegendimage{color=cMuted,mark=triangle*,mark options={fill=cMuted}}
\addlegendentry{Probe}
\addlegendimage{color=cMuted,mark=x,densely dotted}
\addlegendentry{Box rule}
\draw[cMuted,densely dotted] (axis cs:-.12,50)--(axis cs:2.12,50);
\end{groupplot}
\node[anchor=south,inner sep=0] at ([yshift=.65cm]group c1r1.north) {\pgfplotslegendfromname{appWeatherMaps}};
\node[anchor=south,inner sep=0] at ([yshift=.65cm]group c2r1.north) {\pgfplotslegendfromname{appWeatherReferences}};
\end{tikzpicture}
\caption{\textbf{Occupancy in day, rain and night scenes of nuScenes-val.} Clean cameras, exploratory observational subsets. (a) The five map forms. (b) Reference readers without a language model. At night the readers reach 99.7\% while the models stay near their rain level. In rain the map and list rules fall to 70--71\%. Points and bars show balanced accuracy and 95\% intervals. Model intervals resample scenes and three training seeds, while reader intervals resample scenes only. Scene counts are shown below the axes.}
\label{fig:app_weather}
\end{figure*}

NuScenes-val also contains naturally degraded scenes. Its scene descriptions mark 23 scenes as rain and 15 as night, with night taking precedence over rain. \Cref{fig:app_weather} compares them with the remaining 111 day/dry scenes, all with clean cameras. The subsets are observational and are no controlled corruptions, and the comparison is exploratory. Intervals use the same treatment of scenes and seeds as elsewhere.

The two conditions differ in the sensor they affect. Night degrades the cameras and leaves the LiDAR intact: the map rule, the list rule and the probe all score 99.7\% at night (\cref{fig:app_weather}b). Rain reaches the LiDAR as well. The map rule and the list rule fall from 86\% in day scenes to 70--71\% in rain, and the probe from 94\% to 90\%, a smaller version of what simulated fog does in \cref{app:fog}.

The models score lower in both subsets (\cref{fig:app_weather}a). Four of the five map forms fall from 61--72\% in day scenes to 53--59\% in rain and to 56--59\% at night, and the obstacle list falls from 87\% to 76\% in both. At night this happens although the readers show that the map still holds the answer. The dark camera images are not the reason. Removing cameras does not close the night gap: unaligned tokens, grid text, and list score 51\%, 61\%, and 69\% without cameras, compared with 99.7\% for the map rule.

The night subset supports no more than this description. It has 15 scenes, and twenty-one of its 10,000 bootstrap draws omit an occupancy class and are undefined, which shows how few questions of the rarer class it holds. Day/dry and rain have no such draws.

\par

\subsection{Projected LiDAR and a Zero-Shot VLM}
\label{app:projected}
\textbf{LiDAR projected into the camera views.}
The map forms all start from the shared cells. Another way to show LiDAR to a VLM is to draw the sweep into the camera views (\cref{app:inputs}), which needs no map and uses the image encoder that the model already has. We trained and evaluated this interface like the map forms, on the development and val sets with three seeds (\cref{tab:app_projected_lidar}). It does not help. On val it scores 55.3\% under dark/blurred cameras, which is level with detection tokens without any LiDAR input (difference 0.4 [$-3.0$, 3.9] points) and 9.3 and 13.8 points below the map image and grid text. On nuScenes-val, replacing the projected LiDAR with another scene's loses 0.40 [$-0.34$, 1.17] points. Such a small loss is no sign of robustness here. It means that the answers hardly depend on the projected LiDAR. The answer shares in the last row of the table point the same way. Under dark cameras, the three seeds answer occupied on 91.2\%, 60.1\% and 91.4\% of the val questions, and a model that mostly gives one answer has little accuracy to lose when its input changes. The interface supplies 864 visual tokens, compared with 210 for the map image, with different visibility and rendering. The result therefore concerns this rendering and this training budget. No matched pixel probe is available, so the interface has no probe-normalized score.

\begin{table*}[t]
\centering
\caption{\textbf{LiDAR projected into the camera views: occupancy results} (scene study, three seeds, paired 95\% scene-and-seed intervals). Top: balanced accuracy in percent. Middle: differences in accuracy points, where a loss is the accuracy before the change minus the accuracy after it. Bottom: share of questions answered ``occupied'', by seed. Development: 1,108 questions, val: 2,096. Detector miss: 987 and 2,357 questions, retaining the primary free set.}
\label{tab:app_projected_lidar}
\nonfiguretabstyle
\begin{tabular}{lrr}
\toprule
\nonfigureheader
\textbf{Condition or difference} & \textbf{Development} & \textbf{nuScenes-val}\\
\midrule
\nonfigureheader
\multicolumn{3}{l}{\textbf{Balanced accuracy (\%)}}\\
Clean cameras & $54.13\, [50.16, 59.23]$ & $56.47\, [53.70, 59.98]$\\
Dark/blurred cameras & $52.98\, [49.66, 57.63]$ & $55.32\, [52.72, 58.83]$\\
Cameras removed & $53.09\, [49.68, 57.47]$ & $55.91\, [53.17, 59.27]$\\
LiDAR from another scene, dark cameras & $52.35\, [49.18, 56.81]$ & $54.92\, [52.43, 58.32]$\\
Detector miss, dark cameras & $51.07\, [48.23, 54.04]$ & $53.69\, [51.94, 55.58]$\\
\midrule
\nonfigureheader
\multicolumn{3}{l}{\textbf{Paired differences (accuracy points)}}\\
Loss from another scene's LiDAR, dark cameras & $0.63\, [-0.25, 1.61]$ & $0.40\, [-0.34, 1.17]$\\
Loss from removing the cameras & $1.04\, [-0.64, 2.74]$ & $0.56\, [-0.66, 1.75]$\\
Projected LiDAR $-$ detection tokens, dark cameras & $0.72\, [-3.94, 4.97]$ & $0.37\, [-3.01, 3.88]$\\
Projected LiDAR $-$ map image, dark cameras & $-11.37\, [-16.81, -5.78]$ & $-9.33\, [-14.60, -3.74]$\\
Projected LiDAR $-$ grid text, dark cameras & $-19.06\, [-25.82, -11.74]$ & $-13.75\, [-19.92, -7.32]$\\
\midrule
\nonfigureheader
\multicolumn{3}{l}{\textbf{Share of ``occupied'' answers, dark cameras (\%)}}\\
Seeds 1 / 2 / 3 & 92.2 / 62.9 / 92.5 & 91.2 / 60.1 / 91.4\\
\bottomrule
\end{tabular}

\end{table*}\par

\phantomsection\textbf{A released VLM without task training.}\label{app:transfer}
Every result so far comes from Qwen3-VL after task training. As one check on a second model, we gave the same questions and map forms to the released InternVL3.5-2B checkpoint, with its native processor and without any training on \benchname. \Cref{tab:app_internvl} reports four forms, with greedy generation, a 48-token limit, and fs\_v1.1. The code package pins the revision.

\begin{table*}[t]
\centering
\caption{\textbf{InternVL3.5-2B without task training} (one released checkpoint, dark/blurred cameras, 2,096 questions, 149 scenes, scene-bootstrap 95\% intervals). Every form is at chance level. Donor following uses the 998 questions on which the map rule gives opposite answers on the original and on the donor map.}
\label{tab:app_internvl}
\nonfiguretabstyle
\setlength{\tabcolsep}{3pt}
\begin{tabular}{lrrrr}
\toprule
\nonfigureheader
\textbf{Input} & \textbf{Accuracy (\%)} & \textbf{Map-replacement loss (points)} & \textbf{Answer change rate (\%)} & \textbf{Donor following (\%)}\\
\midrule
Detections only & $47.88\, [46.48, 49.15]$ & \NA & \NA & \NA\\
Grid text & $50.00\, [49.74, 50.26]$ & $0.00\, [-0.26, 0.26]$ & $0.48\, [0.19, 0.81]$ & $50.06\, [49.62, 50.49]$\\
Obstacle list & $52.99\, [51.82, 54.15]$ & $2.57\, [1.36, 3.79]$ & $6.11\, [4.75, 7.48]$ & $50.69\, [49.76, 51.61]$\\
Map image & $49.94\, [49.20, 50.73]$ & $0.38\, [-0.28, 1.08]$ & $2.58\, [1.88, 3.33]$ & $51.87\, [50.87, 52.91]$\\
\bottomrule
\end{tabular}

\end{table*}\par

The model does not read the map forms. Every form scores 48--53\%, and all forms predominantly answer occupied. Grid text scores 50.0\% balanced accuracy, with occupied answers on 2,086 of 2,096 questions. Its ten changed answers after map replacement split equally between right-to-wrong and wrong-to-right. The list is the only form with a measurable response: it scores 53.0\%, loses 2.57 [1.36, 3.79] points under replacement, and changes 6.11\% of answers. The image scores 49.9\%.

Donor following is 50.1\% [49.6, 50.5] for grid text, 50.7\% [49.8, 51.6] for the list, and 51.9\% [50.9, 52.9] for the image, the level of a model that gives the same answer whatever the map shows. The rate is computed on a slightly different set than in the scene study (\cref{eq:donor_following}). Here it uses the 998 questions with opposite map-rule answers on the original and on the donor map. The scene-study analysis instead compares the donor's map-rule answer with the original task target. The rule uses the source map before list grouping and filtering.

What this check shows is limited. Task training is needed before these map forms can be compared, which is why the paper compares trained models. The check does not show what InternVL3.5 would do after such training, which we did not run. It is also no fully independent language model: its visual pathway differs from Qwen3-VL, while its Qwen3-1.7B decoder comes from the same language-model family. And it does not address how independently developed systems read their own inputs on their native tasks.
\section{Object Questions: Reporting and Selection}
\label{app:families}
\Cref{sec:exp_detector,sec:exp_object} report three findings about object distance and velocity. Learned detection tokens keep class, sector and motion direction, but lose numerical precision. When the object is supplied directly, learned embeddings report both distance and velocity. And when the model has to find the object first, selection limits the result. This appendix follows that order. It gives the results per question type for tokens and text (\cref{app:tokens_text}), the supplied-object study with its seeds and controls (\cref{app:thesis}) and the scene-selection extension (\cref{app:scene_selection}). Two diagnostics of selection errors follow: attention on the object tokens (\cref{app:attention_extraction}) and the location of wrongly named objects (\cref{app:boundaries}). We call the object that a question is about the \emph{target object}. The main paper also uses the word referent for it.
\subsection{Detections as Tokens or as Text}
\label{app:tokens_text}
\textbf{Results per question type.}
\Cref{fig:tokens}b compares detections as tokens and as text on nine metrics. \Cref{tab:app_tokens} lists all thirteen metrics of the seven question types (\cref{app:object_questions}) and adds two columns. The field rule copies the measured fields without a language model. Aligned tokens are detection tokens that first received reconstruction training. The three trained interfaces received the same 1,000 updates of task training (\cref{app:training}), and all columns are scored on the same 3,960 development questions with clean cameras.

Text follows the rule closely. Its mean over the seven types is 92.9\%, against 94.8\% for the field rule, and no row is more than 4.2 points below it. Tokens are within three points of text wherever the answer is a word: class, sector and motion direction. They fall behind where it is a number. Range is within 2\,m for 80.2\% of single objects and 85.8\% of addressed ones, where text reaches 100\%, and velocity is within 1\,m/s for 58\% against 88\% in both motion types. The three selection types lie in between, 4 to 10 points below text. Over the seven types the mean is 84.3\% for tokens, and the gap between the text and token representation is 8.6 [6.9, 10.4] points. Reconstruction training does not close it. Aligned tokens gain on range (88.7\% and 94.7\%) but lose 10 to 16 points on the three selection types, and their mean is 77.1\%.

\begin{table}[h]
\centering
\caption{\textbf{Object questions with detections as tokens or as text} (accuracy in \%, scene study, development, clean cameras, 3,960 questions, three-seed means).
Rows: the seven question types of \cref{app:object_questions} with each scored metric.
Range counts within 2\,m and velocity within 1\,m/s. A selection is correct with the right label and a range within 2\,m.
Motion rows use the 300 radar-supported objects.
Field rule: copies the measured fields, no language model.
Aligned tokens: with reconstruction training.
Tokens match text on words and fall behind on numbers.}
\label{tab:app_tokens}
\nonfiguretabstyle
\setlength{\tabcolsep}{1.7pt}
\begin{tabular}{lrrrr}
\toprule
\nonfigureheader
\textbf{Question type: metric} & \textbf{Field rule} & \textbf{Text} & \textbf{Tokens} & \textbf{Aligned tokens}\\
\midrule
Read: range & 100.0 & 100.0 & 80.2 & 88.7\\
Read: class & 100.0 & 100.0 & 100.0 & 100.0\\
Read: sector & 100.0 & 99.3 & 97.5 & 94.7\\
Address: range & 100.0 & 100.0 & 85.8 & 94.7\\
Address: class & 100.0 & 100.0 & 100.0 & 99.8\\
Address: sector & 100.0 & 98.7 & 97.8 & 94.5\\
Select nearest & 100.0 & 95.8 & 89.2 & 73.7\\
Select nearest of class & 100.0 & 96.4 & 86.5 & 72.6\\
Motion, single: direction & 86.7 & 85.8 & 88.1 & 80.4\\
Motion, single: velocity & 89.3 & 87.8 & 58.1 & 52.3\\
Motion, addressed: direction & 86.7 & 85.8 & 88.4 & 80.4\\
Motion, addressed: velocity & 89.3 & 88.0 & 58.2 & 50.1\\
Select nearest approaching & 87.8 & 85.2 & 81.1 & 71.2\\
\midrule
Mean of the seven types & 94.8 & 92.9 & 84.3 & 77.1\\
\bottomrule
\end{tabular}

\end{table}\par

\textbf{Two cases.}
\Cref{fig:radar} shows what the velocity rows mean for single answers. In both cases the three radar returns on the car agree with the reference ($-7.7$ against $-7.3$\,m/s, and $+14.0$ against $+14.0$\,m/s), and text reports the velocity within tolerance ($-7.5$ and $+14.0$\,m/s). Tokens report $-6.0$ and $+10.2$\,m/s: the right sign, with a magnitude that is 1.3 and 3.8\,m/s off. This is the pattern behind the table, where tokens match text on motion direction and are 30 points behind on velocity. The two cases were chosen to show it.

\begin{figure*}[t]
\centering
\input{fig/tikz/fig_radar}
\caption{\textbf{Radial-velocity answers from tokens and text.}
Paired camera and bird's-eye views of two asked objects (green boxes).
LiDAR color gives distance, rings show returns from all five radars, and arrows show compensated radar motion.
In both cases tokens report the right sign and miss the magnitude.
Scene study, detections as tokens or as text, development, seed 1, clean cameras, 1\,m/s tolerance.}
\label{fig:radar}
\end{figure*}\par

\textbf{When a map is added.}
Every map run replays object questions during task training (\cref{app:training}), so adding a map should leave object-question accuracy where detection tokens alone have it. \Cref{tab:app_families} confirms this for each question type. The five map columns stay within 1.2 points of the detection-token column on every row, and their means (83.9--84.3\%) are the Object QA column of \cref{tab:main}.

\begin{table*}[t]
\centering
\caption{\textbf{Object questions when a map is added} (accuracy in \%, scene study, development, clean cameras, three-seed means). Each cell averages the metrics of one question type in \cref{tab:app_tokens}. The five map columns stay within 1.2 points of detections as tokens. Last row: the Object QA column of \cref{tab:main}.}
\label{tab:app_families}
\nonfiguretabstyle
\begin{tabular}{lrrrrrrrrr}
\toprule
\nonfigureheader
 &  & \multicolumn{3}{c}{\textbf{No map: detections as}} & \multicolumn{5}{c}{\textbf{Map as}}\\
\cmidrule(lr){3-5}\cmidrule(lr){6-10}
\nonfigureheader
\textbf{Question type} & \textbf{Field rule} & \textbf{tokens} & \textbf{text} & \textbf{aligned tok.} & \textbf{aligned tok.} & \textbf{unaligned tok.} & \textbf{image} & \textbf{grid text} & \textbf{list}\\
\midrule
Read & 100.0 & 92.6 & 99.8 & 94.4 & 91.6 & 91.9 & 91.9 & 92.4 & 92.2\\
Address & 100.0 & 94.6 & 99.6 & 96.3 & 93.4 & 93.5 & 94.5 & 93.9 & 94.2\\
Select nearest & 100.0 & 89.2 & 95.8 & 73.7 & 89.1 & 89.1 & 89.2 & 89.1 & 88.5\\
Select nearest of class & 100.0 & 86.5 & 96.4 & 72.6 & 86.1 & 87.1 & 86.6 & 86.5 & 86.8\\
Motion, single & 88.0 & 73.1 & 86.8 & 66.4 & 74.1 & 72.9 & 73.1 & 73.2 & 73.6\\
Motion, addressed & 88.0 & 73.3 & 86.9 & 65.3 & 73.5 & 73.1 & 73.4 & 73.4 & 73.4\\
Select nearest approaching & 87.8 & 81.1 & 85.2 & 71.2 & 81.1 & 80.1 & 81.2 & 81.3 & 81.3\\
\midrule
Mean of the seven types & 94.8 & 84.3 & 92.9 & 77.1 & 84.1 & 83.9 & 84.3 & 84.3 & 84.3\\
\bottomrule
\end{tabular}

\end{table*}\par

\subsection{Supplied-Object Study: Seeds and Controls}
\label{app:thesis}
The supplied-object study hands the model one object and asks for its distance and its radial motion (\cref{app:object_questions}). Its four models differ only in the object record: LiDAR only, radar only, joint, and joint with LiDAR dropout (\cref{app:supplied_encoding}). \Cref{tab:object} gives their three-seed means. This subsection adds what those means rest on: how each seed fares against the registered rules, a repetition with the smaller model, the interventions that show which sensor an answer comes from, and the diagnostic behind the choice of inputs.

\textbf{Three seeds and the registered rules.}
Seed 1 is the registered run. Seeds 2 and 3 repeat it, to see whether the result depends on the seed. \Cref{tab:app_object_replication} gives the three-seed means of \cref{tab:object} with their intervals, the velocity accuracy of the two joint models with the LiDAR part zeroed, and three paired differences. Each point averages the three per-seed scores. The intervals resample scenes, paired across the models, and then each model's seeds independently. All 5,000 draws are valid. We applied the registered decision rules to each seed and not to these pooled estimates.

\begin{table*}[t]
\centering
\caption{\textbf{Supplied-object study, three seeds} (Qwen3-VL 8B, 100 nuScenes-val scenes, fractions as in \cref{tab:object}). Seed means with 95\% intervals that resample scenes and then each model's seeds. Top: the four models. Middle: velocity accuracy with the LiDAR part zeroed. Bottom: paired differences in the accuracy metric of their column.}
\label{tab:app_object_replication}
\nonfiguretabstyle
\begin{tabular}{lrrr}
\toprule
\nonfigureheader
\textbf{Model or difference} & \textbf{Far within 2\,m} & \textbf{Motion balanced accuracy} & \textbf{Motion within 1\,m/s}\\
\midrule
LiDAR only & 0.805 [0.781, 0.829] & 0.479 [0.456, 0.503] & 0.530 [0.503, 0.559]\\
Radar only & 0.076 [0.064, 0.089] & 0.861 [0.839, 0.881] & 0.905 [0.890, 0.920]\\
LiDAR + radar & 0.809 [0.786, 0.833] & 0.836 [0.812, 0.858] & 0.866 [0.844, 0.885]\\
Joint, LiDAR dropout & 0.807 [0.782, 0.830] & 0.824 [0.802, 0.846] & 0.854 [0.837, 0.871]\\
\midrule
\nonfigureheader
\multicolumn{4}{l}{\textbf{LiDAR zeroed}}\\
Joint & \NA & \NA & 0.329 [0.258, 0.399]\\
Joint, LiDAR dropout & \NA & \NA & 0.893 [0.877, 0.909]\\
\midrule
\nonfigureheader
\multicolumn{4}{l}{\textbf{Paired differences}}\\
Joint $-$ LiDAR-only & \NA & 0.357 [0.331, 0.382] & \NA\\
Joint $-$ radar-only & 0.734 [0.709, 0.759] & \NA & \NA\\
Dropout $-$ joint, LiDAR zeroed & \NA & \NA & 0.564 [0.493, 0.635]\\
\bottomrule
\end{tabular}

\end{table*}\par

Every seed meets the registered requirements in four respects: LiDAR alone reports distance, radar alone reports motion, the joint model retains both, and LiDAR dropout provides a fallback when LiDAR is missing. One margin is narrow. Retention of motion requires the interval of joint minus radar-only balanced accuracy to stay above $-5$ points, and seed 3's interval is $[-4.7,-2.1]$. A stricter qualifier, channel separation, is not met. It requires both donor cross-effect intervals to lie within $\pm5$ points, which means that replacing one sensor's part must leave the other sensor's quantity almost unchanged. Each seed's distance interval extends above 5 points (\cref{tab:app_object_cross}). The cross-effects were outside the pooling plan and are therefore listed per seed. Motion uses 2,231 objects, and distance uses the 1,482 far objects with a radar donor.

\begin{table}[t]
\centering
\caption{\textbf{Effect of replacing the other sensor, by seed} (joint model, fractions, 95\% scene-bootstrap intervals). Motion loss: loss in motion balanced accuracy with a donor's LiDAR part. Distance loss: loss in far-distance accuracy with a donor's radar part. Positive values are accuracy losses. The registered margin is 0.05. The 2B row is descriptive.}
\label{tab:app_object_cross}
\nonfiguretabstyle
\setlength{\tabcolsep}{3.5pt}
\begin{tabular}{lrr}
\toprule
\nonfigureheader
\textbf{Study / seed} & \textbf{Motion loss} & \textbf{Distance loss}\\
\midrule
8B, seed 1 & 0.038 [0.024, 0.051] & 0.038 [0.020, 0.057]\\
8B, seed 2 & 0.030 [0.018, 0.043] & 0.040 [0.022, 0.059]\\
8B, seed 3 & 0.032 [0.021, 0.043] & 0.040 [0.023, 0.057]\\
\midrule
2B, seed 1 & 0.057 [0.042, 0.071] & 0.038 [0.021, 0.055]\\
\bottomrule
\end{tabular}

\end{table}\par

\textbf{The same recipe with the 2B model.}
The scene study uses Qwen3-VL 2B, and its detection tokens lose numerical precision (\cref{app:tokens_text}). To see whether supplied-object reporting needs the larger model, we repeated the recipe once with Qwen3-VL 2B, on the same questions and with the same scorer (\cref{tab:app_object_taskb}). With one seed, the intervals below resample scenes only. The table does not print them. The smaller model also reports both quantities. LiDAR-only distance is within 2\,m for 78.8\% [76.2, 81.4] of the far objects, and radar-only motion reaches a balanced accuracy of 84.9\% [82.7, 87.0]. Joint minus radar-only motion is $-4.4$ [$-5.6$, $-3.3$] points. Its lower end is below the registered $-5$-point bound, so the retention requirement is missed, and the interval does not establish a loss beyond that margin either. Supplied-object reporting thus works with the 2B model. The run does not isolate why the detection tokens of the scene study lose precision, because the two studies differ in more than the model: one object against up to 64, another detector, no cameras, and a much longer training run.

\begin{table}[t]
\centering
\caption{\textbf{Supplied-object study repeated with Qwen3-VL 2B} (one seed, fractions, same evaluation populations as \cref{tab:object}, reported descriptively). Err.: median distance error. Swap: share of velocity answers that follow donor velocities.}
\label{tab:app_object_taskb}
\nonfiguretabstyle
\setlength{\tabcolsep}{3pt}
\begin{tabular}{lrrrrr}
\toprule
\nonfigureheader
 & \multicolumn{2}{c}{\textbf{Far distance}} & \multicolumn{3}{c}{\textbf{Radial motion}}\\
\cmidrule(lr){2-3}\cmidrule(lr){4-6}
\nonfigureheader
\textbf{Object embeddings} & \textbf{$\leq$2\,m} & \textbf{Err.} & \textbf{Bal.\,acc.} & \textbf{$\leq$1\,m/s} & \textbf{Swap}\\
\midrule
LiDAR only & 0.788 & 0.80\,m & 0.442 & 0.524 & \NA\\
Radar only & 0.060 & 11.0\,m & 0.849 & 0.879 & 0.840\\
LiDAR + radar & 0.787 & 0.80\,m & 0.805 & 0.828 & 0.825\\
Joint, LiDAR dropout & 0.792 & 0.80\,m & 0.782 & 0.779 & \NA\\
\bottomrule
\end{tabular}

\end{table}\par

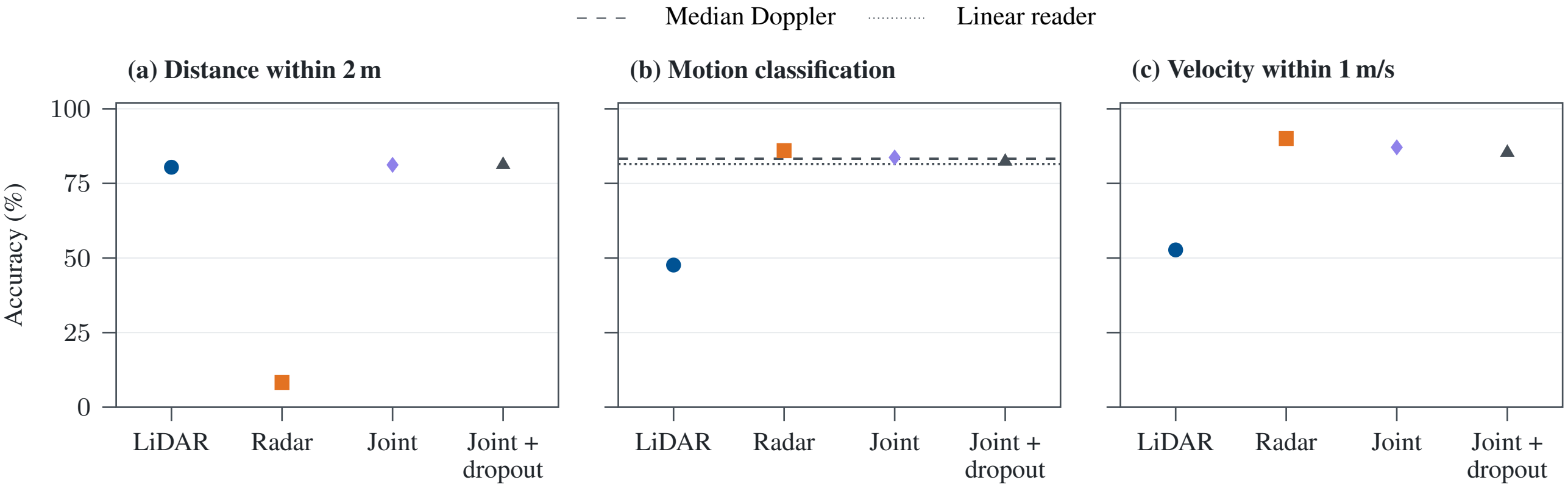
\begin{figure*}[t]
\centering
\begin{tikzpicture}
\begin{groupplot}[app axis,group style={group size=3 by 1,horizontal sep=.65cm,y descriptions at=edge left},width=4.80cm,height=3.30cm,xmin=-.5,xmax=3.5,ymin=0,ymax=102,ytick={0,25,50,75,100},xtick={0,1,2,3},xticklabels={LiDAR,Radar,Joint,{\shortstack{Joint +\\dropout}}}]
\nextgroupplot[title={(a) Distance within 2\,m},ylabel={Accuracy (\%)}]
\AppPoints{app_object_seed1_distance_M_L}{color=cTok,mark=*,mark options={fill=cTok}}
\AppPoints{app_object_seed1_distance_M_R}{color=cTxt,mark=square*,mark options={fill=cTxt}}
\AppPoints{app_object_seed1_distance_M_LR}{color=cImg,mark=diamond*,mark options={fill=cImg}}
\AppPoints{app_object_seed1_distance_M_LR_dL}{color=cMuted,mark=triangle*,mark options={fill=cMuted}}
\nextgroupplot[title={(b) Motion classification},legend to name=appObjectReferences,legend columns=2]
\addplot[forget plot,color=cMuted,dashed,line width=.7pt] table[x=x,y=y]{fig/data/app_object_seed1_reference_B_dop.dat};
\addlegendimage{color=cMuted,dashed}
\addlegendentry{Median Doppler}
\addplot[forget plot,color=cMuted,densely dotted,line width=.7pt] table[x=x,y=y]{fig/data/app_object_seed1_reference_R_sum.dat};
\addlegendimage{color=cMuted,densely dotted}
\addlegendentry{Linear reader}
\AppPoints{app_object_seed1_motion_M_L}{color=cTok,mark=*,mark options={fill=cTok}}
\AppPoints{app_object_seed1_motion_M_R}{color=cTxt,mark=square*,mark options={fill=cTxt}}
\AppPoints{app_object_seed1_motion_M_LR}{color=cImg,mark=diamond*,mark options={fill=cImg}}
\AppPoints{app_object_seed1_motion_M_LR_dL}{color=cMuted,mark=triangle*,mark options={fill=cMuted}}
\nextgroupplot[title={(c) Velocity within 1\,m/s}]
\AppPoints{app_object_seed1_velocity_M_L}{color=cTok,mark=*,mark options={fill=cTok}}
\AppPoints{app_object_seed1_velocity_M_R}{color=cTxt,mark=square*,mark options={fill=cTxt}}
\AppPoints{app_object_seed1_velocity_M_LR}{color=cImg,mark=diamond*,mark options={fill=cImg}}
\AppPoints{app_object_seed1_velocity_M_LR_dL}{color=cMuted,mark=triangle*,mark options={fill=cMuted}}
\end{groupplot}
\coordinate (appLegendAnchor) at (group c2r1.north);
\node[anchor=south,inner sep=0] at ([yshift=.65cm]appLegendAnchor) {\pgfplotslegendfromname{appObjectReferences}};
\end{tikzpicture}
\caption{\textbf{Supplied-object study, registered seed 1} (Qwen3-VL 8B). Populations follow \cref{tab:object}. (a) Far distances within 2\,m. (b) Motion balanced accuracy, with lines for the two matched motion references. (c) Velocities within 1\,m/s. LiDAR alone reports distance, radar alone reports motion, and the two joint models report both.}
\label{fig:app_object_seed1}
\end{figure*}

\textbf{Single-sensor models, registered seed 1.}
The registered run includes interventions on the object record that the three-seed means leave out. \Cref{fig:app_object_seed1} first shows the seed-1 accuracies of the four models, with two references for motion. The interventions on the single-sensor models, which the figure does not show, confirm that each reads its own sensor. The LiDAR-only model reports 80.4\% of far distances within 2\,m, and this falls by 64.8 [62.1, 67.5] points when its LiDAR part is zeroed. The radar-only model reaches a motion balanced accuracy of 86.0\% [83.9, 88.0], which exceeds the median-Doppler rule by 2.7 [1.6, 3.8] points. Zeroing only the velocity values costs it 52.7 points, and 86.2\% of its answers follow donor velocities.

\par

\begin{figure}[t]
\centering
\begin{tikzpicture}
\begin{groupplot}[group style={group size=2 by 1,horizontal sep=.55cm,y descriptions at=edge left},
scale only axis,width=2.4cm,height=1.3cm,ymin=.5,ymax=2.5,y dir=reverse,
axis x line*=bottom,axis y line*=left,axis line style={cMuted,line width=.4pt},y axis line style={draw=none},
xmajorgrids,grid style={cGrid!75,line width=.3pt},tick style={cMuted,line width=.4pt},
ticklabel style={font=\scriptsize,text=cInk},ytick style={draw=none},
ytick={1,2},yticklabels={Distance,Motion},yticklabel style={font=\scriptsize,text=cInk},
title style={font=\scriptsize,text=cInk},xlabel style={font=\scriptsize,text=cInk},clip=false]
\nextgroupplot[xmin=0,xmax=100,xtick={0,50,100},title={Own-sensor donor},xlabel={Following (\%)}]
\node[circle,draw=cTok,fill=cTok,line width=.65pt,inner sep=0,minimum size=4.2pt] at (axis cs:99.1029023747,1.000) {};
\node[anchor=east,font=\scriptsize,text=cInk,inner sep=0] at (axis cs:94.102902,1) {99.1};
\node[circle,draw=cTok,fill=cTok,line width=.65pt,inner sep=0,minimum size=4.2pt] at (axis cs:87.1586008625,2.000) {};
\node[anchor=east,font=\scriptsize,text=cInk,inner sep=0] at (axis cs:82.158601,2) {87.2};
\nextgroupplot[xmin=0,xmax=6,xtick={0,3,6},title={Other-sensor donor},xlabel={Loss (points)}]
\draw[cInk,line width=.55pt] (axis cs:2,1.000) -- (axis cs:5.7,1.000);
\draw[cInk,line width=.55pt] ($(axis cs:2,1.000)+(0pt,-1.4pt)$) -- ($(axis cs:2,1.000)+(0pt,1.4pt)$);
\draw[cInk,line width=.55pt] ($(axis cs:5.7,1.000)+(0pt,-1.4pt)$) -- ($(axis cs:5.7,1.000)+(0pt,1.4pt)$);
\node[circle,draw=cInk,fill=cInk,line width=.65pt,inner sep=0,minimum size=4.2pt] at (axis cs:3.84615384615,1.000) {};
\draw[cInk,line width=.55pt] (axis cs:2.4,2.000) -- (axis cs:5.1,2.000);
\draw[cInk,line width=.55pt] ($(axis cs:2.4,2.000)+(0pt,-1.4pt)$) -- ($(axis cs:2.4,2.000)+(0pt,1.4pt)$);
\draw[cInk,line width=.55pt] ($(axis cs:5.1,2.000)+(0pt,-1.4pt)$) -- ($(axis cs:5.1,2.000)+(0pt,1.4pt)$);
\node[circle,draw=cInk,fill=cInk,line width=.65pt,inner sep=0,minimum size=4.2pt] at (axis cs:3.76467945165,2.000) {};
\end{groupplot}
\node[anchor=south west,font=\scriptsize\bfseries,inner sep=0] at ($(group c1r1.north west)+(-1.35,.65)$) {(a) Donor controls, seed 1};
\begin{axis}[at={($(group c1r1.south west)+(0,-2.9cm)$)},anchor=south west,
scale only axis,width=5.35cm,height=1.35cm,xmin=0,xmax=100,ymin=.45,ymax=2.55,y dir=reverse,
axis x line*=bottom,axis y line*=left,axis line style={cMuted,line width=.4pt},y axis line style={draw=none},
xtick={0,25,50,75,100},ytick={1,2},yticklabels={Joint,{LiDAR dropout}},
yticklabel style={font=\scriptsize,text=cInk},ytick style={draw=none},
xmajorgrids,grid style={cGrid!75,line width=.3pt},tick style={cMuted,line width=.4pt},
ticklabel style={font=\scriptsize,text=cInk},xlabel={Velocity within 1\,m/s (\%)},
xlabel style={font=\scriptsize,text=cInk},clip=false,
title={(b) LiDAR dropout, three seeds},title style={font=\scriptsize\bfseries,at={(0,1)},anchor=south west,yshift=3pt}]
\draw[cRef,densely dashed,line width=.6pt] (axis cs:90.5423576871,.45) -- (axis cs:90.5423576871,2.55);
\draw[cTok,line width=.55pt] (axis cs:84.3660321581,0.830) -- (axis cs:88.520988266,0.830);
\draw[cTok,line width=.55pt] ($(axis cs:84.3660321581,0.830)+(0pt,-1.4pt)$) -- ($(axis cs:84.3660321581,0.830)+(0pt,1.4pt)$);
\draw[cTok,line width=.55pt] ($(axis cs:88.520988266,0.830)+(0pt,-1.4pt)$) -- ($(axis cs:88.520988266,0.830)+(0pt,1.4pt)$);
\node[circle,draw=cTok,fill=cTok,line width=.65pt,inner sep=0,minimum size=4.2pt] at (axis cs:86.5680561781,0.830) {};
\draw[cInk,line width=.55pt] (axis cs:25.8372384424,1.170) -- (axis cs:39.8953417274,1.170);
\draw[cInk,line width=.55pt] ($(axis cs:25.8372384424,1.170)+(0pt,-1.4pt)$) -- ($(axis cs:25.8372384424,1.170)+(0pt,1.4pt)$);
\draw[cInk,line width=.55pt] ($(axis cs:39.8953417274,1.170)+(0pt,-1.4pt)$) -- ($(axis cs:39.8953417274,1.170)+(0pt,1.4pt)$);
\node[rectangle,draw=cInk,fill=white,line width=.65pt,inner sep=0,minimum size=4.2pt] at (axis cs:32.9448677723,1.170) {};
\draw[cTok,line width=.55pt] (axis cs:83.7268921399,1.830) -- (axis cs:87.1065173809,1.830);
\draw[cTok,line width=.55pt] ($(axis cs:83.7268921399,1.830)+(0pt,-1.4pt)$) -- ($(axis cs:83.7268921399,1.830)+(0pt,1.4pt)$);
\draw[cTok,line width=.55pt] ($(axis cs:87.1065173809,1.830)+(0pt,-1.4pt)$) -- ($(axis cs:87.1065173809,1.830)+(0pt,1.4pt)$);
\node[circle,draw=cTok,fill=cTok,line width=.65pt,inner sep=0,minimum size=4.2pt] at (axis cs:85.4176004781,1.830) {};
\draw[cInk,line width=.55pt] (axis cs:87.7168080277,2.170) -- (axis cs:90.8885328127,2.170);
\draw[cInk,line width=.55pt] ($(axis cs:87.7168080277,2.170)+(0pt,-1.4pt)$) -- ($(axis cs:87.7168080277,2.170)+(0pt,1.4pt)$);
\draw[cInk,line width=.55pt] ($(axis cs:90.8885328127,2.170)+(0pt,-1.4pt)$) -- ($(axis cs:90.8885328127,2.170)+(0pt,1.4pt)$);
\node[rectangle,draw=cInk,fill=white,line width=.65pt,inner sep=0,minimum size=4.2pt] at (axis cs:89.3022560885,2.170) {};
\end{axis}
\begin{scope}[shift={($(current bounding box.south west)+(.15,-.35)$)},font=\scriptsize]
\node[circle,draw=cTok,fill=cTok,inner sep=0,minimum size=4.2pt] at (0,0) {};
\node[anchor=west,inner sep=0] at (.13,0) {Both sensors};
\node[rectangle,draw=cInk,fill=white,inner sep=0,minimum size=4.2pt] at (2.3,0) {};
\node[anchor=west,inner sep=0] at (2.43,0) {LiDAR zeroed};
\draw[cRef,densely dashed,line width=.6pt] (4.9,0) -- (5.25,0);
\node[anchor=west,inner sep=0] at (5.35,0) {Radar only};
\end{scope}
\end{tikzpicture}
\caption{\textbf{Joint model: donor controls and LiDAR dropout} (Qwen3-VL 8B, nuScenes-val, 100 scenes).
(a) Registered seed-1 donor controls. Own sensor: LiDAR for distance, radar for motion. Left: share of answers that follow the donor. Right: accuracy points lost when the other sensor's part comes from a donor.
(b) Velocity accuracy with both sensors and with the LiDAR part zeroed, three seeds. Bars: 95\% intervals. Dashed: radar-only.}
\label{fig:sensors}
\end{figure}
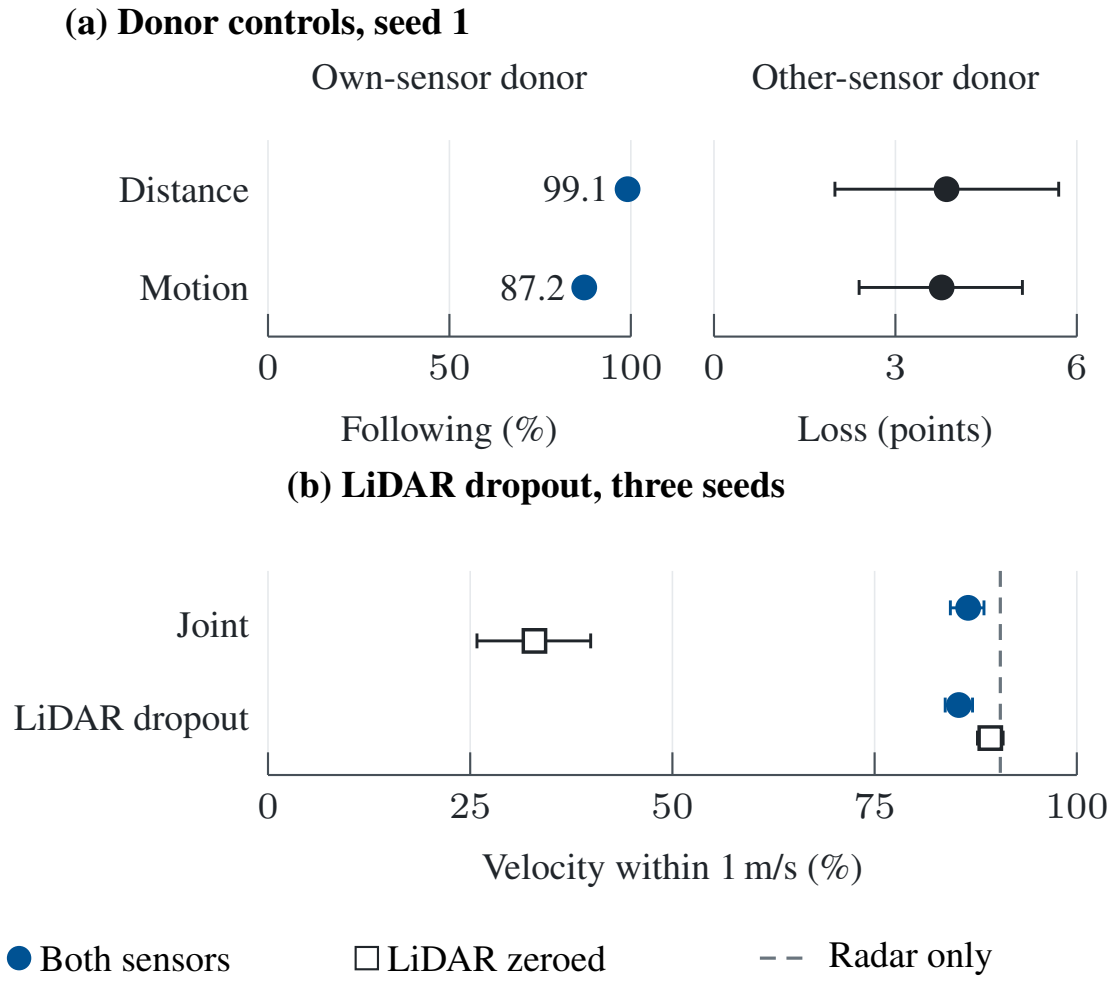

\textbf{Joint model: which sensor an answer follows.}
In the joint model, each quantity should follow its own sensor and stay unaffected by the other. \Cref{fig:sensors}a tests this in seed 1 by replacing one part of the record with a donor object's. An answer follows the donor if it is closer to the donor value than to the original value. Distance follows a donor's LiDAR part in 99.1\% of cases, and velocity follows donor velocities in 87.2\%. The other sensor has a small effect that is not zero: replacing the LiDAR part also costs 3.8 [2.4, 5.1] points of motion accuracy. In the figure, the own-sensor panel reports donor following, and the other-sensor panel reports accuracy loss.

\textbf{Joint model: missing LiDAR.}
A joint model can also fail when a sensor is absent. With the LiDAR part zeroed, the joint model overstates the speed of moving objects about twofold and calls 58\% of the near-zero objects moving, although its radar part is unchanged. Training with the LiDAR part zeroed on 30\% of the motion questions repairs this. It raises velocity accuracy within 1\,m/s without LiDAR from 32.9\% to 89.3\% (three seeds, \cref{fig:sensors}b and \cref{tab:app_object_replication}). The cost with both sensors present is small: 1.3 [0.5, 2.3] points of motion balanced accuracy in seed 1 and 1.2 over three seeds. The repair applies to the missing-input pattern that was trained. Sparse radar remains a limit. For the radar-only model, objects with one return score 20.4 [15.4, 25.3] points below objects with at least eight returns, and the median-Doppler rule also deteriorates with sparse support.

\par

\textbf{Why the object record has no box geometry.}
The LiDAR part of the record holds point features and no box geometry (\cref{app:supplied_encoding}). An earlier LiDAR-only diagnostic shows what this choice changes (\cref{tab:app_objinputs}, the 84 scenes set aside for it, 1,615 far objects, one seed). With the box geometry as the only input, 99.7\% of far distances are within 2\,m, since the range follows from the box center. Point features alone reach 79.6\%, and the combination 95.1\%. Only the feature input makes distance a test of reading the LiDAR measurements. The model does not merely pass on what a linear readout finds: its generated answers exceed a ridge reader on the unprojected features by 17.0 [14.1, 20.0] points. And the answers depend on the features: with the features zeroed, the model gives one constant answer of 14.8\,m. The diagnostic comes from an earlier setup. It explains the choice of inputs and is no control of the final joint model.

\begin{table}[h]
\centering
\caption{\textbf{Far distance with point features, box geometry or both as the object input} (supplied-object study, LiDAR only, earlier diagnostic on 84 scenes, 1,615 far objects, one seed, fractions). $\leq$2\,m: answers within 2\,m. Error: median distance error. Zero drop and Donor drop: loss in that share when the input is zeroed or replaced by a donor object's. Last row: ridge regression on the unprojected features, no language model.}
\label{tab:app_objinputs}
\nonfiguretabstyle
\setlength{\tabcolsep}{3pt}
\begin{tabular}{lrrrrr}
\toprule
\nonfigureheader
\textbf{Object input} & \textbf{$\leq$2\,m} & \textbf{Error} & \textbf{Slope} & \textbf{Zero drop} & \textbf{Donor drop}\\
\midrule
Features & 0.796 & 0.80\,m & 0.947 & 0.715 & 0.793\\
Geometry & 0.997 & 0.20\,m & 0.997 & 0.833 & 0.997\\
Features + geometry & 0.951 & 0.50\,m & 0.986 & 0.886 & 0.950\\
Ridge on features & 0.625 & 1.52\,m & 0.901 & \NA & \NA\\
\bottomrule
\end{tabular}
\end{table}\par

\subsection{Scene Selection: Finding the Object First}
\label{app:scene_selection}
The supplied-object study answers for an object that is handed to it. In a scene, the model first has to find the object that the question is about. An exploratory extension adds this step. A selection stage picks one detection among the candidates of the scene, and the record of the chosen object goes to the supplied-object interface, which reports distance and velocity. We call the two stages together the \emph{chain}. \Cref{app:object_questions} defines the questions Q1--Q4 and the complete answer. The extension reuses all 150 val scenes, including the scenes used for setting thresholds and evaluation scenes that we had already inspected. This is why it is exploratory.

\Cref{tab:app_scene} lists the systems in the order of \cref{fig:selection}, over 150 val scenes, nine phrasings and two seeds. The first three rows are the chain with three ways of deciding which candidates approach: without radar, with a rule on the median Doppler, and with a learned motion head on the radar returns. The fourth row supplies the correct candidate, so it measures reporting without selection. The last row uses no VLM, only detector outputs and rules.

\begin{table}[h]
\centering
\caption{\textbf{Scene-selection extension: complete answers and object selection} (\%, Qwen3-VL 8B, 150 nuScenes-val scenes, exploratory, nine phrasings, two seeds).
Rows as in \cref{fig:selection}. Q1: nearest of a class. Q2: nearest approaching. Q3: approaching beyond 30\,m. Mean: Q1--Q3. Select: share of questions with the correct object selected.}
\label{tab:app_scene}
\nonfiguretabstyle
\setlength{\tabcolsep}{2.8pt}
\begin{tabular}{lrrrrr}
\toprule
\nonfigureheader
\textbf{System} & \textbf{Q1} & \textbf{Q2} & \textbf{Q3} & \textbf{Mean} & \textbf{Select}\\
\midrule
Chain, no radar in selection & 70.5 & 51.4 & 51.9 & 57.9 & 70.4\\
Chain, + median-Doppler rule & 70.5 & 57.1 & 60.8 & 62.8 & 76.3\\
Chain, + learned motion head & 70.5 & 72.1 & 64.9 & 69.2 & 84.5\\
Target supplied (oracle) & 80.2 & 83.5 & 72.2 & 78.7 & 100.0\\
\midrule
Detector outputs + rules & 82.4 & 82.2 & 75.3 & 80.0 & 83.4\\
\bottomrule
\end{tabular}
\end{table}\par

Radar matters for selection. Q1 asks for the nearest object of a class and needs no motion, and all three chains score 70.5\% on it. On the two questions about approaching objects, the learned motion head adds 20.7 [17.8, 23.7] points over the chain without radar on Q2 (72.1\% against 51.4\%) and 13.0 [11.0, 15.0] points on Q3 (64.9\% against 51.9\%). With it, the chain selects the correct object in 84.5\% of cases and gives a complete answer in 69.2\% [67.0, 71.2], averaged over Q1--Q3. Selection remains the larger loss: with the correct candidate supplied, 78.7\% of the answers are complete. The detector-and-rules reference reaches 80.0\%, although it selects the correct object slightly less often than the chain (83.4\%). As the main paper notes, part of its advantage comes from answering quantities that the chain declines to answer for lack of direct evidence.

\textbf{Where complete answers are lost.}
Coverage is the largest loss. It costs 17--22\% of answers, when the target is undetected, absent from the candidate bank, or unsupported by radar on motion questions. Wrong-object choices cost 5--10\%, unsupported quantities 5--10\% and numerical misses 2--6\%. The chain parses 95.8\% of the fixed question phrasings completely. On Q4, the chain scores 73.3\%, compared with 81.2\% for the detector reference. Two variants locate this difference. Copying detector values for the chain's selections gives 71.7\%, and combining detector values and motion with the chain's support rules gives 73.2\%. Neither improves on the chain. On Q4, the difference to the reference therefore lies less in the reported values than in which objects are selected and which quantities count as supported.
\subsection{Attention: Extraction, Samples and Limits}
\label{app:attention_extraction}\label{app:selection}
\Cref{fig:attention} relates the attention on the object tokens to the saved answers on selection questions. The question behind it is whether a wrong answer looked at the wrong object, or looked at the right object and reported it badly. This subsection documents how the attention was extracted, which questions were sampled, and what the numbers can support. All of it is exploratory.

\textbf{Model.}
The analysis uses an earlier checkpoint than the main results: a LiDAR-only Qwen3-VL 2B after 750 updates, listed as the step-3 checkpoint in \cref{tab:app_boundary,tab:app_errors}. Its object embeddings combine point features, position, class, and box metadata. Cameras and radar are absent. We measure decoder self-attention to the object tokens. There is one stream of object tokens, so no separate distributions per modality exist.

\setcounter{dbltopnumber}{4}
\begin{table*}[t]
\centering
\caption{\textbf{Exploratory attention associations} between replayed layer-18 attention before answering and saved predictions. Spearman $\rho$ [95\% scene-bootstrap interval], 20 scenes, 10,000 draws. Within objects: the target object's share of the attention on objects. Raw mass: its share of all attention. Range correlations condition on correct object selection. The 142-question sample is outcome-selected.}
\label{tab:app_attention_correlations}
\nonfiguretabstyle
\begin{tabular}{llrrrr}
\toprule
\nonfigureheader
\textbf{Cohort} & \textbf{Attention} & \textbf{Selection $n$} & \textbf{$\rho$, selection} & \textbf{Range $n$} & \textbf{$\rho$, absolute error}\\
\midrule
120, sampled & Within objects & 120 & $0.746$ [$0.640$, $0.824$] & 87 & $-0.499$ [$-0.632$, $-0.349$]\\
120, sampled & Raw mass & 120 & $0.714$ [$0.614$, $0.789$] & 87 & $-0.317$ [$-0.462$, $-0.132$]\\
142, outcome selected & Within objects & 142 & $0.833$ [$0.786$, $0.855$] & 60 & $-0.369$ [$-0.607$, $-0.056$]\\
142, outcome selected & Raw mass & 142 & $0.793$ [$0.732$, $0.835$] & 60 & $-0.205$ [$-0.462$, $0.086$]\\
\bottomrule
\end{tabular}

\vspace{7pt}
\end{table*}\par

\begin{table*}[t]
\centering
\caption{\textbf{Attention peak, selected object and reported range} in the 120-question sample. Rows: whether the layer-18 attention peak lies on the target object, and whether the answer names it. Each \cell{none} is a false absence on a question with a target.}
\label{tab:app_attention_joint}
\nonfiguretabstyle
\begin{tabular}{llrrrr}
\toprule
\nonfigureheader
\textbf{Attention argmax} & \textbf{Object identifier} & \textbf{Range $\leq$2\,m} & \textbf{Range $>$2\,m} & \textbf{\cell{none}} & \textbf{Total}\\
\midrule
Reference & Correct & 66 & 21 & 0 & 87\\
Reference & Wrong or absent & 2 & 5 & 2 & 9\\
Elsewhere & Correct & 0 & 0 & 0 & 0\\
Elsewhere & Wrong or absent & 7 & 15 & 2 & 24\\
\bottomrule
\end{tabular}

\vspace{7pt}
\end{table*}\par

\begin{table*}[t]
\centering
\caption{\textbf{Selection errors at sector boundaries} (400 questions per interface).
Straddles edge: the box center lies outside the requested sector and the box crosses its boundary.
Edge-tolerant accuracy also accepts the nearest object whose bounding box intersects the requested sector.
Accuracy is in percent.}
\label{tab:app_boundary}
\nonfiguretabstyle
\begin{tabular}{lrrrrr}
\toprule
\nonfigureheader
&  & \multicolumn{3}{c}{\textbf{Wrong object named}} & \\
\cmidrule(lr){3-5}
\nonfigureheader
\textbf{Interface (seeds)} & \textbf{Wrong} & \textbf{Straddles edge} & \textbf{Outside} & \textbf{Inside, farther} & \textbf{Edge-tolerant}\\
\midrule
Step-3 checkpoint (1) & 96 & 29 (30\%) & 38 & 21 & 61.8 $\to$ 66.8\\
\DetTok\ (3) & 75 & 30 (40\%) & 16 & 24 & 89.2 $\to$ 91.1\\
\DetTokA\ (3) & 295 & 82 (28\%) & 105 & 76 & 73.7 $\to$ 78.4\\
\DetTxt\ (3) & 50 & 19 (38\%) & 3 & 25 & 95.8 $\to$ 97.0\\
\MapTok\ (3) & 75 & 25 (33\%) & 16 & 28 & 89.1 $\to$ 90.6\\
\MapGrid\ (3) & 80 & 28 (35\%) & 17 & 31 & 89.1 $\to$ 91.0\\
\MapImg\ (3) & 74 & 28 (38\%) & 17 & 25 & 89.2 $\to$ 90.9\\
Rule on the fields (1) & 0 & -- & -- & -- & 100 $\to$ 100\\
\bottomrule
\end{tabular}
\vspace{7pt}
\end{table*}\par

\begin{table*}[ht]
\centering
\caption{\textbf{Locations of wrongly named objects.}
Brackets give the value for a wrong object drawn uniformly from the same keyframe.
Range rank is the median distance rank among the keyframe's objects.}
\label{tab:app_errors}
\nonfiguretabstyle
\begin{tabular}{lrrrrrr}
\toprule
\nonfigureheader
&  & \multicolumn{3}{c}{\textbf{Sector of the named object}} &  & \\
\cmidrule(lr){3-5}
\nonfigureheader
\textbf{Interface} & \textbf{Wrong} & \textbf{Asked} & \textbf{Adjacent} & \textbf{Opposite} & \textbf{Nearest overall} & \textbf{Range rank}\\
\midrule
Step-3 checkpoint & 82 & 21 & 55 & 6 (23) & 20\% (4\%) & 4 (14)\\
\DetTok, 3 seeds & 56 & 24 & 31 & 1 (11) & 7\% (2\%) & 6 (11)\\
\DetTxt, 3 seeds & 42 & 25 & 17 & 0 (9) & 12\% (5\%) & 10 (23)\\
\DetTokA, 3 seeds & 231 & 76 & 127 & 28 (64) & 20\% (5\%) & 4 (12)\\
\bottomrule
\end{tabular}
\vspace{7pt}
\end{table*}\par

\textbf{Replay and query positions.}
The attention was not saved during evaluation. We replay the full prompt using eager attention, without caching or gradients, and read the attention weights directly, without rollout or gradient attribution. Three query positions are used. The final prompt token is the newline after the assistant header, and its attention row accompanies the prediction of the first answer token. Appending \cell{obj} moves the query to that token, which predicts the first digit of the label. Appending the model's own first digit predicts the next digit or the comma. No reference answer is supplied. The 120-question analysis after \cell{obj} also forces this prefix for four answers that were originally \cell{none}.

The replays ran on different hardware. The original 120-question statistics use H100 eager attention. \Cref{fig:attention}a,c uses a CPU float32 eager replay, and panel b uses the later GPU replay. Adapter and tokenizer hashes match, but the attention values differ across the saved measurements. The predictions generated by the extraction backends were not archived, so we cannot verify that they equal the saved answers. All results therefore relate replayed attention to saved answers.

\textbf{Aggregation and normalization.}
At layer $\ell$, query $t$ and object-token position $p_i$, we compute
\[
\begin{aligned}
a_{\ell i}&=\tfrac1{16}\sum_h\alpha_{\ell h,t,p_i},\qquad
m_\ell=\sum_{j\in O}a_{\ell j},\\
w_{\ell i}&=a_{\ell i}/\max(m_\ell,10^{-12}).
\end{aligned}
\]
The 16 heads of a layer are averaged before the result is normalized over the valid object tokens $O$. The share $w_{\ell i}$ is thus object $i$'s part of the attention that reaches the objects, and $m_\ell$ is the part of all attention that reaches them. Padded objects and inactive frames are masked. Token ranks map to the shuffled labels and their detected boxes. In \cref{fig:attention}, box labels show $w$, including valid objects outside the plotted view in its denominator, and fill intensity is $\min(1,\sqrt{w/0.6})$. A large share within the objects can go with little attention on the objects overall: the illustrated 80.7\% object share corresponds to about 3.71\% of all attention. The layer profile of panel (d) counts, per layer, the questions whose largest $w$ lies on the target object. The rates by decoding position below instead take the largest $w$ after averaging $w$ over layers 16--26 within each question. They do not average per-layer frequencies.

\textbf{Samples.}
Two samples are analyzed separately. The original 120 questions are a fixed-seed random sample of the 373 development selection questions that have a target, from 20 scenes. A later sample was selected by outcome. It contains all 82 valid answers that name a wrong object, and 60 sampled answers with the correct label, 10 of which have a range error. Its rates describe error cases and are no population rates. The two samples overlap on 49 questions.

\textbf{Attention and selection.}
In the 120-question sample, the attention peaks on the target object for 96 questions (\cref{tab:app_attention_joint}). The saved answers of these name the correct object in 87 cases. None of the 24 questions whose attention peaks elsewhere names the correct object. The target object's share of the object attention also correlates with a correct selection ($\rho=0.75$, \cref{tab:app_attention_correlations}).

\textbf{Looking at the right object is not reading it.}
Of the 87 answers that name the correct object, 66 report its range within 2\,m and 21 miss it. More attention on the target goes with a smaller range error among them ($\rho=-0.50$), but a correct selection and a wrong value coexist in about a quarter of these answers. The other nine questions with the peak on the target include two values within tolerance, five range misses, and two false absences.

\textbf{What wrong answers attend to.}
In the outcome-selected sample, wrong answers mostly attend to the object they name. Their layer-averaged attention peaks on the named object in 73\% of cases before answering, 76\% after \cell{obj} and 89\% after the first label digit. It peaks on the target object in 15\%, 12\% and 2\%. Answers with the correct label peak on the target in 98--100\%. In three wrong answers, the named label extends the attended label by one digit, such as \cell{obj3} becoming \cell{obj39}. Little attention reaches the objects in either group. Across groups and query positions, the object tokens receive 3.4--8.3\% of all attention and the label text 11.2--21.5\%, over layers 16--26.

\textbf{Limits.}
The correlations in \cref{tab:app_attention_correlations} use scene bootstraps and average ranks for ties. They fix the layer that was reported first, layer 18 counted from zero, and the query before answering. Layer 18 was originally selected from the descriptive layer profile, so the correlations remain exploratory. The raw mass is recovered from the saved $m_\ell$ and $w_{\ell i}$, with the later maps and masses rounded to four decimals. All of this is observational. It shows where attention lies when answers are right or wrong, and it does not establish that attention causes either.
\subsection{Sector Boundaries, Wrongly Named Objects}
\label{app:boundaries}
Two further diagnostics describe the wrong selections themselves, without attention.

\textbf{Are the errors an artifact of sector boundaries?}
Selection targets use box centers for sector membership and range. An object can therefore have its center just outside the requested sector while its box reaches into it, and an answer that names it counts as wrong. \Cref{tab:app_boundary} counts these cases. They make up 28--40\% of the wrong selections, at a median angular distance from the boundary of 1--2$^\circ$, or 5.6$^\circ$ for aligned detection tokens. They do not explain the difference between tokens and text. Accepting the nearest boundary-crossing box as an alternative raises the accuracy of every model and reduces the gap between detection tokens and detection text only from 6.6 to 5.9 points. Each interface has 400 selection questions, with a separate set of 400 questions for the earlier step-3 checkpoint.

\textbf{Where do the wrongly named objects lie?}
Not at random. \Cref{tab:app_errors} locates each wrongly named object relative to the requested sector and to the distance ordering, and compares it with a wrong object drawn uniformly from the same keyframe (in brackets). Wrong choices are rarely in the opposite sector, 0 to 28 cases where 9 to 64 would be expected. They are more often the nearest object overall (7--20\% against 2--5\%), and they are closer: the named object's median distance rank among the keyframe's objects is 4 to 10, against 11 to 23 for a random wrong object. The errors thus lean toward near objects in or next to the requested sector. Two separate controls confirm that the answers depend on the labels and on the object tokens. Reassigning the labels changes 266 of 351 answers, and replacing the objects with a donor's changes 248 of 400.

\FloatBarrier
\section{Reproduction and Release}
\label{app:availability}
\textbf{What the code package contains.}
The supplementary code package contains the manuscript sources, the frozen numerical snapshots behind every table and plot, and the CPU generators for the tables and the native PGFPlots coordinates. It excludes trained weights and raw per-example predictions, which are archived locally. We commit to a public release of the trained adapters, preprocessing, splits, prompts, interventions, reference readers, scorers, and predictions. They are not available through anonymous model access during review.

\textbf{Which published systems could be tested this way.}
Input interventions on a system require its trained task checkpoint, and source code alone is not enough. Our 3 November 2026 check therefore recorded access to source code and to trained task checkpoints separately for selected interfaces. LiDAR-LLM's inspected project page supplied neither. B4DL supplied code, but we located no task checkpoint in the inspected overview and training documents. OmniDrive and Chat-Scene linked trained checkpoints. The check records access on that date. We did not attempt to reproduce these pipelines. The full resource inventory and the preliminary studies outside the main paper's comparisons are kept in the repository archive.
\subsection{Compute}
\label{app:compute}
The map runs of the scene study used two RTX PRO 6000 GPUs. Representative 1,000-update job durations were 1.73\,h for detection tokens, 1.81\,h for aligned map tokens, 1.93\,h for grid text, 1.83\,h for map image, 2.42\,h for detection text, and 1.71\,h for aligned detection tokens. Map and detection alignment took 0.98\,h and 3.07\,h. Full development, primary-checkpoint, and full-val evaluations took 1.13\,h, 0.23\,h, and 2.11\,h, respectively. Projected-LiDAR, camera, and fog controls reuse final checkpoints, and InternVL uses released weights without training. The initial supplied-object experiments and the starting-checkpoint training used cluster H100 GPUs. The three-seed supplied-object replication used RTX 5090 GPUs, and its separate 2B replication used A100s. These are recorded per-job measurements. We did not record a complete cross-platform GPU-hour total.

\end{document}